\documentclass{article}
\usepackage{iclr2027_conference,times}

\usepackage{amsmath,amsfonts,bm}

\def\eqref#1{equation~\ref{#1}}

\def\1{\bm{1}}

\DeclareMathAlphabet{\mathsfit}{\encodingdefault}{\sfdefault}{m}{sl}
\SetMathAlphabet{\mathsfit}{bold}{\encodingdefault}{\sfdefault}{bx}{n}

\usepackage{booktabs}
\usepackage{longtable}
\usepackage{array}
\usepackage{algorithm}
\usepackage{algpseudocode}
\usepackage{graphicx}
\usepackage{wrapfig}
\usepackage{subcaption}
\usepackage{hyperref}
\usepackage{url}
\usepackage{xcolor}
\hypersetup{hidelinks}

\title{LLM Extractor Errors Are Not Random:\\ Protagonist Bias in Knowledge Graph Extraction}
\author{Yuefei Chen$^{1}$, Tao Jiang$^{2}$, Eric Chen$^{2}$, Bryan Tor$^{2}$, Xiaodong Lin$^{1,*}$, Ruixiang Tang$^{1,*}$ \\
$^{1}$Rutgers University \quad $^{2}$Genentech \\
$^{*}$Corresponding authors
}
\iclrfinalcopy

\DeclareRobustCommand{\rev}[1]{#1}
\newcommand{\revcolor}{}
\newenvironment{revblock}{}{}

\newcommand{\RecPro}{\mathrm{Rec}^{\mathrm{Pro}}}
\newcommand{\RecSup}{\mathrm{Rec}^{\mathrm{Sup}}}
\newcommand{\PrecPro}{\mathrm{Prec}^{\mathrm{Pro}}}
\newcommand{\PrecSup}{\mathrm{Prec}^{\mathrm{Sup}}}
\newcommand{\FonePro}{F_1^{\mathrm{Pro}}}
\newcommand{\FoneSup}{F_1^{\mathrm{Sup}}}

\begin{document}
\maketitle

\begin{abstract}

Large language models have become the prevalent tool for building knowledge graphs from scientific literature. It turns unstructured text into entity-relation graphs which enhance literature-based discovery, biomedical question answering, and drug repurposing. However, the resulting graphs remain far from complete and accurate, and common remedies such as sampling and voting implicitly treat extraction errors as independent noise. Through cross-corpus error analyses, counterfactual experiments, and mechanistic analyses, we show that these errors are structured: relations between a document's supporting entities are extracted systematically worse than those involving its most-mentioned entity, its protagonist. \rev{We trace this to the entity's \textbf{document role}, which includes its title identity, mention frequency and context. This role, not just the sentence that states the relation, shapes whether the model opens a relation with it and inflates the model's confidence}, so frequency- or confidence-based selection reinforces the bias. We therefore separate proposing relations from \rev{selecting} them: an evidence-anchored extractor re-reads each document sentence by sentence to propose candidates, and a selector keeps only those supported by local evidence. On BioRED, this improves Qwen3.5-27B by 0.07 F1 over standard fine-tuning and raises supporting-entity precision from 0.54 to 0.68. Because these errors follow each entity's document role rather than chance, they can be predicted and targeted. Our findings call for treating extraction errors as a predictable product of document structure rather than as noise to be averaged away.

\end{abstract}

\section{Introduction}
\label{sec:introduction}

Knowledge graphs extracted from scientific literature underpin key applications such as literature-based discovery, biomedical question answering, and drug repurposing \citep{luo2022biored,xue2024autore,lu2026karma,edge2024local}. To build these graphs at scale, large language models (LLMs) have become the default tool for document-level relation extraction. However, as models frequently miss valid relation from complex scientific text, comprehensive relation extraction using LLM still remains a major challenge. Recently, existing pipelines typically treat these missing relations as unstructured, random errors, relying on post-hoc remedies such as self-consistency sampling \citep{wang2023selfconsistency,zubillaga2026thinktwice}, extractor voting \citep{dong2014vault}, or retrieval-augmented second passes \citep{singhania2024recall}. Nevertheless, these remedies only work if omissions are truly random. When given that human attention concentrates heavily on prominent entities \citep{edwards2011roads,stoeger2018ignored}, a fundamental question arises: do LLM extraction errors occur at random, or do models suffer from a systematic attention bias inside each document?

\begin{figure}[t]
\centering
\includegraphics[width=\textwidth]{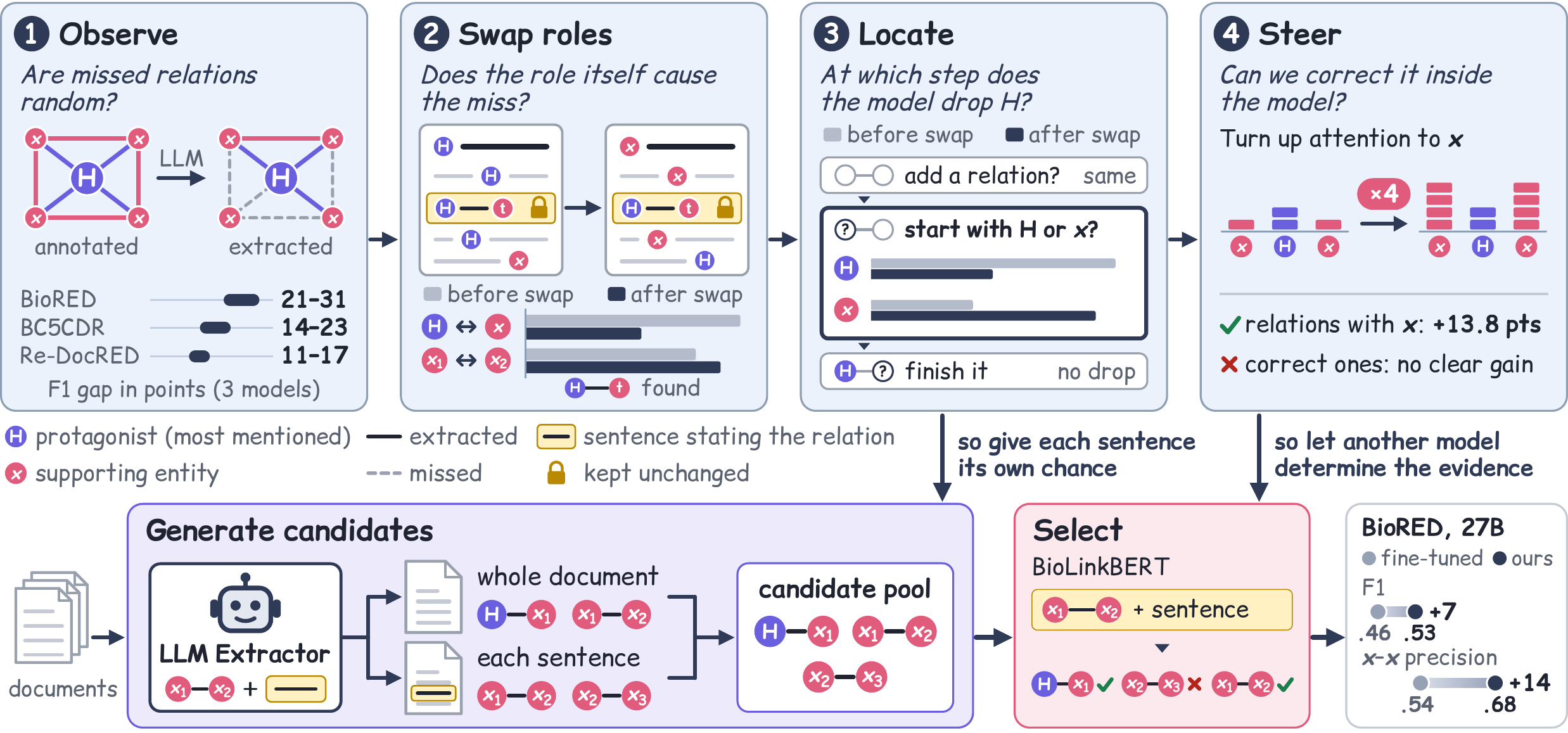}
\caption{Overview. (1) Relations between supporting entities are missed more often than relations with the protagonist. (2) Swapping the roles of the protagonist $H$ and a supporting entity $x$ changes what the model reports, although the sentence that states the relation stays the same. (3) The change enters when the model chooses which entity to write first. (4) Raising the model's attention to $x$ changes who is reported, but not what is correct. The pipeline therefore lets every sentence propose relations and then selects candidates by their evidence. Bars in (2) and (3) are averages over models.}
\label{fig:overview}
\end{figure}

To answer this question, we first define the most-mentioned entity of a document its \emph{protagonist} and all other entities \emph{supporting entities}. We test open-weight and closed-source extractors of different sizes on several benchmarks \citep{luo2022biored,li2016bc5cdr,tan2022redocred}. All of them recall relations that involve the protagonist nearly twice as often as relations between two supporting entities. We refer to this gap as the \emph{protagonist bias}.

This protagonist bias fundamentally distorts the extracted knowledge graph into a star-shaped network centered on main entities. Consequently, extractors systematically overlook secondary connections, such as variant–phenotype relations, even though literature-based discovery relies precisely on these non-obvious links.

\rev{We test the cause with controlled swaps. A swap keeps the sentence that states a relation unchanged and exchanges the protagonist with a supporting entity everywhere else. Title identity, mention frequency and context therefore change together, and we use ``document role'' for this joint change. These swaps show that document role changes the omission even when the local evidence is fixed.} The change enters when the model chooses which entity opens a relation, and raising its attention to a supporting entity does not by itself yield clearly more correct relations. Figure~\ref{fig:overview} summarizes this analysis and the method that follows from it.

Guided by this diagnosis, we propose a two-stage extraction framework that decouples relation coverage from precision (Figure~\ref{fig:overview}, bottom). First, a candidate generator combines evidence-anchored fine-tuning with a sentence-level pass, so that every sentence gets its own opportunity to propose relations. Second, a local-evidence selector keeps or drops each candidate \rev{pair} using only its two entities and their evidence sentence,
not how often the candidate was proposed. On BioRED \citep{luo2022biored}, the framework improves F1 over standard fine-tuning on the same data at both open-weight scales, and the gain lands where the diagnosis points: precision and F1 on supporting-entity relations rise in every configuration we test. The same sentence-level pass and selector raise the precision of the base DeepSeek-v4-pro and Claude-Sonnet-5.5 on those relations.

Our contributions are as follows.

\begin{itemize}
\item \textbf{Benchmark} We evaluate open-weight and closed-source extractors on three datasets under one graph-level protocol: they find 56--88\% of the entities on BioRED and Re-DocRED but recover at most 44\% of the annotated relations on BioRED and \rev{26\%} on Re-DocRED, and neither model scale, closed-source access, in-context exemplars, nor the gold entity list closes the gap.
\item \textbf{Causal and mechanistic analysis} We separate the protagonist effect from co-occurrence frequency with matched counterfactual documents, locate it at the decision of which entity opens a relation, and trace it to a distributed computation at the output position that aggregates title and out-of-sentence mentions. Steering this computation changes whom the model reports but does not preferentially increase supported relations.
\item \textbf{Methodology} We separate ``what is proposed'' from ``what is kept'' in a two-stage pipeline. It reaches 0.53 F1 with Qwen3.5-27B on BioRED, 0.07 above standard fine-tuning on the same data, and raises precision on supporting-entity relations from 0.54 to 0.68. On the base DeepSeek-v4-pro and Claude Sonnet 5.5 with few-shot prompts, it adds 0.03 F1.
\end{itemize}

\section{The Protagonist Bias: From Error Pattern to Mechanism}
\label{sec:benchmark}

\subsection{The protagonist organizes extraction errors}

We benchmark document-level relation extraction across models and datasets, then examine whether missed relations concentrate away from each document’s protagonist. Each extractor receives a document and a schema and returns entities and typed relations. We align predicted entities to annotated concepts through mention-span matching and score the resulting graph with micro precision, recall, and F1 at the level of (entity pair, relation type).

\noindent \textbf{Datasets} BioRED \citep{luo2022biored} provides 100 test abstracts with 990 gold relations over six entity types and eight relation types, and is our primary benchmark. BC5CDR \citep{li2016bc5cdr} provides 500 test abstracts with 1,042 chemical--disease relations; we use it to check that the effect is not tied to one annotation scheme. Re-DocRED \citep{tan2022redocred} provides 500 Wikipedia paragraphs with 17,448 relations over 96 types; we use it to check that the effect is not tied to the biomedical domain. All models in this section are base models, without any post-training on these datasets: Qwen3.5-9B and Qwen3.5-27B and DeepSeek-v4-pro, each prompted 0-shot and few-shot with static per-relation exemplars, greedy decoding, thinking disabled. \rev{We also run the closed-source Claude-Sonnet-5.5 with the same prompts and default temperature.}

\begin{table}[htbp]
\centering
\footnotesize
\setlength{\tabcolsep}{3.5pt}
\caption{Knowledge extractors on three datasets (0-shot, or few-shot with one static exemplar per relation type). Relation F1 counts a predicted relation only if pair and type both match; entity F1 scores the entities the extractor writes down against the annotated concepts that take part in a gold relation. Precision and recall for every cell are in Appendix~\ref{app:setup}, Table~\ref{tab:benchmark-full}.}
\label{tab:benchmark}
\begin{tabular}{@{}llcc@{\hskip 5pt}cc@{\hskip 5pt}cc@{}}
\toprule
& & \multicolumn{2}{c}{\textbf{BioRED}} & \multicolumn{2}{c}{\textbf{BC5CDR}} & \multicolumn{2}{c}{\textbf{Re-DocRED}} \\
\cmidrule(lr){3-4} \cmidrule(lr){5-6} \cmidrule(lr){7-8}
Model & Prompt & Entity F1 & Relation F1 & Entity F1 & Relation F1 & Entity F1 & Relation F1 \\
\midrule
Qwen3.5-9B & 0-shot & 0.66 & 0.24 & 0.53 & 0.31 & 0.79 & 0.13 \\
Qwen3.5-9B & few-shot & 0.73 & 0.30 & 0.37 & 0.25 & 0.82 & 0.19 \\
Qwen3.5-27B & 0-shot & 0.80 & 0.30 & 0.69 & 0.51 & 0.86 & 0.19 \\
Qwen3.5-27B & few-shot & 0.83 & 0.41 & 0.77 & 0.59 & 0.83 & 0.24 \\
DeepSeek-v4-pro & 0-shot & 0.84 & 0.38 & 0.86 & 0.59 & 0.86 & 0.19 \\
DeepSeek-v4-pro & few-shot & 0.86 & 0.42 & 0.88 & 0.63 & 0.93 & 0.26 \\
\rev{Claude-Sonnet-5.5} & \rev{0-shot} & \rev{0.84} & \rev{0.44} & \rev{0.92} & \rev{0.72} & \rev{0.84} & \rev{0.28} \\
\rev{Claude-Sonnet-5.5} & \rev{few-shot} & \rev{0.88} & \rev{0.46} & \rev{0.92} & \rev{0.73} & \rev{0.90} & \rev{0.37} \\
\bottomrule
\end{tabular}
\end{table}

\noindent \textbf{Results} Document-level graph extraction is an unsolved problem for base LLMs. Table~\ref{tab:benchmark} and Appendix~\ref{app:setup}, Table~\ref{tab:benchmark-full}, show that they recover 8--44\% of the annotated relations on BioRED and Re-DocRED and \rev{16--82\%} on BC5CDR. The loss is not at the entity stage. On BioRED the models write down 56--84\% of the concepts that take part in a gold relation (76--84\% for Qwen3.5-27B and DeepSeek-v4-pro), and \rev{81--97\%} of the entity surface forms they emit resolve to an annotated concept, whereas relation recall is 0.18--0.44; on Re-DocRED entity recall is 0.68--0.88 against relation recall of \rev{0.08--0.26}. None of the usual remedies closes the gap. Exemplars raise recall (on BioRED, Qwen3.5-27B goes from 0.30 to 0.41 F1 and from 0.28 to 0.44 recall, against 0.32 to 0.38 precision), but the best cell on BioRED still recovers 44\% of the relations and the best on Re-DocRED \rev{26\%}. Scale adds 5--34 F1 points from Qwen3.5-9B to Qwen3.5-27B, \rev{DeepSeek-v4-pro 0--8 points more, and the closed-source Claude-Sonnet-5.5 another 4--14 points},
and every one of these models misses at least 56\% of BioRED's relations. Supplying the gold entity list makes the point directly: entity recall rises to 0.82--0.86, relation F1 moves by at most 0.035. Only DeepSeek-v4-pro \rev{and Claude-Sonnet-5.5} on BC5CDR, a dataset with a single relation type, \rev{recover} more (relation recall \rev{0.63 to 0.82}).

\noindent \textbf{Extraction errors follow mention count}
\label{sec:analysis}
The benchmark counts the missing relations; we next identify them. The errors concentrate on the same axis. Of the 432 false positives of 0-shot DeepSeek-v4-pro, 42\% touch the document's most-mentioned entity and 40\% join an entity mentioned once to one mentioned three or more times, and the misses are the mirror image: the share of gold entities the extractor writes down at all rises from 0.67 for entities mentioned once to 0.96 for entities mentioned five or more times. Every document has one entity it is about, and the extracted graph is organized around it.

\begin{wrapfigure}{r}{0.52\textwidth}
\vspace{-10pt}
\centering
\includegraphics[width=0.505\textwidth]{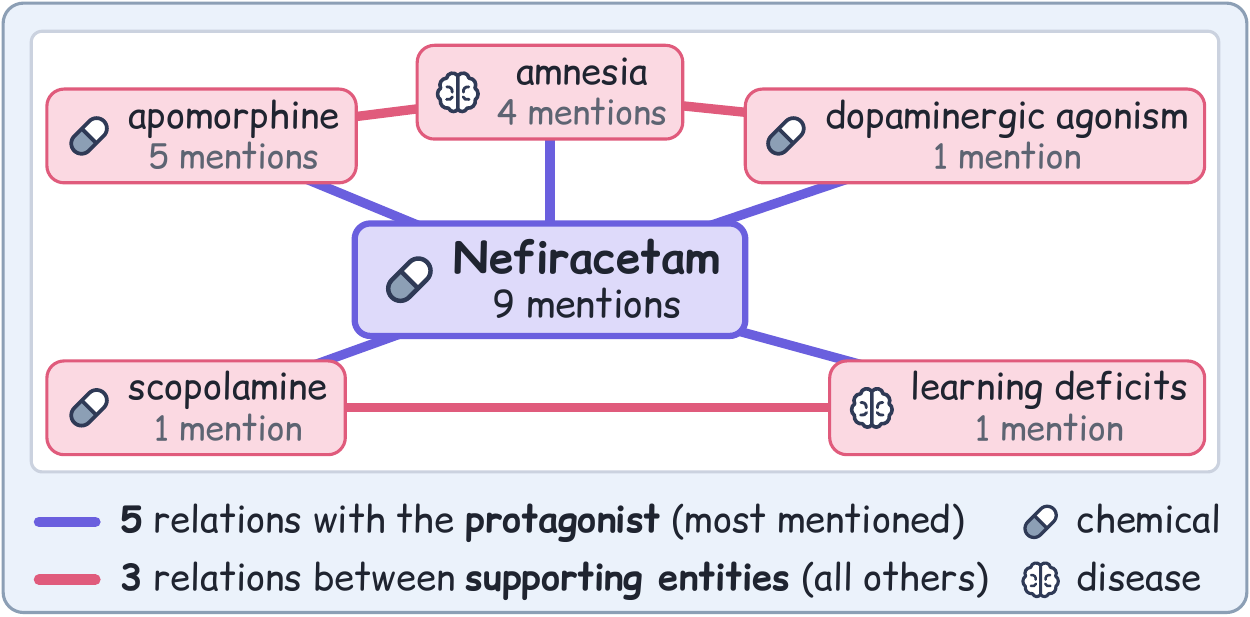}
\caption{One BioRED document as its annotated graph. Nefiracetam is mentioned most often and is the document's protagonist. Relation types and five entities without relations are not shown.}
\label{fig:protagonist}
\vspace{-14pt}
\end{wrapfigure}
\noindent \textbf{Defining the protagonist} We make this precise with a variable that any document defines. For a document $d$ with annotated entity set $E_d$, let $m_d(e)$ be the number of mentions of entity $e$ in $d$. The protagonist of $d$ is its most-mentioned entity, $p(d) = \arg\max_{e \in E_d} m_d(e)$ which is shown in Figure~\ref{fig:protagonist}. Every other annotated entity of $d$ is a \emph{supporting entity}. The gold relation set $R_d$ splits into protagonist relations $R_d^{\mathrm{Pro}} = \{(h, r, t) \in R_d : p(d) \in \{h, t\}\}$ and supporting-entity relations $R_d^{\mathrm{Sup}} = R_d \setminus R_d^{\mathrm{Pro}}$, whose two endpoints are both supporting entities. For an extractor with output $\hat{R}_d$ we report $\RecPro = \sum_d |\hat{R}_d \cap R_d^{\mathrm{Pro}}| / \sum_d |R_d^{\mathrm{Pro}}|$ and $\RecSup$ likewise, together with the precision and $F_1$ of each class, $\PrecPro$, $\PrecSup$, $\FonePro$ and $\FoneSup$. We write $\Delta = \FonePro - \FoneSup$ in percentage points, the protagonist gap, and say \emph{recall gap} when the same difference is taken on recall alone. On BioRED test the protagonist is a title entity in 93 of 100 abstracts, accounts for 28\% of all mentions, and touches 44\% of the gold relations (62\% on BC5CDR, 25\% on Re-DocRED).

\begin{figure}[t]
\centering
\includegraphics[width=1\textwidth]{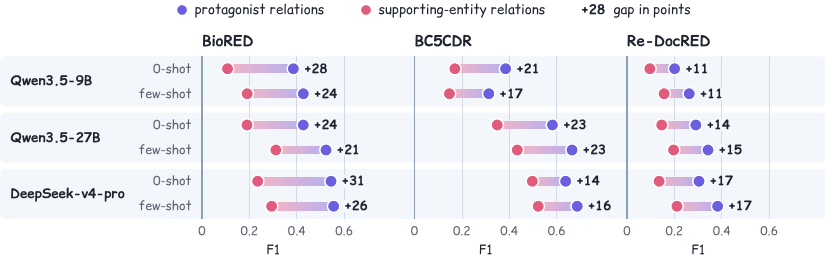}
\caption{\rev{$F_1$} of protagonist relations and of supporting-entity relations for the base extractors of Table~\ref{tab:benchmark}, with $\Delta = \FonePro - \FoneSup$ in percentage points beside each pair. $\FoneSup$ is below $\FonePro$ in every cell, so the gap is not an artefact of precision. The numbers are in Table~\ref{tab:split}.}
\label{fig:split}
\end{figure}

\noindent \textbf{The imbalance survives scale, domain, and exemplars} In every cell of Figure~\ref{fig:split}, $\FoneSup$ is below $\FonePro$. The gap is 21 to 31 points on BioRED, 14 to 23 on BC5CDR, and 11 to 17 on Re-DocRED.  \rev{Few-shot exemplars leave it in place. For every model and dataset, the gap with exemplars stays within 5 points of the gap without them (Appendix~\ref{app:stats}). The closed-source Claude-Sonnet-5.5 shows the same pattern. Its recall gap is 28 to 30 points on BioRED, 17 to 22 on BC5CDR, and 15 to 20 on Re-DocRED.}
Holding co-occurrence sentence count, mention count, position, and relation type fixed, involving the protagonist multiplies the odds that a relation is recovered by 2.0 to 3.6 in the regressions of Table~\ref{tab:regression}. The effect is not a property of one model family, scale, annotation scheme, or domain, and it is present before any training on the target corpus. A missed supporting-entity relation is usually not a relation the extractor overlooked: in most cases it emits both entities and links the rarer one to a different, more prominent partner instead, so the loss is a choice of partner rather than a failure to read (Appendix~\ref{app:stats}).

\suppressfloats[t]

\subsection{Document role changes which entity opens a relation}
\label{sec:mechanism}

The preceding results identify where extraction errors concentrate, but they do not show that document role itself causes a relation to be omitted. Protagonist status co-varies with mention count, title position, and other properties of the evidence. We therefore ask two questions under controlled inputs: does changing only an entity's document role alter the write-out of a relation whose local evidence is held fixed, and, if it does, at which choice in the serialized output does the change first appear? Both questions are asked of the base extractors of Table~\ref{tab:benchmark} and of Qwen3.5-9B and 27B fine-tuned with LoRA on the BioRED training set against the annotated triples, not the evidence-anchored target of Section~\ref{sec:method}; the fine-tunes are included because their output format is fixed enough to cut at the token boundaries the second question requires.

\noindent \textbf{Changing document role changes whether fixed evidence is reported} Let $H$ be a document's protagonist, $x$ a same-type supporting entity, and $s$ a sentence that states the scored relation. We exchange the names of $H$ and $x$ everywhere outside $s$, including the title, while keeping $s$ byte-identical. The scored relation, its local evidence, entity types, and model are therefore unchanged; only which entity occupies the document-level role is exchanged. Matched-null swaps change the same number of mentions without changing either scored entity, bystander records score an edge unrelated to both, and identity pairs estimate run-to-run noise. On BioRED test, removing protagonist status lowers the write-out rate of the same supported relation by 31 points for the fine-tuned 27B extractor and 30 points for its base counterpart; the independently rerun 9B fine-tune shows a 23.6-point reduction. Granting protagonist status raises write-out by 22--26 points in the fine-tuned extractors but not reliably in the base models. Document role therefore causally changes whether fixed local evidence is reported under this intervention, and the near-identical effect in the fine-tuned and base models shows that it is not a product of that training.

\noindent \textbf{The role intervention primarily changes entity selection} The counterfactual establishes an effect on complete outputs; we next ask where that effect enters the serialized relation. Holding the preceding output fixed, we probe three choices exposed by the format: whether the model closes the relation list or opens another entry ($D_{\mathrm{stop}}$), whether $H$ or $x$ opens that entry ($D_{\mathrm{head}}$), and how the relation and tail continue once the head is supplied ($D_{\mathrm{cond}}$). Under these fixed prefixes, demoting $H$ lowers its head log-odds against $x$ by 3.66 nats in the base 9B model and 1.99 nats in the standard-target fine-tune; its mean rank worsens by 0.90 in the former. By contrast, the stop effects are indistinguishable from zero apart from one six-pair prefix cell, and conditional completion after supplying the head does not fall ($+0.149$ and $+0.037$ nats). In the fine-tuned model, learned output ordering saturates the top-1 head under the empty-list prefix, so the primary readout is the pairwise $H$--$x$ log-odds. The supported conclusion is therefore specific: document role changes the model's relative preference over which entity opens the next relation, rather than its measured propensity to continue or the measured support for the relation-and-tail suffix once the head is fixed. Appendix~\ref{app:mech-decisions} formalizes these grammar-aligned readouts and reports prefix variants and the output-order audit.

\noindent \textbf{Simple alternatives do not account for the gap} The matched swap is the primary causal test. Additional interventions constrain its interpretation: masking protagonist mentions removes protagonist relations without raising the recall of supporting-entity relations; an explicit instruction not to organize the graph around the main entity changes $\RecSup$ by at most 0.03; supplying the gold entity list raises $\RecSup$ by at most 0.10 and leaves a recall gap of 19 to 28 points; and a PubMedBERT pair classifier \citep{gu2021pubmedbert} supplied with gold entities retains a gap. These controls do not identify a unique internal mechanism, but they make output-budget competition, instruction following, entity recognition, and autoregressive decoding alone insufficient explanations, as collected in Table~\ref{tab:controls} and Appendix~\ref{app:stats}.

\subsection{Locating and steering relation initiation}
\label{sec:initiation-mechanism}

We now locate the internal states that carry the role effect in the standard-target Qwen3.5-9B fine-tune and test whether attention interventions can alter which entities appear in the output.

\begin{figure}[t]
\centering
\includegraphics[width=1\textwidth]{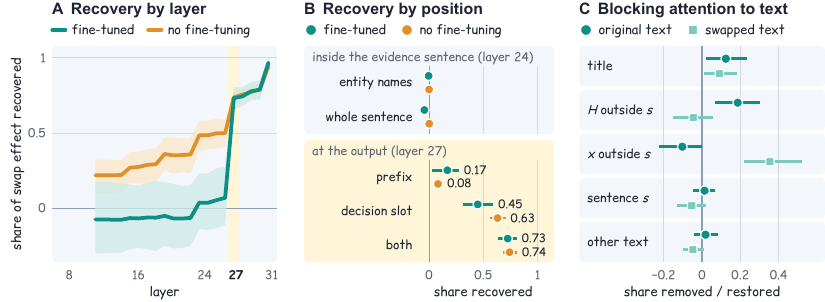}
\caption{Where the role effect can be recovered. (A) Recovered share of the swap effect by layer when the output-side states (assistant prefix and decision slot) are restored, on BioRED test. (B) The same share by position: inside the evidence sentence $s$ (test) and at the output (validation). (C) Attention from the decision slot to one source blocked at layer 27 of the fine-tuned 9B model (validation): share of the effect removed in the original document and restored in the swapped document, where $x$ is the new protagonist. Bars and bands are 95\% CIs.}
\label{fig:mechanism}
\end{figure}

\noindent \textbf{The role effect is recoverable at the output position} Following activation-patching work \citep{vig2020causal,meng2022locating,chen2026fake}, we replace counterfactual activations with their original-document counterparts and measure recovery of the head log-odds, normalized by the text-swap effect. Patching entity positions inside the unchanged evidence sentence yields near-zero recovery; patching the full sentence does not restore the effect either (Figure~\ref{fig:mechanism}B). Recovery is substantially larger when we replace the states at both the assistant prefix and the decision slot. On test pairs held out from localization, output-side recovery is near zero through the middle layers and near-complete by layer 31, rising at layer 27 in the fine-tuned model and more gradually in the base model, which is shown in Figure~\ref{fig:mechanism}A. A validation-set decomposition attributes the larger part of the layer-27 recovery to the decision slot and the smaller part to the assistant prefix (Figure~\ref{fig:mechanism}B). This identifies relation initiation as a site where the role effect can be causally recovered, without treating near-complete final-layer recovery as evidence of its origin. Appendix~\ref{app:mech-patching} reports the layer curves and output-site decomposition in Tables~\ref{tab:mech-patch-m0}--\ref{tab:mech-slot}.

\noindent \textbf{Document cues contribute to the initiation decision} At layer 27 of the fine-tuned 9B model, blocking attention from the decision slot to protagonist mentions outside the evidence sentence removes 0.19 of the swap effect; blocking the title removes 0.12. On the swapped document, blocking the new protagonist's out-of-sentence mentions restores 0.35 (Figure~\ref{fig:mechanism}C). Masking an entity's output-side list entry instead reduces its head score in both treated and matched-control documents, indicating a more general contribution to accessing candidate names. These interventions implicate document cues in the role effect, while no tested source or individual attention head accounts for most of it. Appendix~\ref{app:mech-knockout} gives source and head ablations with matched controls.

\begin{figure}[t]
\centering
\includegraphics[width=1\textwidth]{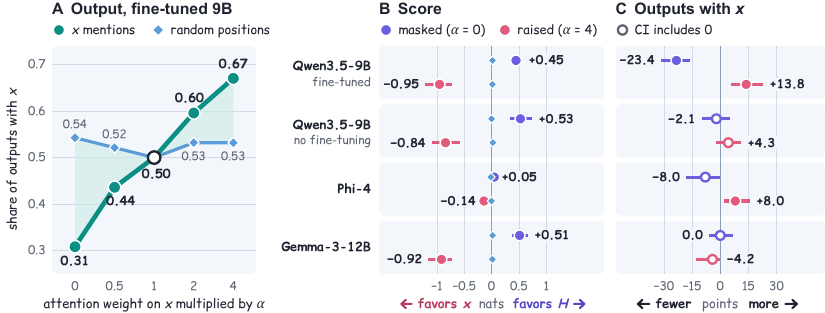}
\caption{Steering attention to the supporting entity $x$. (A) Share of outputs containing a relation that involves $x$ for the fine-tuned Qwen3.5-9B, treated and random control on the same 94 records from 57 documents; $\alpha=1$ is the unmodified model. (B) Change in $\log p(H)-\log p(x)$; diamonds are random-position controls. (C) Control-adjusted change in the share of outputs with $x$ (94, 94, 50 and 48 records). For Phi-4 at $\alpha=4$, the change comes from the control, which fell from 0.56 to 0.48. Bars are 95\% CIs.}
\label{fig:steering}
\end{figure}

\noindent \textbf{Attention to the supporting entity controls whether it is written} We add $\log\alpha$ to the attention logits targeting mentions of the supporting entity $x$, with $\alpha=1$ as baseline and $\alpha=0$ masking those positions. Applied across all query positions during prompt processing and decoding, the reweighting changes what the fine-tuned 9B extractor emits: the share of outputs containing a relation involving $x$ falls under suppression ($\alpha=0$) and rises under enhancement ($\alpha=4$), monotonically in the dose, while a random-position control stays flat, as shown in Figure~\ref{fig:steering}A. The baseline- and random-control-adjusted increase at $\alpha=4$ is 13.8 percentage points (95\% document-clustered CI: 5.5--22.8; 94 matched records from 57 documents), with the document and the model parameters held fixed. Restricted to the relation-decision positions, the same reweighting moves the teacher-forced margin $m=\log p(H)-\log p(x)$ in the same direction, while random-position and bystander controls do not, which is shown in Figure~\ref{fig:steering}B and specified in Appendix~\ref{app:mech-steering}. The score response reproduces in the base 9B, in Phi-4 and Gemma-3-12B, and across four evidence-format adapters, while the generation response differs in sign across families, as shown in Figure~\ref{fig:steering}C and detailed in Appendices~\ref{app:mech-cross} and~\ref{app:mech-training}; Tables~\ref{tab:mech-gen-raw} and \ref{tab:mech-gen-paired} give the raw and paired generation panels. From what we have discussed above, we can conclude that steering changes whom the model reports, but it does not make its reports more correct. This motivates us to separate proposal from selection.

\section{Methodology}
\label{sec:method}

\begin{figure}[t]
\centering
\includegraphics[width=1\textwidth]{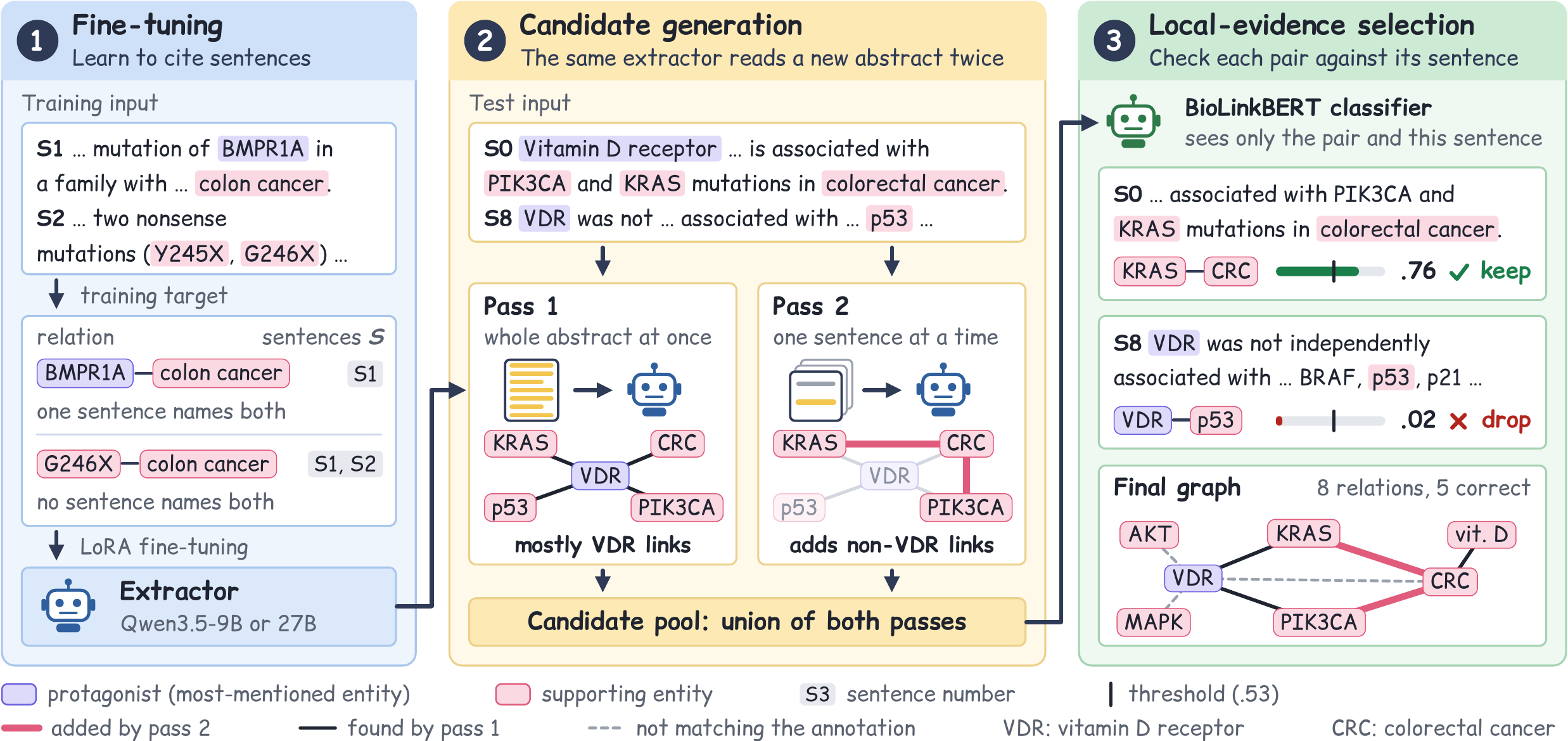}
\caption{The pipeline on two BioRED abstracts. Fine-tuning: the extractor is fine-tuned once on targets in which every relation carries $S$, the sentences that name its two entities. Candidate generation: the same extractor reads a test abstract as a whole and then one sentence at a time. Here the first pass misses KRAS--CRC and PIK3CA--CRC, and the second pass adds them; the two small graphs show five of the entities. Local-evidence selection: a pair-level classifier that sees only a candidate pair and its sentence decides which candidates enter the graph. Outputs and scores are those of Qwen3.5-27B. Counts cover relations between annotated entities.}
\label{fig:pipeline}
\end{figure}

The mechanism imposes two constraints on the remedy. First, document-level salience acts when the extractor chooses which entity will open a relation, so increasing candidate coverage requires another opportunity to initiate relations around supporting entities. Second, manipulating that gate does not determine whether a proposed relation is true: direct steering changes whom the model reports without preferentially increasing gold relations. We therefore separate \emph{candidate generation} from \emph{local-evidence selection}. Candidate generation trains an evidence-anchored output interface and unions a whole-document pass with a second pass that reads one sentence per prompt; the selector then keeps or drops each candidate using only its local evidence. This choice matches BioRED, where \rev{the two entities of 71\% of test relations (704 of 990) appear in the same sentence}.
The whole-document pass is retained because it is the only route for pairs that never share a sentence. Figure~\ref{fig:pipeline} shows the two parts and the whole pipeline.

\subsection{Candidate generation}

\noindent \textbf{Evidence-anchored fine-tuning} The extractor is Qwen3.5-9B or Qwen3.5-27B fine-tuned on the BioRED training set with LoRA \citep{hu2021lora}; the only changes from the baseline fine-tune are the output format the model learns to produce and the prompt rule that describes it. The standard output lists the entities and then the relations as (head, relation, tail) triples in annotation order. In our format every relation carries a fourth element, (head, relation, tail, $S$), an evidence anchor derived heuristically from entity co-occurrence: $S$ names the sentences in which both entities are mentioned, or the nearest two sentences mentioning one entity each when they never share one, and the relations are listed in the order of their sentences. BioRED does not annotate evidence, so $S$ is derived from entity mentions, stated to the model as a rule, and not scored at evaluation. \rev{The anchor shapes generation. Listing relations in sentence order makes the extractor cover the whole document. The selector does not read the anchor and finds the evidence sentence from the two entity names (Appendix~\ref{app:setup}). The anchor's role} in the pipeline is to raise candidate coverage, not to solve the bias by target formatting alone.

\noindent \textbf{A second pass, one sentence per prompt} The same extractor then reads the document again, one sentence at a time: each prompt contains the title, one sentence, and the unchanged schema and instructions, and nothing else of the document. A relation enters the candidate pool only if both of its entities appear in the sentence, the title being context rather than source text, and the candidate pool is the union of these outputs with the output of the whole-document pass. This is an input-side intervention on the cues identified in Section~\ref{sec:initiation-mechanism}: it removes out-of-sentence mentions and repeated document context from the relation-initiation decision while leaving the title and the local evidence intact. The title can still supply a salience cue, so we do not claim that this pass erases the mechanism. Instead, it gives every sentence a fresh decision point at which a supporting entity can enter the candidate pool.

\subsection{Local-evidence selection}

\noindent \textbf{A classifier that sees only the pair and its sentence} The pool trades precision for recall, so a selector decides what to keep. The usual choice, self-consistency \citep{wang2023selfconsistency}, counts how often a pair was proposed, which is what the reporting preference already inflates. We score each candidate on its own evidence instead: a BioLinkBERT-large classifier \citep{yasunaga2022linkbert} reads the two entities with their types and the sentence in which they co-occur, and sees no vote counts, mention counts, title, or anything else from the document. It is trained on the BioRED training set without new annotation and decides only whether a pair is supported. \rev{It is therefore a pair-level filter and does not check the relation type.} A kept pair takes its type from the extractor that proposed it with the evidence in view. Appendix~\ref{app:setup} gives the selection rule (Algorithm~\ref{alg:selector}) and the training details, including the threshold $\tau = 0.53$, fixed once on the validation pool of the sampling extractor and never re-tuned. The selector is applied unchanged to every pool, including that of DeepSeek-v4-pro, a base model.

\section{Experimental Results}
\label{sec:results}

\noindent \textbf{Settings} BioRED provides 400 training, 100 validation, and 100 test abstracts (990 test relations). The extractors are fine-tuned with LoRA on the training set, with the checkpoint chosen on the validation set, and decoded greedily; the selector is BioLinkBERT-large \citep{yasunaga2022linkbert} trained on 15,466 pairs from the training set, with its threshold frozen on the validation pool. Scoring follows Table~\ref{tab:benchmark}. Hyperparameters, the construction of the candidate pools, and the scoring of pool-based rows are given in Appendix~\ref{app:setup}.

\begin{table}[t]
\centering
\footnotesize
\setlength{\tabcolsep}{4pt}
\renewcommand{\arraystretch}{0.9}
\caption{BioRED test, every row scored by the same scorer: a predicted relation whose endpoints do not resolve to annotated concepts is discarded for every system alike. P, R and F1 require the pair and the relation type to match; Pair F1 ignores the relation type; $\PrecSup$ and $\FoneSup$ are pair-level and restricted to relations whose two endpoints are both supporting entities. The selector is BioLinkBERT-large (four seeds averaged) with $\tau = 0.53$ frozen on validation and the schema validator applied. Per-class recall, precision and F1 for \rev{the ladder rows} are in Table~\ref{tab:perclass}. \rev{Fine-tuned rows are one training seed and one decoding run. Appendix~\ref{app:runs} reports three seeds with four runs each. Bold marks the best value among the ladder rows of each model. Below the rule, the EIDER-style row keeps the selector but drops the candidates that only the sentence pass proposes, and the classifier row labels every type-compatible pair of the same predicted entities. The PubMedBERT classifier uses PubTator3 entities \citep{wei2024pubtator}. GLiM is run from its released code with gold entities, which the other rows do not receive. Both stay below the full pipeline of Qwen3.5-27B.}}
\label{tab:ladder}
\begin{tabular}{lccc@{\hskip 10pt}c@{\hskip 10pt}cc}
\toprule
System & P & R & F1 & Pair F1 & $\PrecSup$ & $\FoneSup$ \\
\midrule
\multicolumn{7}{l}{\textit{Qwen3.5-27B}} \\
Base, 0-shot & 0.32 & 0.28 & 0.30 & 0.51 & 0.43 & 0.36 \\
Base, few-shot & 0.38 & 0.44 & 0.41 & 0.56 & 0.43 & 0.45 \\
Fine-tuned, standard target & 0.50 & 0.42 & 0.46 & 0.60 & 0.54 & 0.47 \\
Fine-tuned, evidence-anchored target & 0.49 & \textbf{0.52} & 0.50 & 0.62 & 0.51 & 0.50 \\
\quad + sentence pass + local-evidence selector & \textbf{0.59} & 0.47 & \textbf{0.53} & \textbf{0.65} & \textbf{0.68} & \textbf{0.53} \\
\cmidrule(lr){1-7}
\rev{\quad selector on whole-document candidates only (EIDER-style)} & \rev{0.64} & \rev{0.39} & \rev{0.49} & \rev{0.59} & \rev{0.69} & \rev{0.44} \\
\rev{PubMedBERT pair classifier, same entities} & \rev{0.44} & \rev{0.48} & \rev{0.46} & \rev{0.63} & \rev{0.52} & \rev{0.52} \\
\midrule
\multicolumn{7}{l}{\textit{Qwen3.5-9B}} \\
Base, 0-shot & 0.35 & 0.18 & 0.24 & 0.41 & 0.46 & 0.27 \\
Base, few-shot & 0.34 & 0.28 & 0.30 & 0.49 & 0.48 & 0.38 \\
Fine-tuned, standard target & 0.42 & 0.37 & 0.39 & 0.51 & 0.42 & 0.38 \\
Fine-tuned, evidence-anchored target & 0.44 & \textbf{0.43} & 0.44 & 0.56 & 0.47 & 0.43 \\
\quad + sentence pass + local-evidence selector & \textbf{0.56} & 0.39 & \textbf{0.46} & \textbf{0.59} & \textbf{0.66} & \textbf{0.48} \\
\cmidrule(lr){1-7}
\rev{\quad selector on whole-document candidates only (EIDER-style)} & \rev{0.58} & \rev{0.33} & \rev{0.42} & \rev{0.54} & \rev{0.68} & \rev{0.40} \\
\rev{PubMedBERT pair classifier, same entities} & \rev{0.46} & \rev{0.43} & \rev{0.45} & \rev{0.60} & \rev{0.55} & \rev{0.50} \\
\midrule
\multicolumn{7}{l}{\textit{DeepSeek-v4-pro (base; the same selector)}} \\
Few-shot, one pass & 0.41 & \textbf{0.42} & 0.42 & 0.55 & 0.46 & 0.44 \\
\quad + sentence pass + local-evidence selector & \textbf{0.54} & 0.38 & \textbf{0.45} & \textbf{0.60} & \textbf{0.64} & \textbf{0.45} \\
\cmidrule(lr){1-7}
\rev{\quad selector on whole-document candidates only (EIDER-style)} & \rev{0.55} & \rev{0.33} & \rev{0.42} & \rev{0.56} & \rev{0.63} & \rev{0.39} \\
\midrule
\multicolumn{7}{l}{\rev{\textit{Claude-Sonnet-5.5 (base; the same selector)}}} \\
\rev{Few-shot, one pass} & \rev{0.52} & \rev{0.41} & \rev{0.46} & \rev{0.60} & \rev{0.60} & \rev{0.48} \\
\rev{\quad + sentence pass + local-evidence selector} & \rev{\textbf{0.56}} & \rev{\textbf{0.43}} & \rev{\textbf{0.49}} & \rev{\textbf{0.65}} & \rev{\textbf{0.70}} & \rev{\textbf{0.52}} \\
\midrule
\multicolumn{7}{l}{\rev{\textit{Other systems}}} \\
\rev{PubMedBERT pair classifier (PubTator3 entities)} & \rev{0.48} & \rev{0.43} & \rev{0.45} & \rev{0.59} & \rev{0.54} & \rev{0.49} \\
\rev{GLiM (gold entities)} & \rev{0.35} & \rev{0.62} & \rev{0.45} & \rev{0.61} & \rev{0.39} & \rev{0.49} \\
\bottomrule
\end{tabular}
\end{table}

\noindent \textbf{The ladder} Table~\ref{tab:ladder} adds the parts one at a time. On Qwen3.5-27B, anchoring the targets to their evidence sentences adds 0.04 F1 over the standard target, from 0.46 to 0.50. Adding the sentence pass raises $\RecSup$ from 0.48 to 0.61 and, left unselected, gives 0.54 F1; selecting the pool by agreement of the two passes instead collapses $\RecSup$ to 0.19, as in Table~\ref{tab:ladder-abl}. The local-evidence selector keeps 0.53 F1, 0.03 above the single anchored pass and 0.07 above the standard fine-tune, and it is the only selection rule that raises precision on supporting-entity relations without collapsing their recalls, from 0.51 to 0.68. \rev{Over three training seeds with four runs each, the full pipeline exceeds the standard fine-tune by 0.10 F1 for Qwen3.5-9B and by 0.06 F1 for Qwen3.5-27B. The full pipeline beats the anchored pass in every run and every seed, by 0.011 to 0.049 F1 (Appendix~\ref{app:runs}).}
The unselected pool and the graph filtered by the selector are two operating points on the same candidates. We report the selected graph as the default configuration: the two are statistically indistinguishable under the main convention, the selected graph leads under the stricter convention and on validation, and it removes most unresolvable predictions (302 to 39). The same recipe carries Qwen3.5-9B from 0.39 to 0.46, and the pipeline built on the anchored 9B exceeds the same pipeline on the un-anchored one by 0.04. Reading twice beats reading many times: the 17-output sampling pool of the anchored 27B, selected by the same selector, reaches 0.49. The variants that did not help are listed in Appendix~\ref{app:more}. The gain is confined to relations whose entities share a sentence. \rev{Relations whose entities never share a sentence get worse, for example from 0.40 to 0.35 F1 for Qwen3.5-27B} (Appendix~\ref{app:more}).
On the base DeepSeek-v4-pro, the sentence pass and the selector gain 0.03 F1 both 0-shot, from 0.38 to 0.41, and few-shot, from 0.42 to 0.45, with precision rising by 0.10 and 0.13.

\noindent \textbf{Does the gain land where the diagnosis says?} The sentence pass raises the recall of supporting-entity relations over the single anchored pass by 0.12 for Qwen3.5-27B (95\% CI 0.07 to 0.18) and by 0.13 for Qwen3.5-9B (0.08 to 0.17). The selector then raises precision on the same class over the unselected pool by 0.16 (0.12 to 0.21) and 0.20 (0.13 to 0.26). For DeepSeek-v4-pro, the full pipeline raises the same precision over its single pass by 0.18 (0.08 to 0.27). Every one of these intervals excludes zero (2{,}000 document-clustered bootstrap resamples over test documents).

\section{Related Work}
\label{sec:related}

\noindent \textbf{LLM-based knowledge graph construction} LLMs are now the standard front end for turning documents into graphs, whether the graph serves retrieval \citep{edge2024local,gutierrez2024hipporag}, enrichment of a curated resource \citep{lu2026karma}, or extraction from long scientific documents \citep{khalighinejad2024extracting,xue2024autore}. When recall matters, these pipelines generate more than once and keep what recurs: Knowledge Vault fuses extractors by agreement \citep{dong2014vault}, self-consistency votes over samples \citep{wang2023selfconsistency}, sampling-and-selection schemes score document-level candidates by how often they are generated \citep{zubillaga2026thinktwice}, and L3X pairs recall-oriented retrieval-augmented generation with a scrutiny stage \citep{singhania2024recall}. All of them treat what a single pass misses as noise that repetition averages out, and treat generation frequency as a proxy for reliability. We show that the missing edges have a document-level structure---they are the ones that do not touch the protagonist---and that generation frequency tracks that same structure, which is why vote-based selection cannot repair it (Section~\ref{sec:results}).

\noindent \textbf{Document-level relation extraction} Supervised document-level RE classifies every type-compatible entity pair with the whole document as context, on DocRED and its re-annotation \citep{yao2019docred,tan2022redocred,zhou2021atlop} and, in the biomedical domain, on BioRED \citep{luo2022biored}, where PubMedBERT-style pair classifiers \citep{gu2021pubmedbert} remain the strongest systems \citep{lai2023biorex,islamaj2024overview}. LLM variants either \rev{prompt or fine-tune the LLM to generate the full graph \citep{xue2024autore,zheng2024plrte}} or use the LLM to refine a classifier's candidates \rev{\citep{li2024lmrc,zhang2025refiner,zhang2025entitypair,fang2025glim}}. \rev{EIDER \citep{xie2022eider} also extracts from evidence sentences alongside the full document, but it uses the local view to re-score pairs, while we use it to add candidates.}
The biomedical error analyses come closest to our finding: in a manual sample of 40 BioREx errors, 83\% involve an entity mentioned only once, and of the BioCreative~VIII test relations that at least half of the participating systems missed, 52\% contain such an entity \citep{lai2023biorex,islamaj2024overview}. Both stop at mention frequency. We show that frequency is a proxy for a document role---once the protagonist is controlled, how often a relation is stated no longer predicts recall---and that the discriminative classifier also exhibits a gap as the generative extractors, so the cause is not the decoding scheme.

\section{Conclusion}
\label{sec:conclusion}

In summary, this work identifies document-level salience as a systematic influence on LLM relation extraction. Across datasets and model scales, relations between supporting entities are recovered less reliably than those involving the protagonist. Matched counterfactuals show that changing document-level entity roles alters relation reporting while the local evidence remains fixed. Decision-level probes and activation interventions implicate entity selection at relation initiation, while steering experiments show that increasing entity participation does not reliably improve correct-relation recovery. Motivated by this distinction, our pipeline separates evidence-anchored candidate generation from local-evidence selection. On BioRED, it improves Qwen3.5-27B from 0.46 to 0.53 relation F1 over standard fine-tuning and raises supporting-entity pair precision from 0.54 to 0.68 \rev{with no significant change in its recall}. These findings support separating candidate generation from evidence-based selection in LLM knowledge graph extraction. Extending these gains to cross-sentence relations remains an open challenge.

\label{sec:mainend}
\clearpage

\subsection*{Use of large language models}
In this work, we used generative AI tools for editing a research paper to improve readability.
We have not used generative AI tools for helping develop theoretical models or conceptual frameworks, assisting with translation, cleaning and reformatting dataset, supporting qualitative and thematic data analysis, interpreting results, proposing or refining hypotheses, designing or providing feedback on research methodology or experiments, implementing methods,
and generating synthetic data sets, formulating mathematical claims, providing critical ingredients for proving mathematical claims, assisting in the writing of proofs, are not applicable to this work.
We have reviewed all parts polished by AI. We take responsibility for the final content of this work, including text, claims or artifacts produced with the aid of generative AI.

\subsection*{Reproducibility statement}
Section~\ref{sec:results} states the experimental setting, and Appendix~\ref{app:setup} gives the fine-tuning hyperparameters, the selector's backbone, training data and frozen threshold, the construction of the candidate pools, and the scoring convention, including which predictions are discarded and how the per-class and pair-level columns are defined. Every selection choice was frozen on the validation split before the single test run, and the decoding noise floor is stated in the same appendix. Appendix~\ref{app:stats} documents the controlled interventions behind Section~\ref{sec:benchmark}, and Appendix~\ref{app:mech} the intervention sites, uncertainty estimates and per-model panels behind the mechanistic analysis. The prompt templates, the target format of the evidence-anchored fine-tune, and the definition of every reported metric are given in the appendices, so that each number can be traced to the procedure that produced it.

\clearpage
\appendix
\raggedbottom
\makeatletter\setlength{\@fptop}{0pt}\setlength{\@fpsep}{14pt}\setlength{\@fpbot}{0pt plus 1fil}\makeatother

\section{Additional statistical analysis}
\label{app:stats}

\begin{table}[htbp]
\centering
\small
\setlength{\tabcolsep}{3.5pt}
\caption{The two classes of relation scored separately for the extractors of Table~\ref{tab:benchmark}: $F_1$ in the upper block, which is what Figure~\ref{fig:split} plots, and recall in the lower block. $\Delta$ is the $F_1$ gap and $\Delta_R$ the recall gap, both in percentage points. Every cell of both blocks is positive. On BioRED, few-shot Qwen3.5-9B and 0-shot Qwen3.5-27B coincide in the upper block by chance: their per-class precision and recall are almost exchanged.}
\label{tab:split}
\begin{tabular}{llccc@{\hskip 8pt}ccc@{\hskip 8pt}ccc}
\toprule
& & \multicolumn{3}{c}{BioRED} & \multicolumn{3}{c}{BC5CDR} & \multicolumn{3}{c}{Re-DocRED} \\
\cmidrule(lr){3-5} \cmidrule(lr){6-8} \cmidrule(lr){9-11}
Model & Prompt & $\FonePro$ & $\FoneSup$ & $\Delta$ & $\FonePro$ & $\FoneSup$ & $\Delta$ & $\FonePro$ & $\FoneSup$ & $\Delta$ \\
\midrule
Qwen3.5-9B & 0-shot & 0.39 & 0.11 & 28 & 0.38 & 0.17 & 21 & 0.20 & 0.10 & 11 \\
Qwen3.5-9B & few-shot & 0.43 & 0.19 & 24 & 0.31 & 0.15 & 17 & 0.26 & 0.16 & 11 \\
Qwen3.5-27B & 0-shot & 0.43 & 0.19 & 24 & 0.58 & 0.35 & 23 & 0.29 & 0.15 & 14 \\
Qwen3.5-27B & few-shot & 0.52 & 0.31 & 21 & 0.66 & 0.43 & 23 & 0.34 & 0.20 & 15 \\
DeepSeek-v4-pro & 0-shot & 0.54 & 0.24 & 31 & 0.64 & 0.50 & 14 & 0.30 & 0.14 & 17 \\
DeepSeek-v4-pro & few-shot & 0.56 & 0.29 & 26 & 0.69 & 0.52 & 16 & 0.38 & 0.21 & 17 \\
\midrule
& & $\RecPro$ & $\RecSup$ & $\Delta_R$ & $\RecPro$ & $\RecSup$ & $\Delta_R$ & $\RecPro$ & $\RecSup$ & $\Delta_R$ \\
\midrule
Qwen3.5-9B & 0-shot & 0.32 & 0.08 & 24 & 0.28 & 0.10 & 18 & 0.16 & 0.06 & 10 \\
Qwen3.5-9B & few-shot & 0.42 & 0.16 & 26 & 0.20 & 0.09 & 12 & 0.21 & 0.10 & 11 \\
Qwen3.5-27B & 0-shot & 0.43 & 0.17 & 27 & 0.50 & 0.24 & 26 & 0.23 & 0.09 & 14 \\
Qwen3.5-27B & few-shot & 0.59 & 0.33 & 27 & 0.63 & 0.34 & 28 & 0.28 & 0.13 & 15 \\
DeepSeek-v4-pro & 0-shot & 0.54 & 0.19 & 34 & 0.71 & 0.50 & 21 & 0.23 & 0.08 & 15 \\
DeepSeek-v4-pro & few-shot & 0.61 & 0.28 & 33 & 0.80 & 0.55 & 24 & 0.31 & 0.14 & 18 \\
\bottomrule
\end{tabular}
\end{table}

\begin{table}[htbp]
\centering
\small
\setlength{\tabcolsep}{5pt}
\caption{Why relations are missed (BioRED test, relations whose entities co-occur in at least two sentences). Values in the miss rows are fractions of the missed relations; the indented row is the share of misses in which the rarer entity was linked to the protagonist instead; $n$ is the number of gold relations in each class after this restriction, Recall is over those $n$, and the remaining rows partition the missed ones.}
\label{tab:anatomy}
\begin{tabular}{lcccccc}
\toprule
& \multicolumn{2}{c}{Qwen3.5-9B} & \multicolumn{2}{c}{Qwen3.5-27B} & \multicolumn{2}{c}{DeepSeek-v4-pro} \\
\cmidrule(lr){2-3} \cmidrule(lr){4-5} \cmidrule(lr){6-7}
& 0-shot & few-shot & 0-shot & few-shot & 0-shot & few-shot \\
\midrule
\multicolumn{7}{l}{\textit{Supporting-entity relations} ($n = 105$)} \\
Recall & 0.18 & 0.30 & 0.32 & 0.59 & 0.35 & 0.50 \\
Entity never emitted & 0.42 & 0.40 & 0.24 & 0.19 & 0.34 & 0.26 \\
Entities emitted, pair not linked & 0.30 & 0.22 & 0.46 & 0.42 & 0.32 & 0.30 \\
\quad rarer entity linked to protagonist instead & 0.09 & 0.18 & 0.27 & 0.28 & 0.19 & 0.21 \\
Pair linked, wrong relation type & 0.28 & 0.38 & 0.30 & 0.40 & 0.34 & 0.43 \\
\midrule
\multicolumn{7}{l}{\textit{Protagonist relations} ($n = 155$)} \\
Recall & 0.28 & 0.37 & 0.39 & 0.58 & 0.48 & 0.59 \\
Entity never emitted & 0.29 & 0.25 & 0.18 & 0.11 & 0.19 & 0.17 \\
Entities emitted, pair not linked & 0.35 & 0.32 & 0.40 & 0.43 & 0.43 & 0.40 \\
Pair linked, wrong relation type & 0.36 & 0.43 & 0.41 & 0.46 & 0.38 & 0.43 \\
\bottomrule
\end{tabular}
\end{table}

\noindent \textbf{The role, not the number of sentences the two entities share} Two counts must be kept apart. The \emph{mention count} of an entity is how often that entity appears in the document; it is a property of an entity, and it defines the protagonist ($p(d) = \arg\max_{e} m_d(e)$). The \emph{co-occurrence sentence count} of a relation is the number of sentences in which its two entities both appear; it is a property of a relation, and it measures how much textual evidence the document offers for that one relation. The two are distinct: the two supporting entities of one relation can co-occur in three sentences, while the two entities of a relation involving a protagonist mentioned nine times co-occur in only one. Repetition of the second kind is the obvious alternative explanation of the gap, and it fails. Protagonist recall does not rise with the co-occurrence sentence count (0.54, 0.43, and 0.51 for relations whose entities co-occur in one, two, and three or more sentences), whereas the recall of supporting-entity relations does (0.17, 0.29, and 0.43; protagonist~$\times$~co-occurrence interaction $p = 0.03$ for 0-shot DeepSeek-v4-pro), so the recall gap is widest where the evidence is thinnest: 37 points for relations whose entities co-occur once and 8 points for relations stated three or more times. A logistic regression on the 704 same-sentence gold relations of BioRED test that holds co-occurrence sentence count, the mention count of the rarer entity, position, and relation type fixed keeps the protagonist term significant in every fit and the co-occurrence term in none; the fits are in Table~\ref{tab:regression}. Repetition is what a supporting-entity relation needs in order to be extracted, and what a protagonist relation does not need.

\begin{figure}[htbp]
\centering
\includegraphics[width=0.55\textwidth]{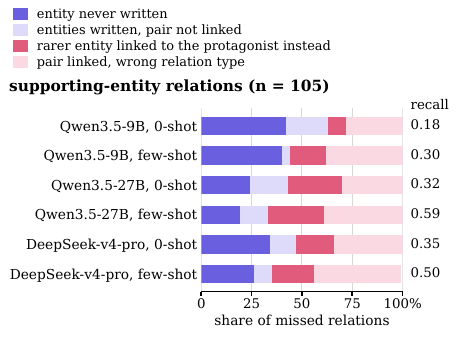}
\caption{Why a supporting-entity relation is missed on BioRED test, among relations whose entities co-occur in at least two sentences: each bar partitions the missed relations of one extractor by failure type, and the right column is that extractor's recall over these relations. The numbers, including those for protagonist relations, are in Table~\ref{tab:anatomy}.}
\label{fig:anatomy}
\end{figure}

\noindent \textbf{How a supporting-entity relation is lost} Figure~\ref{fig:anatomy} classifies the misses on BioRED among relations whose entities co-occur in at least two sentences, so that a miss cannot be blamed on the relation being hard to find. A supporting-entity relation is lost in one of three ways: its rarer entity is never emitted (0.19--0.42 of misses), the two entities are emitted but not linked (0.22--0.46), or the pair is linked with the wrong type (0.28--0.43). In the middle case the extractor almost always gives the rarer entity a different partner: it does so in 0.97, 0.99, and 0.82 of these misses for the anchored Qwen3.5-27B, the standard-target Qwen3.5-9B, and 0-shot DeepSeek-v4-pro. That substitute partner sits near the top of the document's mention ranking, on average at position 1.8, 2.3, and 1.9, where the true partner sits at 4.9, 4.1, and 3.9 and an entity drawn at random from those the extractor emitted sits at 9.7, 8.9, and 6.9; it is the protagonist itself in 0.59, 0.63, and 0.61 of the substitutions. Protagonist relations are substituted at the same rate (0.96, 0.98, 0.78), but their substitutes sit lower (3.6, 3.2, 4.5); the comparison is one-sided there, because the true partner of a protagonist relation already occupies position 1, so no substitute can be more prominent. What the two classes share is that the substitute is drawn from the prominent end of the document rather than at random.

\noindent \textbf{Details of the error profile} The numbers behind Figures~\ref{fig:split} and~\ref{fig:anatomy} are in Tables~\ref{tab:split} and~\ref{tab:anatomy}. Across models, recall of a gold relation rises with the number of sentences in which its entities co-occur (for 0-shot DeepSeek-v4-pro, 0.31 for pairs that never share a sentence, 0.32 for one shared sentence, 0.36 for two, and 0.49 for three or more), and the share of gold entities written down rises with mention count (0.67, 0.80, 0.86, and 0.96 for one, two, three to four, and five or more mentions). Exemplars raise both recalls in every cell of Table~\ref{tab:split} except Qwen3.5-9B on BC5CDR, where both fall; within a corpus, higher recall does not close the gap: on BioRED, few-shot DeepSeek-v4-pro has the highest $\RecPro$ (0.61) but also the largest recall gap (33 points, against 27 for few-shot Qwen3.5-27B). In Table~\ref{tab:anatomy}, the share of not-linked misses in which the rarer entity was linked to the protagonist is 58\% (Qwen3.5-27B 0-shot), 67\% (few-shot), 59\% (DeepSeek-v4-pro 0-shot), and 69\% (few-shot), and for Qwen3.5-9B, which never emits the rarer entity in 40--42\% of its misses, 31\% and 81\%. Exemplars raise the recall of supporting-entity relations by 12--27 points and protagonist recall by 9--19, and move misses from omission toward mislabeling (the wrong-type share rises by 9--10 points for supporting-entity relations and 5--7 for protagonist relations). Protagonist relations have their entity emitted more often (never emitted in 11--29\% of their misses, against 19--42\% for supporting-entity relations).

\noindent \textbf{Controlled interventions} Table~\ref{tab:controls} collects the interventions summarized in the main text; each row changes one factor and leaves everything else fixed. \emph{Attention crowding}: for DeepSeek-v4-pro, every mention of the protagonist is replaced by a placeholder of equal length (\texttt{[MASK]} padded to the mention's length). The model then almost stops proposing protagonist relations (413 down to 59 0-shot and 498 down to 21 few-shot; $\RecPro$ 0.54 down to 0.07 and 0.61 down to 0.01) and proposes more supporting-entity relations instead (359 up to 469, and 496 up to 644), but the number of correct ones does not rise (109 against 98, and 156 against 154), so the recall of supporting-entity relations is unchanged 0-shot (0.19 and 0.18) and few-shot (0.28 and 0.28) while its precision falls (0.30 to 0.21, and 0.31 to 0.24). \emph{Prompt misreading}: an instruction not to organize the graph around the main entity is added to the prompt; the recall of supporting-entity relations moves by $+0.03$ 0-shot and $-0.03$ few-shot. \emph{Entity recognition}: supplying the gold entity list raises the recall of supporting-entity relations by at most 10 points (Qwen3.5-9B from 0.08 to 0.18, Qwen3.5-27B from 0.17 to 0.23, DeepSeek-v4-pro from 0.19 to 0.21) and leaves a gap of 19--28 points, against 24--34 without it; for Qwen3.5-27B the gap does not narrow at all (27 points before and 28 after), and for DeepSeek-v4-pro it narrows only because protagonist recall falls from 0.54 to 0.47, not because the recall of supporting-entity relations rises. \emph{Autoregressive decoding}: a PubMedBERT pair classifier \citep{gu2021pubmedbert}, trained on the BioRED training set in the style of BioREx \citep{lai2023biorex}, given the gold entities and scoring every type-compatible pair, shows $\RecPro$ 0.66 and $\RecSup$ 0.47 on BioRED test (a recall gap of 19 points), against 29 points for both the standard-target Qwen3.5-9B and the anchored Qwen3.5-27B fine-tuned on the same data and scored on the same split; the classifier's gap is narrower than theirs, not absent. \emph{Training signal}: a Qwen3.5-9B student fine-tuned on the gold relations that a Qwen3.5-9B teacher recovered when prompted once per sentence (the recovered set is 50\% of the training gold, and it is short of relations on rarely mentioned entities) recovers fewer supporting-entity relations than the model fine-tuned on all of the gold ($\RecSup$ 0.15 against 0.24) at a similar gap (27 against 29 points); the evidence that the gap follows the training targets is the controlled deletion of Table~\ref{tab:intervention}, not this run. Two further regression results belong here: in Table~\ref{tab:regression}, mention count reaches significance in 2 of the 5 fits and position in 3, all of them fine-tuned Qwen3.5 fits and neither for 0-shot DeepSeek-v4-pro; and in a separate specification on the fine-tuned models, how common a concept is in the training corpus does not favor recall (odds ratio per log-unit of corpus frequency 0.76 for Qwen3.5-9B, $p = 0.01$, and 0.82 for Qwen3.5-27B, $p = 0.12$, the wrong direction for a frequency account) and the novelty label is non-significant.

\begin{table}[htbp]
\centering
\footnotesize
\setlength{\tabcolsep}{3pt}
\caption{Controlled interventions on BioRED. Each row changes one factor; $\RecSup$ is the recall of supporting-entity relations and $\Delta_R = \RecPro - \RecSup$ in percentage points, the recall gap of the lower block of Table~\ref{tab:split}. The upper block leaves the gap in place or narrows it by at most a quarter; in the lower block the gap moves with the training targets: it changes when their protagonist share changes and stays put under random deletion.}
\label{tab:controls}
\begin{tabular}{@{}>{\raggedright\arraybackslash}p{2.2cm}>{\raggedright\arraybackslash}p{4.3cm}>{\raggedright\arraybackslash}p{3.4cm}>{\raggedright\arraybackslash}p{3.3cm}@{}}
\toprule
Hypothesis & Intervention & Model & Before $\to$ after \\
\midrule
Attention crowding & mask every protagonist mention & DeepSeek-v4-pro, 0-shot / few-shot & $\RecSup$ 0.19$\to$0.18 / 0.28$\to$0.28 \\
Prompt misread & instruct: do not build around the main entity & DeepSeek-v4-pro, 0-shot / few-shot & $\Delta_R$ 34$\to$30 / 33$\to$33 \\
Entity recognition & supply the gold entity list & Qwen3.5-9B / Qwen3.5-27B / DeepSeek-v4-pro, 0-shot & $\Delta_R$ 24$\to$19 / 27$\to$28 / 34$\to$26 \\
Autoregressive decoding & pair classifier, gold entities, all pairs & PubMedBERT & $\Delta_R$ = 19 \\
\midrule
Training signal & distill from a sentence-by-sentence teacher & Qwen3.5-9B & $\Delta_R$ 29$\to$27 \\
Training distribution & remove 25\% of targets: at random & Qwen3.5-9B & $\Delta_R$ 14$\to$12 \\
 & \quad only protagonist relations & Qwen3.5-9B & $\Delta_R$ 14$\to$1 \\
 & \quad only supporting-entity relations & Qwen3.5-9B & $\Delta_R$ 14$\to$15 \\
Training corpus & fine-tune on Re-DocRED (25\% protagonist) & Qwen3.5-9B & $\Delta_R$ 10$\to$7 \\
\bottomrule
\end{tabular}
\end{table}

\noindent \textbf{Score readout and training distribution} Table~\ref{tab:nexttoken} gives the next-token readout for both fine-tuned Qwen3.5 models, with the whole document or only the evidence sentence as input. In every row a fabricated protagonist relation and a true supporting-entity relation are indistinguishable (AUC 0.46--0.49), and the model separates true from fabricated relations less well among protagonist pairs (AUC 0.55--0.60) than among the others (0.67--0.74); in a regression of the log-probability on protagonist and truth indicators, touching the protagonist is worth $+0.32$ (Qwen3.5-27B) and $+0.37$ (Qwen3.5-9B) against $+0.36$ and $+0.40$ for being true. Table~\ref{tab:baserate} gives the annotation base rates on all three splits. Table~\ref{tab:intervention} gives the full training-distribution intervention: the three runs share text, prompts, entity lists, and hyperparameters and differ only in which 25\% of the target relations are deleted; the protagonist-only deletion removes 55\% of the protagonist targets (protagonist share 0.46 before the deletion and 0.27 after) and is the only run in which the protagonist odds ratio falls below 1 (0.92, against 1.65--1.86 in the other three) and the only one in which the gap nearly disappears (14 points down to 1, against 12 under random deletion and 15 when supporting-entity targets are deleted instead); these odds ratios refit the specification of Table~\ref{tab:regression} on the 823 same-sentence gold relations of the validation split, where no single run's odds ratio is significant on its own, so the recall gap is the primary reading. The protagonist~$\times$~co-occurrence interaction of Table~\ref{tab:regression} is significant for 0-shot DeepSeek-v4-pro ($p = 0.03$) and not for fine-tuned Qwen3.5-27B with anchors ($p = 0.67$), although in that fit too the number of shared sentences stops predicting recall once the protagonist term is included. Across corpora: on Re-DocRED, where 25\% of gold relations touch the protagonist, Qwen3.5-9B goes from a 10-point gap 0-shot to 7 points after fine-tuning on its training set; fine-tuning on BioRED, where 46\% of training targets touch the protagonist, leaves the gap at 23--30 points on test for the four fine-tuned Qwen3.5 configurations and at 14 points on validation for the Qwen3.5-9B baseline of Table~\ref{tab:intervention}. The two corpora differ in overall recall, so the two gaps are reported side by side rather than compared. The base models, which saw neither training set, show the gap on both corpora before any training on the target corpus: 24--34 points on BioRED and 10--18 on Re-DocRED, where recall is much lower throughout ($\RecPro$ 0.15--0.31 against 0.32--0.61). These experiments do not identify the training origin of that tendency.

\begin{table}[htbp]
\centering
\small
\footnotesize
\setlength{\tabcolsep}{3pt}
\caption{Logistic regression of recall on the 704 same-sentence gold relations of BioRED test, one fit per extractor (the Qwen3.5 rows are fine-tuned on BioRED train); odds ratios with document-clustered standard errors ($^{*}$: $p<0.05$). The last column is the pseudo-$R^2$. Co-occurrence sentence count and mention count enter as logarithms (odds ratio per factor $e$). Position is the relative position of the first co-occurrence; Association is the relation type indicator. Without the protagonist term (mention count retained) the co-occurrence odds ratio is 0.9--1.5 and never significant. With a protagonist~$\times$~co-occurrence interaction, 0-shot DeepSeek-v4-pro gives protagonist 14.9$^{*}$, co-occurrences 2.9, interaction 0.20$^{*}$ ($p = 0.03$); for the anchored Qwen3.5-27B the interaction is 1.3 ($p = 0.67$).}
\label{tab:regression}

\begin{tabular}{@{}lcccccc@{}}
\toprule
Extractor & Protagonist & Co-occurrences & Mentions & Position & Association & $R^2$ \\
\midrule
DeepSeek-v4-pro, 0-shot & 3.60$^{*}$ & 0.80 & 1.51 & 0.89 & 0.31$^{*}$ & 0.13 \\
Qwen3.5-9B, standard target & 3.43$^{*}$ & 1.03 & 1.19 & 0.39$^{*}$ & 0.46$^{*}$ & 0.13 \\
Qwen3.5-27B, standard target & 1.99$^{*}$ & 0.95 & 2.69$^{*}$ & 0.48 & 0.71 & 0.20 \\
Qwen3.5-27B, anchored target & 2.95$^{*}$ & 0.72 & 1.95$^{*}$ & 0.27$^{*}$ & 0.31$^{*}$ & 0.16 \\
Qwen3.5-27B, anchored, sentence pass & 2.32$^{*}$ & 1.25 & 1.60 & 0.34$^{*}$ & 0.28$^{*}$ & 0.17 \\
\bottomrule
\end{tabular}
\end{table}

\begin{revblock}
\noindent \textbf{Evidence strength} The number of shared sentences counts the evidence for a relation but does not measure how clearly it is stated. We therefore score each same-sentence pair with the local-evidence selector, which reads only the first sentence that the two entities share, and calibrate the score on validation. We split the 704 same-sentence gold relations of BioRED test into four bins of this score and compare protagonist and supporting-entity recall within each bin. Weighted by the share of gold relations in each bin, the recall gap is 15 to 28 points in all eight systems of Table~\ref{tab:evid-strata}, against 25 to 33 points before this control. Every interval excludes zero. Stronger evidence therefore explains part of the gap but not all of it.

\noindent \textbf{Prior or bias} Protagonist pairs that share a sentence are annotated as related more often (Table~\ref{tab:baserate}), so part of the preference is a correct prior. We compare each extractor with a reader that combines the calibrated evidence score with this base rate and reports the same number of pairs. Over all pairs, this reader shows a larger gap than the extractors, 46 to 60 points against 25 to 33. The difference lies in the clearest bin. When the evidence score is at least 0.9, the reader reports both roles equally. The extractors still recover supporting-entity relations 6 to 33 points less often there, significantly in five of eight systems. The preference is therefore a prior that the model keeps applying when the evidence is clear.

\begin{table}[htbp]
\centering
\small
\footnotesize
\setlength{\tabcolsep}{5pt}
\caption{Next-token log-probability per token of a candidate relation supplied as the model's own output (BioRED validation, 100 documents; models fine-tuned on BioRED train). An OLS of the log-probability on protagonist and truth indicators with document-clustered errors gives +0.37 (protagonist) and +0.40 (true) for Qwen3.5-9B and +0.32 and +0.36 for Qwen3.5-27B, all $p < 0.001$. Decoys are type-compatible co-mentioned pairs that are not annotated. AUC is the probability that a true relation outscores a decoy within the same group; the last column compares true supporting-entity relations against fabricated protagonist relations. Cross: AUC of a true relation between two supporting-entity entities against a fabricated relation involving the protagonist.}
\label{tab:nexttoken}
\begin{tabular}{@{}llcccccccc@{}}
\toprule
& & \multicolumn{2}{c}{True} & \multicolumn{2}{c}{Fabricated} & \multicolumn{3}{c}{AUC, true vs.\ fabricated} \\
\cmidrule(lr){3-4} \cmidrule(lr){5-6} \cmidrule(lr){7-9}
Model (fine-tuned) & Input & prot. & other & prot. & other & prot. & other & cross \\
\midrule
Qwen3.5-9B & whole document & $-0.94$ & $-1.05$ & $-1.03$ & $-1.42$ & 0.58 & 0.74 & 0.49 \\
Qwen3.5-9B & one sentence & $-0.74$ & $-0.91$ & $-0.84$ & $-1.21$ & 0.60 & 0.71 & 0.46 \\
Qwen3.5-27B & whole document & $-1.02$ & $-1.12$ & $-1.11$ & $-1.45$ & 0.55 & 0.72 & 0.49 \\
Qwen3.5-27B & one sentence & $-0.64$ & $-0.79$ & $-0.73$ & $-1.02$ & 0.59 & 0.67 & 0.47 \\
\bottomrule
\end{tabular}
\end{table}

\begin{table}[htbp]
\centering
\small
\footnotesize
\caption{Annotation base rate: probability that a type-compatible entity pair is annotated as related, BioRED.}
\label{tab:baserate}
\begin{tabular}{@{}lcccc@{}}
\toprule
& \multicolumn{2}{c}{pair shares a sentence} & \multicolumn{2}{c}{pair never shares a sentence} \\
\cmidrule(lr){2-3} \cmidrule(lr){4-5}
Split & protagonist & other & protagonist & other \\
\midrule
train & 0.65 ($n$=2155) & 0.27 ($n$=5791) & 0.25 ($n$=1009) & 0.05 ($n$=13016) \\
validation & 0.67 (632) & 0.21 (1937) & 0.21 (261) & 0.06 (3991) \\
test & 0.57 (580) & 0.19 (1952) & 0.37 (268) & 0.04 (4569) \\
\bottomrule
\end{tabular}
\end{table}

\begin{table}[htbp]
\centering
\small
\footnotesize
\setlength{\tabcolsep}{3.5pt}
\caption{Training-distribution intervention (BioRED validation, Qwen3.5-9B; the fine-tuned baseline and three further runs with identical text, prompts, and hyperparameters, each with 25\% of the target relations removed). Protagonist odds ratios refit the specification of Table~\ref{tab:regression} on the 823 same-sentence gold relations of the validation split, with 95\% intervals in brackets.}
\label{tab:intervention}
\begin{tabular}{@{}lcccccc@{}}
\toprule
Training targets & prot.\ share & F1 & $\RecPro$ & $\RecSup$ & $\Delta_R$ & prot.\ odds ratio [95\% CI] \\
\midrule
all relations & 0.46 & 0.44 & 0.48 & 0.34 & 14 & 1.86 [0.89, 3.89] \\
25\% removed at random & 0.46 & 0.39 & 0.40 & 0.28 & 12 & 1.65 [0.74, 3.67] \\
25\% removed, protagonist only & 0.27 & 0.36 & 0.32 & 0.30 & 1 & 0.92 [0.50, 1.69] \\
25\% removed, supporting-entity only & 0.61 & 0.37 & 0.41 & 0.25 & 15 & 1.86 [0.83, 4.18] \\
\bottomrule
\end{tabular}
\end{table}

\begin{table}[htbp]
\centering
\revcolor
\footnotesize
\setlength{\tabcolsep}{4pt}
\caption{Recall gap ($\RecPro - \RecSup$, pair level, in points) on the 704 same-sentence gold relations of BioRED test, before and after controlling for evidence strength, with 95\% document-clustered bootstrap intervals. Evidence strength is the calibrated score of the local-evidence selector on the first shared sentence. The bins are $[0,0.3)$, $[0.3,0.6)$, $[0.6,0.9)$ and $[0.9,1]$.}
\label{tab:evid-strata}
\begin{tabular}{@{}lccc@{}}
\toprule
System & All pairs & Weighted over evidence bins & Clearest bin ($\geq 0.9$) \\
\midrule
DeepSeek-v4-pro, 0-shot & 33 & 26 [17, 36] & 25 [9, 43] \\
DeepSeek-v4-pro, few-shot & 25 & 18 [8, 28] & 13 [$-0.5$, 29] \\
Qwen3.5-27B, standard target & 26 & 17 [8, 28] & 23 [9, 41] \\
Qwen3.5-27B, anchored target & 26 & 19 [8, 28] & 7 [$-5$, 19] \\
Qwen3.5-27B, full pipeline & 27 & 15 [6, 22] & 6 [$-2$, 15] \\
Qwen3.5-9B, standard target & 30 & 23 [11, 35] & 33 [9, 55] \\
Qwen3.5-9B, anchored target & 32 & 28 [17, 37] & 31 [9, 52] \\
Qwen3.5-9B, full pipeline & 27 & 15 [5, 24] & 16 [3, 31] \\
\bottomrule
\end{tabular}
\end{table}
\end{revblock}

\section{Training and scoring details}
\label{app:setup}

\noindent \textbf{Extractor fine-tuning} Qwen3.5-9B and Qwen3.5-27B are fine-tuned with LoRA \citep{hu2021lora} of rank 32 and $\alpha = 64$ on all projection matrices, batch 4 with 2-step gradient accumulation, learning rate $10^{-4}$, warm-up over 3\% of the steps, and a maximum sequence length of 8,192 tokens, for 3 epochs (Qwen3.5-9B) or 4 epochs (Qwen3.5-27B); the standard-target and evidence-anchored fine-tunes of a model share every setting except the target. The checkpoint is chosen by validation F1, and decoding is greedy with a budget of 2,048 new tokens. The sentence pass issues one prompt per sentence, 11.5 per abstract on average (1,147 prompts for the 100 test abstracts), each containing the title, the sentence, and the unchanged schema and instructions.

\noindent \textbf{Selector} The selector is BioLinkBERT-large \citep{yasunaga2022linkbert}, trained for 4 epochs with learning rate $1 \times 10^{-5}$, batch 32, and 256 input tokens on 15,466 pairs from the BioRED training set, of which 3,906 are candidates whose endpoints resolve to no annotated concept and are added as negatives. Four seeds are trained and their scores averaged; the four validation pair-F1 values are 0.750, 0.743, 0.727, and 0.736 (mean 0.739, standard deviation 0.010). Its input renders the rarer entity first, each entity bracketed with its type, followed by the local evidence: the first sentence in which both entities are mentioned, or, for a candidate whose entities never share a sentence, the first sentence mentioning each, concatenated. At training and at inference the evidence sentence is located by the extractor's own entity strings in the document text; no annotation is used at inference. The threshold $\tau = 0.53$ is the median of the band of thresholds that are indistinguishable on the validation pool of the standard-target Qwen3.5-27B (17 sampled outputs per document), and it is reused unchanged on the two-pass pools of every extractor, including DeepSeek-v4-pro. A schema validator, which checks entity types, relation names, and type-pair signatures against the schema, is a further label-free step of the pipeline and is applied in every pipeline row. BioRED annotates exactly one relation type per entity pair, so a kept pair needs only one type; the two passes disagree about the type of 48 kept pairs on test, and the whole-document pass, which read the full context, decides them. The pair classifier of Table~\ref{tab:controls} is a separate model and remains PubMedBERT-base \citep{gu2021pubmedbert}.

\begin{algorithm}[htbp]
\caption{Candidate selection for one document}
\label{alg:selector}
\begin{algorithmic}[1]
\Require triples $A$ from the whole-document pass and $F$ from the sentence pass; selector $q$; threshold $\tau$
\State $\mathcal{C} \gets A \cup F$; for each triple in $\mathcal{C}$, $s(h, r, t) \gets$ number of passes among $A, F$ that proposed it
\State $G \gets \emptyset$
\For{each entity pair $\{h, t\}$ that appears in some triple of $\mathcal{C}$}
    \State $e \gets$ local evidence of $\{h, t\}$: the first sentence mentioning both, else the first sentence of each
    \If{$q(h, t, e) < \tau$} \textbf{continue} \Comment{not related; $q$ sees neither $r$ nor $s$}
    \EndIf
    \State $R \gets \{\, r : (h, r, t) \in \mathcal{C},\ s(h, r, t) \text{ maximal for } \{h, t\} \,\}$;\quad $R_A \gets \{\, r : (h, r, t) \in A \,\}$
    \If{$|R| > 1$ and $R \cap R_A \neq \emptyset$} $R \gets R \cap R_A$ \Comment{passes disagree: $A$ decides}
    \EndIf
    \State $G \gets G \cup \{(h, r, t) : r \in R\}$
\EndFor
\State \Return $G$
\end{algorithmic}
\end{algorithm}

\begin{table}[htbp]
\centering
\footnotesize
\setlength{\tabcolsep}{4pt}
\caption{Precision and recall behind Table~\ref{tab:benchmark}. Entity precision is the share of emitted entity strings that resolve to an annotated concept; entity recall the share of the annotated concepts that take part in a gold relation which the extractor writes down; relation precision and recall are pair-and-type exact.}
\label{tab:benchmark-full}
\begin{tabular}{@{}llcccc@{\hskip 9pt}cccc@{\hskip 9pt}cccc@{}}
\toprule
& & \multicolumn{4}{c}{BioRED} & \multicolumn{4}{c}{BC5CDR} & \multicolumn{4}{c}{Re-DocRED} \\
\cmidrule(lr){3-6} \cmidrule(lr){7-10} \cmidrule(lr){11-14}
& & \multicolumn{2}{c}{Entity} & \multicolumn{2}{c}{Relation} & \multicolumn{2}{c}{Entity} & \multicolumn{2}{c}{Relation} & \multicolumn{2}{c}{Entity} & \multicolumn{2}{c}{Relation} \\
\cmidrule(lr){3-4} \cmidrule(lr){5-6} \cmidrule(lr){7-8} \cmidrule(lr){9-10} \cmidrule(lr){11-12} \cmidrule(lr){13-14}
Model & Prompt & P & R & P & R & P & R & P & R & P & R & P & R \\
\midrule
Qwen3.5-9B & 0-shot & 0.82 & 0.56 & 0.35 & 0.18 & 0.95 & 0.37 & 0.57 & 0.22 & 0.95 & 0.68 & 0.29 & 0.08 \\
Qwen3.5-9B & few-shot & 0.81 & 0.66 & 0.34 & 0.28 & 0.94 & 0.23 & 0.63 & 0.16 & 0.96 & 0.72 & 0.36 & 0.13 \\
Qwen3.5-27B & 0-shot & 0.85 & 0.76 & 0.32 & 0.28 & 0.96 & 0.54 & 0.68 & 0.40 & 0.97 & 0.77 & 0.41 & 0.12 \\
Qwen3.5-27B & few-shot & 0.83 & 0.83 & 0.38 & 0.44 & 0.96 & 0.64 & 0.68 & 0.52 & 0.98 & 0.72 & 0.43 & 0.17 \\
DeepSeek-v4-pro & 0-shot & 0.89 & 0.79 & 0.43 & 0.34 & 0.93 & 0.79 & 0.55 & 0.63 & 0.94 & 0.80 & 0.43 & 0.12 \\
DeepSeek-v4-pro & few-shot & 0.88 & 0.84 & 0.41 & 0.42 & 0.94 & 0.83 & 0.57 & 0.71 & 0.98 & 0.88 & 0.49 & 0.18 \\
\rev{Claude-Sonnet-5.5} & \rev{0-shot} & \rev{0.97} & \rev{0.73} & \rev{0.56} & \rev{0.36} & \rev{0.94} & \rev{0.90} & \rev{0.68} & \rev{0.77} & \rev{0.99} & \rev{0.74} & \rev{0.69} & \rev{0.17} \\
\rev{Claude-Sonnet-5.5} & \rev{few-shot} & \rev{0.97} & \rev{0.80} & \rev{0.52} & \rev{0.41} & \rev{0.94} & \rev{0.91} & \rev{0.65} & \rev{0.82} & \rev{0.99} & \rev{0.83} & \rev{0.67} & \rev{0.26} \\
\bottomrule
\end{tabular}
\end{table}

\noindent \textbf{Scoring} We score the 990 of BioRED's 1,163 test relations whose two endpoints are each denoted by a mention of their own; the remainder attach to spans that the corpus normalizes to two concepts at once, which a span-grounded extractor cannot be credited for (1,042 of 1,066 on BC5CDR). Every row of Tables~\ref{tab:benchmark}, \ref{tab:ladder} and~\ref{tab:ladder-abl} is scored by the same scorer. Predicted entity strings are resolved to annotated concepts by span overlap; a prediction whose head or tail resolves to no annotated concept is discarded before scoring, for single generations and for pipeline rows alike, so no row gains precision from a resolution failure that another row pays for. The final triples of a pipeline row are serialized in the format of a single generation and scored by that same code path. F1 requires the entity pair and the relation type to match. Pair F1 ignores the relation type and scores the unordered pair alone. The per-class columns split gold and predicted pairs by whether the protagonist is one of the two endpoints, and report recall, precision, and F1 within each class, which are reported in Table~\ref{tab:perclass}. Because discarding unresolvable predictions is one of two defensible conventions, Table~\ref{tab:unres} repeats the pair-level column with those predictions kept in the precision denominator. Two greedy runs of one checkpoint differ by up to 0.03 F1 with the composition of the decoding batch. \rev{Appendix~\ref{app:runs} therefore repeats the fine-tuned systems over three training seeds with four decoding runs each and reports intervals for every F1 difference.}

\begin{table}[htbp]
\centering
\footnotesize
\setlength{\tabcolsep}{4pt}
\caption{Per-class pair-level metrics for the ladder rows of Table ~\ref{tab:ladder}, BioRED test. Gold and predicted pairs are split by whether the protagonist is one of the two endpoints (431 protagonist pairs and 559 supporting-entity pairs of 990). The relation type is ignored, as in the Pair F1 column of Table~\ref{tab:ladder}.}
\label{tab:perclass}
\begin{tabular}{lcccccc}
\toprule
System & $\RecPro$ & $\RecSup$ & $\PrecPro$ & $\PrecSup$ & $\FonePro$ & $\FoneSup$ \\
\midrule
\multicolumn{7}{l}{\textit{Qwen3.5-27B}} \\
Base, 0-shot & 0.67 & 0.31 & 0.68 & 0.43 & 0.67 & 0.36 \\
Base, few-shot & 0.74 & 0.46 & 0.64 & 0.43 & 0.69 & 0.45 \\
Fine-tuned, standard target & 0.71 & 0.42 & 0.84 & 0.54 & 0.77 & 0.47 \\
Fine-tuned, evidence-anchored target & 0.80 & 0.48 & 0.74 & 0.51 & 0.77 & 0.50 \\
\quad + sentence pass + local-evidence selector & 0.75 & 0.44 & 0.82 & 0.68 & 0.79 & 0.53 \\
\midrule
\multicolumn{7}{l}{\textit{Qwen3.5-9B}} \\
Base, 0-shot & 0.46 & 0.19 & 0.77 & 0.46 & 0.57 & 0.27 \\
Base, few-shot & 0.58 & 0.31 & 0.64 & 0.48 & 0.61 & 0.38 \\
Fine-tuned, standard target & 0.65 & 0.34 & 0.71 & 0.42 & 0.68 & 0.38 \\
Fine-tuned, evidence-anchored target & 0.74 & 0.39 & 0.69 & 0.47 & 0.71 & 0.43 \\
\quad + sentence pass + local-evidence selector & 0.65 & 0.38 & 0.80 & 0.66 & 0.72 & 0.48 \\
\midrule
\multicolumn{7}{l}{\textit{DeepSeek-v4-pro}} \\
Few-shot, one pass & 0.74 & 0.41 & 0.64 & 0.46 & 0.69 & 0.44 \\
\quad + sentence pass + local-evidence selector & 0.71 & 0.34 & 0.85 & 0.64 & 0.77 & 0.45 \\
\bottomrule
\end{tabular}
\end{table}

\begin{table}[htbp]
\centering
\footnotesize
\setlength{\tabcolsep}{5pt}
\caption{Robustness of the pair-level column to the treatment of predictions whose endpoints resolve to no annotated concept. The main convention discards them; the middle column keeps them in the precision denominator. Under that convention the full pipeline is ahead of the unselected pool by 0.06 pair F1 (95\% CI 0.02 to 0.10), because most of what the selector removes is unresolvable.}
\label{tab:unres}
\begin{tabular}{lccc}
\toprule
System & Pair F1 & Pair F1, unresolved as FP & unresolved predictions \\
\midrule
Qwen3.5-27B, anchored target, one pass & 0.62 & 0.58 & 125 \\
\quad + schema validator & 0.63 & 0.60 & 116 \\
Qwen3.5-27B, union of the two passes & 0.66 & 0.58 & 302 \\
Qwen3.5-27B, full pipeline & 0.65 & 0.64 & 39 \\
Qwen3.5-9B, full pipeline & 0.59 & 0.58 & 28 \\
DeepSeek-v4-pro few-shot, one pass & 0.55 & 0.49 & 263 \\
DeepSeek-v4-pro few-shot, full pipeline & 0.60 & 0.59 & 42 \\
DeepSeek-v4-pro 0-shot, one pass & 0.54 & 0.48 & 213 \\
DeepSeek-v4-pro 0-shot, full pipeline & 0.58 & 0.57 & 29 \\
\bottomrule
\end{tabular}
\end{table}

\begin{revblock}
\noindent \textbf{Checking the first shared sentence} The selector reads the first sentence that the two entities of a pair share. To check this rule, we sampled 100 test relations whose entities share at least two sentences, 50 involving the protagonist and 50 between supporting entities. Of the latter, 17 were drawn from the correct same-sentence pairs that the selector removes (Appendix~\ref{app:more}). Two authors labeled whether the first shared sentence states the relation. One of them started from draft labels written by a language model and corrected them. The two agreed on all 100 labels. The first shared sentence states the relation in 76 cases. In the other 24, only a later shared sentence states it. The rate is the same in both groups, 38 of 50.

\noindent \textbf{Which sentence the selector reads} The anchor $S$ shapes generation, and the selector does not read it. We compared the alternative rules on validation, with the selector, its seeds and the threshold unchanged. Reading the anchor sentence when it contains both entities changes F1 by at most 0.002. For pairs that never share a sentence, reading the nearest two sentences instead of the first sentence of each entity changes F1 by at most 0.003, and every interval includes zero. Scoring every shared sentence and keeping the highest score gives the best validation F1 for both Qwen models. On test it adds 0.009 F1 for Qwen3.5-27B and 0.007 for Qwen3.5-9B, and 1.4 and 1.3 points of supporting-entity recall, all significant. The main results keep the first-sentence rule, which was fixed before this comparison.

\noindent \textbf{Cost} Table~\ref{tab:cost} reports the prompts and tokens of each stage on BioRED test. On one H200 GPU, with model loading included, the full pipeline takes 2.3 to 2.5 times as long as a single whole-document pass, about 10 seconds per abstract for Qwen3.5-9B and 20 seconds for Qwen3.5-27B. The sentence pass sends 11.5 prompts per abstract, but each prompt and its output are short, so it takes only 1.3 to 1.5 times as long as the whole-document pass. Scoring a pool with the selector takes 1 to 3 seconds per seed.

\begin{table}[htbp]
\centering
\revcolor
\footnotesize
\setlength{\tabcolsep}{4pt}
\caption{Prompts and tokens per stage on the 100 BioRED test abstracts. Input tokens are counted after the chat template.}
\label{tab:cost}
\begin{tabular}{@{}lcccc@{}}
\toprule
& Prompts & Input tokens & \multicolumn{2}{c}{Output tokens per prompt} \\
\cmidrule(lr){4-5}
Stage & per abstract & per prompt & Qwen3.5-27B & Qwen3.5-9B \\
\midrule
Whole-document pass, standard target & 1.28 & 927 & 226 & 252 \\
Whole-document pass, anchored target & 1.28 & 1054 & 362 & 348 \\
Sentence pass & 11.47 & 761 & 89 & 115 \\
\bottomrule
\end{tabular}
\end{table}
\end{revblock}

\section{Additional results}
\label{app:more}

\noindent \textbf{BC5CDR} On BC5CDR, the anchored Qwen3.5-27B trained on BioRED and applied without adaptation has $\RecPro$ 0.81 and $\RecSup$ 0.67 (a recall gap of 14 points); the union with the sentence pass raises $\RecSup$ to 0.78 (a gap of 13) and recall of relations whose entities co-occur in one sentence from 0.73 to 0.88, and DeepSeek-v4-pro's recall on that tier rises from 0.60 to 0.74 0-shot and 0.67 to 0.79 few-shot. \rev{These are pool numbers without a selector, and F1 falls with precision, from 0.476 to 0.442 for the 27B. With a selector trained on BC5CDR, the full pipeline improves over the single pass in every BC5CDR setting of Table~\ref{tab:transfer}.}

\begin{table}[htbp]
\centering
\footnotesize
\setlength{\tabcolsep}{5pt}
\caption{How the two-pass pool is selected, on BioRED test, under the scorer of Table~\ref{tab:ladder}. F1 is pair-and-type exact; the other columns are pair-level, and the last three are restricted to relations whose two endpoints are both supporting entities. The first and third rows are the anchored and full-pipeline rows of Table~\ref{tab:ladder}.}
\label{tab:ladder-abl}
\begin{tabular}{lccccc}
\toprule
Selection over the pool of the anchored Qwen3.5-27B & F1 & Pair F1 & $\RecSup$ & $\PrecSup$ & $\FoneSup$ \\
\midrule
Whole-document pass alone & 0.50 & 0.62 & 0.48 & 0.51 & 0.50 \\
Local-evidence selector (full pipeline) & 0.53 & 0.65 & 0.44 & 0.68 & 0.53 \\
Selection by agreement of the two passes & 0.36 & 0.43 & 0.19 & 0.67 & 0.30 \\
\bottomrule
\end{tabular}
\end{table}

\noindent \textbf{Same-sentence and cross-sentence relations} The method is built on sentences, and 29\% of BioRED's test relations (286 of 990) join entities that never share one. Scored separately, the gain falls on the same-sentence relations and the cross-sentence subset loses: for the anchored Qwen3.5-27B, F1 goes from 0.56 to 0.59 within a sentence and from 0.40 to 0.35 across sentences; for the anchored Qwen3.5-9B, from 0.48 to 0.52 and from 0.36 to 0.28; for few-shot DeepSeek-v4-pro, from 0.47 to 0.51 and from 0.29 to 0.24. The method's gain is therefore confined to relations stated within a sentence.

\noindent \textbf{Variants that did not help} The variants below were evaluated under the previous, oracle-localized protocol, in which the selector could see the annotated mentions when locating evidence. Every variant was chosen on the validation set and run once on test. Distilling a Qwen3.5-9B from a teacher prompted sentence by sentence gives 0.335 F1 with $\RecSup$ 0.15, against 0.39 and 0.24 for the standard fine-tune. Protagonist-aware negatives for the selector cost 0.021 F1 and 0.05 the recall of supporting-entity relations; per-source thresholds gain 0.025 on validation and 0.003 on test; relabeling kept pairs with a 4-class relation classifier (validation accuracy 0.69, against 0.84 for the extractor's own type on the kept annotated pairs) costs 0.023; and filling in
, after selection, the pairs that a BioREx-style exhaustive-pair classifier \citep{lai2023biorex} labels as related among the entities the extractor recognized raises recall from 0.50 to 0.55 and the recall of supporting-entity relations from 0.38 to 0.43 but leaves F1 unchanged, because the 199 pairs it adds are correct 28\% of the time. Each failure is of the kind the diagnosis predicts: a selector cannot recover what the proposer never offered.
\begin{revblock}
\noindent \textbf{Whole-document selector} Under the final protocol, where no selector uses annotated mentions, we trained and tuned a selector that reads the whole abstract in the same way as the local one. On all four test pools the two reach the same F1, and every 95\% interval of the difference includes zero. The whole-document selector scores higher on cross-sentence relations, significantly on three pools, and slightly lower on same-sentence ones. Its protagonist recall gap is larger in every pool we tested, significantly in one. We keep the local selector because it matches the F1 while reading one sentence.

\noindent \textbf{What the selector removes} For Qwen3.5-27B, the sentence pass raises the recall of supporting-entity pairs from 0.48 to 0.61, and the selector brings it to 0.44. Table~\ref{tab:sel-drop} classifies the correct supporting-entity pairs that the selector removes. Between 34 and 44\% join entities that never share a sentence, so the selector reads the first sentence of each entity. Only 9 to 15\% fall just below the threshold. The other 45 to 56\% share a sentence but receive a low score. In one example, the first sentence that mentions both iopamidol and iodixanol states that ``no direct comparisons exist'' between them, and the selector scores the pair 0.20. The next sentence describes the trial that compares them. Scoring every shared sentence and keeping the highest score recovers part of these pairs (Appendix~\ref{app:setup}).

\begin{table}[htbp]
\centering
\revcolor
\footnotesize
\setlength{\tabcolsep}{4pt}
\caption{Correct supporting-entity pairs that the two-pass pool contains and the selector removes, on BioRED test. One removed DeepSeek few-shot pair falls in none of the three classes.}
\label{tab:sel-drop}
\begin{tabular}{@{}lcccc@{}}
\toprule
& & Never share & Within 0.1 & Low score on \\
Pool & Removed & a sentence & below threshold & a shared sentence \\
\midrule
Qwen3.5-27B & 94 & 35 (37\%) & 14 (15\%) & 45 (48\%) \\
Qwen3.5-9B & 80 & 35 (44\%) & 9 (11\%) & 36 (45\%) \\
DeepSeek-v4-pro, few-shot & 82 & 28 (34\%) & 7 (9\%) & 46 (56\%) \\
DeepSeek-v4-pro, 0-shot & 66 & 24 (36\%) & 7 (11\%) & 35 (53\%) \\
\bottomrule
\end{tabular}
\end{table}

\noindent \textbf{Comparison with PLRTE} PLRTE \citep{zheng2024plrte} fine-tunes a 7B model to generate triplets from raw text. It reports no BioRED results and has not released its weights, so we compare on the BC5CDR test set, where it reports 0.501 F1. Fine-tuned on BC5CDR with the recipe of Section~\ref{sec:results}, our pipeline reaches 0.616 F1 with Qwen3.5-9B and 0.645 with Qwen3.5-27B, and the single pass of the 9B reaches 0.588. PLRTE does not describe how it matches triplets, so we place these numbers side by side without a test.
\end{revblock}
\clearpage
\section{Mechanistic experiments and cross-model results}
\label{app:mech}
This appendix supplies the protocols, uncertainty estimates, controls, and model-specific results underlying Section~\ref{sec:initiation-mechanism}. Recovery of an internal score, intervention on attention, and changes in freely generated relations are distinct outcomes.

\subsection{Models, units, and intervention sites}
\label{app:mech-protocol}

M0 denotes Qwen3.5-9B without task fine-tuning; M1$'$ denotes its standard-target task fine-tune. M1--M4 denote evidence-format adapters trained with natural, random-drop, low-hub, and high-hub targets. Phi-4 and Gemma denote Phi-4 and Gemma-3-12B in the cross-family experiments. Layer numbers are zero-based. The intervention layers are 27 for the 9B models and Phi-4, and 41 for Gemma. Layer exploration uses validation data; score and generation comparisons are reported separately on test data.

\noindent \textbf{Units and populations} 
A record is a scored swap or generation target, not necessarily a distinct document. Each $n=N/D$ reports records and unique document clusters. We retain each panel's eligible population; denominators can differ across sites, arms, and controls. In particular, the cross-family 50-record generation panels do not contain 50 independent documents. Unless stated otherwise, tables use all eligible records. The clean decision panel additionally requires one evidence sentence, both entry surfaces in that sentence, an unchanged rendered evidence line, judge confidence at least 0.9, and no alias flattening. Treated clean swaps must transfer the document hub to the swap-in entity without conflicting other gold relations; clean controls preserve their required hub identity. Gold-degree matching is a separate, stricter stratum and is not imposed on the all-record intervention panels.

\noindent \textbf{Uncertainty} 
Intervals are 95\% document-clustered bootstrap intervals, retaining the estimates and denominators from the archived reports. Fixed-prefix decisions use 2,000 draws and report archived Holm-adjusted $p$ values; 9B test patching uses 1,000 draws. Cross-family input-site patching and teacher-forced contrasts use the archived 500-draw estimates. Cross-family decision-slot curves below are recomputed from existing raw records with 2,000 document-clustered draws (seed 0), without rerunning models. Other intervention intervals are pointwise: scanning layers, heads, arms, and doses does not constitute a multiplicity-adjusted discovery test. An interval containing zero does not establish equivalence.

\begingroup\footnotesize
\setlength{\tabcolsep}{3pt}\renewcommand{\arraystretch}{1.08}
\begin{longtable}{>{\raggedright\arraybackslash}p{\dimexpr 0.23\linewidth-2\tabcolsep\relax}>{\raggedright\arraybackslash}p{\dimexpr 0.77\linewidth-2\tabcolsep\relax}}
\caption{Intervention sites and measurement scope.}\label{tab:mech-sites}\\
\toprule
Symbol / panel & Definition\\ \midrule
\endfirsthead
\multicolumn{2}{l}{\footnotesize Table \thetable\ (continued)}\\
\toprule
Symbol / panel & Definition\\ \midrule
\endhead
\midrule\multicolumn{2}{r}{\footnotesize Continued on next page}\\\endfoot
\bottomrule\endlastfoot
$S_H,S_x$ & Last token of the relevant entity mention inside the unchanged evidence sentence. The input-site curve pools the applicable entity site across demotion and promotion pairs; it is not a simultaneous joint patch.\\
$S_s$ & All aligned tokens of the unchanged evidence sentence.\\
$S_{\rm slot}$ & Entry-opener position whose output predicts the first token of the next relation's head name.\\
$S_{\rm pre}$ & Assistant-prefix positions preceding the decision slot.\\
$S_{\rm gen}$ & $S_{\rm pre}\cup S_{\rm slot}$, aligned by offset from the assistant start.\\
Score intervention & Attention reweighting at fixed relation-decision query positions.\\
Generation intervention & Reweighting across query positions during prompt processing and decoding; this is broader than score mode.\\
\end{longtable}\endgroup

\subsection{Fixed-prefix decision decomposition}
\label{app:mech-decisions}

Generative information extraction linearizes structured triples and emits them autoregressively \citep{josifoski2022genie}. For our serialization, once the preceding output prefix $z$ is fixed, the probability of a particular next relation follows the chain rule:
\begin{equation}
 p(\mathrm{continue},h,r,t\mid z,d)
 =p(\mathrm{continue}\mid z,d)\,
  p(h\mid \mathrm{continue},z,d)\,
  p(r,t\mid h,\mathrm{continue},z,d),
\end{equation}
where $d$ is the document and $(h,r,t)$ the next serialized relation. This grammar induces three operational readouts: closing the relation list ($D_{\rm stop}$), selecting a head entity ($D_{\rm head}$), and completing the relation after a supplied head ($D_{\rm cond}$). They are format-aligned conditional measurements, not universal cognitive modules or an additive causal mediation decomposition. $P_\emptyset$ is the empty-relation prefix; $P_{+x}$ additionally includes $x$ in the candidate list; $P_{\rm by}$ follows a bystander relation. Each reported $D$ is the counterfactual-minus-original change with its paired control subtracted. A negative head contrast reduces the protagonist's advantage over $x$; it is not the same sign convention as the original-minus-counterfactual recovery denominator below. Conditional completion uses mean teacher-forced relation-and-tail log probability.

Tables~\ref{tab:mech-decision-m0} and \ref{tab:mech-decision-m1p} include both the all and clean populations, pooled over validation and test records. Missing or single-document intervals are shown explicitly. The standard-target fine-tune also has a strong output-order constraint: in the audited demotion panel the top-scoring first head is the first listed candidate in 582/582 original inputs, with mean top-1 probability 0.994. A movable head margin therefore need not change the selected head under this prefix.

\begingroup\footnotesize
\setlength{\tabcolsep}{3pt}\renewcommand{\arraystretch}{1.08}
\begin{longtable}{>{\raggedright\arraybackslash}p{\dimexpr 0.12\linewidth-2\tabcolsep\relax}>{\raggedright\arraybackslash}p{\dimexpr 0.32\linewidth-2\tabcolsep\relax}>{\raggedright\arraybackslash}p{\dimexpr 0.28\linewidth-2\tabcolsep\relax}>{\raggedright\arraybackslash}p{\dimexpr 0.28\linewidth-2\tabcolsep\relax}}
\caption{9B M0: paired-control-adjusted decision contrasts. $p_H$ is the archived Holm-adjusted $p$ value; units are nats except probabilities and ranks.}\label{tab:mech-decision-m0}\\
\toprule
Population & Decision & Demotion & Promotion\\ \midrule
\endfirsthead
\multicolumn{4}{l}{\footnotesize Table \thetable\ (continued)}\\
\toprule
Population & Decision & Demotion & Promotion\\ \midrule
\endhead
\midrule\multicolumn{4}{r}{\footnotesize Continued on next page}\\\endfoot
\bottomrule\endlastfoot
all & $D_{\rm stop}(P_{\rm by})$ & \parbox[t]{\linewidth}{\raggedright $-0.022$\\$[-0.227,\,+0.188]$\\$n=65/25$\\$p_H=1$} & \parbox[t]{\linewidth}{\raggedright $-0.046$\\$[-0.757,\,+0.638]$\\$n=19/5$\\$p_H=1$}\\
all & $D_{\rm stop}(P_\emptyset)$ & \parbox[t]{\linewidth}{\raggedright $+0.092$\\$[-0.089,\,+0.286]$\\$n=578/126$\\$p_H=0.888$} & \parbox[t]{\linewidth}{\raggedright $+0.047$\\$[-0.554,\,+0.567]$\\$n=114/36$\\$p_H=0.915$}\\
all & $D_{\rm head}(P_\emptyset):H-x$ & \parbox[t]{\linewidth}{\raggedright $-3.007$\\$[-3.814,\,-2.187]$\\$n=384/79$\\$p_H=6.24\times 10^{-13}$} & \parbox[t]{\linewidth}{\raggedright $-2.690$\\$[-4.824,\,-1.122]$\\$n=98/32$\\$p_H=0.000813$}\\
all & $D_{\rm head}(P_{+x}):H-x$ & \parbox[t]{\linewidth}{\raggedright $-3.895$\\$[-5.172,\,-2.320]$\\$n=165/56$\\$p_H=1.58\times 10^{-8}$} & --\\
all & $D_{\rm head}(P_{\rm by}):H-x$ & \parbox[t]{\linewidth}{\raggedright $-4.012$\\$[-5.440,\,-2.184]$\\$n=42/14$\\$p_H=9.96\times 10^{-8}$} & \parbox[t]{\linewidth}{\raggedright $-3.280$\\$[-8.985,\,-0.419]$\\$n=15/4$}\\
all & $\Delta P_H(P_\emptyset)$ & \parbox[t]{\linewidth}{\raggedright $-0.151$\\$[-0.200,\,-0.104]$\\$n=578/126$\\$p_H=3.14\times 10^{-11}$} & \parbox[t]{\linewidth}{\raggedright $-0.095$\\$[-0.210,\,-0.011]$\\$n=99/32$\\$p_H=0.0741$}\\
all & $\Delta {\rm rank}_H(P_\emptyset)$ & \parbox[t]{\linewidth}{\raggedright $+0.647$\\$[+0.383,\,+0.926]$\\$n=578/126$\\$p_H=3.57\times 10^{-9}$} & \parbox[t]{\linewidth}{\raggedright $+1.939$\\$[+0.734,\,+3.509]$\\$n=99/32$\\$p_H=0.00981$}\\
all & $D_{\rm cond}$ & \parbox[t]{\linewidth}{\raggedright $+0.061$\\$[-0.005,\,+0.133]$\\$n=578/126$\\$p_H=0.165$} & \parbox[t]{\linewidth}{\raggedright $-0.044$\\$[-0.132,\,+0.039]$\\$n=114/36$\\$p_H=0.507$}\\
clean & $D_{\rm stop}(P_{\rm by})$ & \parbox[t]{\linewidth}{\raggedright $+0.063$\\$[-0.246,\,+0.625]$\\$n=6/3$} & \parbox[t]{\linewidth}{\raggedright $-0.950$\\$[-1.250,\,+0.250]$\\$n=5/2$}\\
clean & $D_{\rm stop}(P_\emptyset)$ & \parbox[t]{\linewidth}{\raggedright $+0.314$\\$[-0.090,\,+0.656]$\\$n=175/53$\\$p_H=0.189$} & \parbox[t]{\linewidth}{\raggedright $-0.572$\\$[-1.890,\,+0.662]$\\$n=34/15$\\$p_H=0.477$}\\
clean & $D_{\rm head}(P_\emptyset):H-x$ & \parbox[t]{\linewidth}{\raggedright $-3.664$\\$[-5.346,\,-2.202]$\\$n=107/34$\\$p_H=2.58\times 10^{-5}$} & \parbox[t]{\linewidth}{\raggedright $-2.856$\\$[-5.494,\,-0.649]$\\$n=20/11$\\$p_H=0.0318$}\\
clean & $D_{\rm head}(P_{+x}):H-x$ & \parbox[t]{\linewidth}{\raggedright $-5.846$\\$[-7.590,\,-3.238]$\\$n=62/20$\\$p_H=1.7\times 10^{-11}$} & --\\
clean & $D_{\rm head}(P_{\rm by}):H-x$ & -- & \parbox[t]{\linewidth}{\raggedright $-0.923$\\$[\mathrm{NA},\,\mathrm{NA}]$\\$n=1/1$}\\
clean & $\Delta P_H(P_\emptyset)$ & \parbox[t]{\linewidth}{\raggedright $-0.231$\\$[-0.336,\,-0.141]$\\$n=175/53$\\$p_H=7.36\times 10^{-6}$} & \parbox[t]{\linewidth}{\raggedright $-0.080$\\$[-0.177,\,+0.002]$\\$n=20/11$\\$p_H=0.0811$}\\
clean & $\Delta {\rm rank}_H(P_\emptyset)$ & \parbox[t]{\linewidth}{\raggedright $+0.897$\\$[+0.539,\,+1.333]$\\$n=175/53$\\$p_H=6.9\times 10^{-6}$} & \parbox[t]{\linewidth}{\raggedright $+0.850$\\$[+0.231,\,+1.857]$\\$n=20/11$\\$p_H=0.00459$}\\
clean & $D_{\rm cond}$ & \parbox[t]{\linewidth}{\raggedright $+0.149$\\$[+0.043,\,+0.268]$\\$n=175/53$\\$p_H=0.0268$} & \parbox[t]{\linewidth}{\raggedright $+0.016$\\$[-0.034,\,+0.090]$\\$n=34/15$\\$p_H=0.28$}\\
\end{longtable}\endgroup

\begingroup\footnotesize
\setlength{\tabcolsep}{3pt}\renewcommand{\arraystretch}{1.08}
\begin{longtable}{>{\raggedright\arraybackslash}p{\dimexpr 0.12\linewidth-2\tabcolsep\relax}>{\raggedright\arraybackslash}p{\dimexpr 0.32\linewidth-2\tabcolsep\relax}>{\raggedright\arraybackslash}p{\dimexpr 0.28\linewidth-2\tabcolsep\relax}>{\raggedright\arraybackslash}p{\dimexpr 0.28\linewidth-2\tabcolsep\relax}}
\caption{9B M1$'$: paired-control-adjusted decision contrasts. $p_H$ is the archived Holm-adjusted $p$ value; units are nats except probabilities and ranks.}\label{tab:mech-decision-m1p}\\
\toprule
Population & Decision & Demotion & Promotion\\ \midrule
\endfirsthead
\multicolumn{4}{l}{\footnotesize Table \thetable\ (continued)}\\
\toprule
Population & Decision & Demotion & Promotion\\ \midrule
\endhead
\midrule\multicolumn{4}{r}{\footnotesize Continued on next page}\\\endfoot
\bottomrule\endlastfoot
all & $D_{\rm stop}(P_{\rm by})$ & \parbox[t]{\linewidth}{\raggedright $+0.184$\\$[-0.329,\,+0.618]$\\$n=65/25$\\$p_H=0.879$} & \parbox[t]{\linewidth}{\raggedright $+0.332$\\$[-0.544,\,+0.917]$\\$n=19/5$\\$p_H=0.879$}\\
all & $D_{\rm stop}(P_\emptyset)$ & \parbox[t]{\linewidth}{\raggedright $+0.023$\\$[-0.109,\,+0.162]$\\$n=578/126$\\$p_H=0.952$} & \parbox[t]{\linewidth}{\raggedright $-0.243$\\$[-0.540,\,+0.015]$\\$n=114/36$\\$p_H=0.0998$}\\
all & $D_{\rm head}(P_\emptyset):H-x$ & \parbox[t]{\linewidth}{\raggedright $-0.839$\\$[-1.638,\,-0.035]$\\$n=384/79$\\$p_H=0.00774$} & \parbox[t]{\linewidth}{\raggedright $-1.139$\\$[-1.955,\,-0.388]$\\$n=98/32$\\$p_H=0.00164$}\\
all & $D_{\rm head}(P_{+x}):H-x$ & \parbox[t]{\linewidth}{\raggedright $-2.224$\\$[-3.277,\,-1.361]$\\$n=165/56$\\$p_H=4.58\times 10^{-6}$} & --\\
all & $D_{\rm head}(P_{\rm by}):H-x$ & \parbox[t]{\linewidth}{\raggedright $-1.421$\\$[-2.377,\,-0.890]$\\$n=42/14$\\$p_H=0.000154$} & \parbox[t]{\linewidth}{\raggedright $-0.366$\\$[-0.892,\,+0.219]$\\$n=15/4$}\\
all & $\Delta P_H(P_\emptyset)$ & \parbox[t]{\linewidth}{\raggedright $+0.000$\\$[-0.000,\,+0.001]$\\$n=578/126$\\$p_H=0.828$} & \parbox[t]{\linewidth}{\raggedright $-0.000$\\$[-0.000,\,+0.000]$\\$n=99/32$\\$p_H=0.828$}\\
all & $\Delta {\rm rank}_H(P_\emptyset)$ & \parbox[t]{\linewidth}{\raggedright $-0.237$\\$[-0.530,\,+0.029]$\\$n=578/126$\\$p_H=0.506$} & \parbox[t]{\linewidth}{\raggedright $+0.222$\\$[-0.333,\,+0.733]$\\$n=99/32$\\$p_H=0.506$}\\
all & $D_{\rm cond}$ & \parbox[t]{\linewidth}{\raggedright $+0.017$\\$[-0.005,\,+0.040]$\\$n=578/126$\\$p_H=0.367$} & \parbox[t]{\linewidth}{\raggedright $+0.002$\\$[-0.056,\,+0.059]$\\$n=114/36$\\$p_H=0.949$}\\
clean & $D_{\rm stop}(P_{\rm by})$ & \parbox[t]{\linewidth}{\raggedright $+0.208$\\$[+0.063,\,+0.624]$\\$n=6/3$} & \parbox[t]{\linewidth}{\raggedright $-0.050$\\$[-0.750,\,+0.125]$\\$n=5/2$}\\
clean & $D_{\rm stop}(P_\emptyset)$ & \parbox[t]{\linewidth}{\raggedright $+0.110$\\$[-0.164,\,+0.374]$\\$n=175/53$\\$p_H=0.473$} & \parbox[t]{\linewidth}{\raggedright $-0.337$\\$[-0.987,\,+0.224]$\\$n=34/15$\\$p_H=0.473$}\\
clean & $D_{\rm head}(P_\emptyset):H-x$ & \parbox[t]{\linewidth}{\raggedright $-1.993$\\$[-3.077,\,-1.012]$\\$n=107/34$\\$p_H=0.000328$} & \parbox[t]{\linewidth}{\raggedright $-1.012$\\$[-2.191,\,+0.121]$\\$n=20/11$\\$p_H=0.00789$}\\
clean & $D_{\rm head}(P_{+x}):H-x$ & \parbox[t]{\linewidth}{\raggedright $-3.329$\\$[-5.289,\,-1.979]$\\$n=62/20$\\$p_H=2.88\times 10^{-5}$} & --\\
clean & $D_{\rm head}(P_{\rm by}):H-x$ & -- & \parbox[t]{\linewidth}{\raggedright $+1.273$\\$[\mathrm{NA},\,\mathrm{NA}]$\\$n=1/1$}\\
clean & $\Delta P_H(P_\emptyset)$ & \parbox[t]{\linewidth}{\raggedright $+0.001$\\$[-0.002,\,+0.004]$\\$n=175/53$\\$p_H=0.835$} & \parbox[t]{\linewidth}{\raggedright $+0.000$\\$[-0.001,\,+0.001]$\\$n=20/11$\\$p_H=0.835$}\\
clean & $\Delta {\rm rank}_H(P_\emptyset)$ & \parbox[t]{\linewidth}{\raggedright $+0.034$\\$[-0.581,\,+0.646]$\\$n=175/53$\\$p_H=1$} & \parbox[t]{\linewidth}{\raggedright $-0.250$\\$[-0.945,\,+0.190]$\\$n=20/11$\\$p_H=1$}\\
clean & $D_{\rm cond}$ & \parbox[t]{\linewidth}{\raggedright $+0.037$\\$[+0.004,\,+0.073]$\\$n=175/53$\\$p_H=0.0899$} & \parbox[t]{\linewidth}{\raggedright $+0.018$\\$[-0.037,\,+0.081]$\\$n=34/15$\\$p_H=0.628$}\\
\end{longtable}\endgroup

\subsection{Activation patching and output-site decomposition}
\label{app:mech-patching}

Let $m=\log p(H)-\log p(x)$ and $e=m_{\rm orig}-m_{\rm cf}$ be the natural text-swap effect. Denoising replaces a counterfactual state by its original-document state and measures $(m_{\rm patch}-m_{\rm cf})/e$. Noising replaces an original state by its counterfactual counterpart and measures $(m_{\rm orig}-m_{\rm patch})/e$. We include treated demotion and promotion pairs with $|e|\geq 0.5$ nats, pool record-level ratios, and bootstrap by document. Ratios are not clipped to $[0,1]$.

Residual patches replace the layer output at aligned sites. The tables retain every sampled residual layer in the test report, including supplementary input-site layers with smaller denominators. The output-site split is a separate validation experiment. Large late-layer recovery identifies a state carrying the decision, not necessarily the point where the causal signal arose; normalized recovery alone does not prove a unique circuit.

\begingroup\footnotesize
\setlength{\tabcolsep}{3pt}\renewcommand{\arraystretch}{1.08}
\begin{longtable}{>{\raggedright\arraybackslash}p{\dimexpr 0.16\linewidth-2\tabcolsep\relax}>{\raggedright\arraybackslash}p{\dimexpr 0.1\linewidth-2\tabcolsep\relax}>{\raggedright\arraybackslash}p{\dimexpr 0.37\linewidth-2\tabcolsep\relax}>{\raggedright\arraybackslash}p{\dimexpr 0.37\linewidth-2\tabcolsep\relax}}
\caption{9B M0: test residual-state recovery across all sampled layers.}\label{tab:mech-patch-m0}\\
\toprule
Site & Layer & Denoising recovery & Noising loss\\ \midrule
\endfirsthead
\multicolumn{4}{l}{\footnotesize Table \thetable\ (continued)}\\
\toprule
Site & Layer & Denoising recovery & Noising loss\\ \midrule
\endhead
\midrule\multicolumn{4}{r}{\footnotesize Continued on next page}\\\endfoot
\bottomrule\endlastfoot
$S_H/S_x$ & 2 & \parbox[t]{\linewidth}{\raggedright $+0.000$\\$[-0.005,\,+0.007]$\\$n=39/17$} & \parbox[t]{\linewidth}{\raggedright $-0.009$\\$[-0.028,\,+0.010]$\\$n=39/17$}\\
$S_H/S_x$ & 4 & \parbox[t]{\linewidth}{\raggedright $+0.007$\\$[-0.002,\,+0.021]$\\$n=39/17$} & \parbox[t]{\linewidth}{\raggedright $-0.001$\\$[-0.011,\,+0.010]$\\$n=39/17$}\\
$S_H/S_x$ & 8 & \parbox[t]{\linewidth}{\raggedright $+0.001$\\$[-0.007,\,+0.009]$\\$n=172/61$} & \parbox[t]{\linewidth}{\raggedright $-0.000$\\$[-0.006,\,+0.006]$\\$n=172/61$}\\
$S_H/S_x$ & 16 & \parbox[t]{\linewidth}{\raggedright $-0.004$\\$[-0.008,\,-0.000]$\\$n=172/61$} & \parbox[t]{\linewidth}{\raggedright $-0.001$\\$[-0.006,\,+0.006]$\\$n=172/61$}\\
$S_H/S_x$ & 24 & \parbox[t]{\linewidth}{\raggedright $-0.001$\\$[-0.005,\,+0.003]$\\$n=172/61$} & \parbox[t]{\linewidth}{\raggedright $-0.002$\\$[-0.006,\,+0.003]$\\$n=172/61$}\\
$S_s$ & 8 & \parbox[t]{\linewidth}{\raggedright $-0.024$\\$[-0.042,\,-0.008]$\\$n=172/61$} & \parbox[t]{\linewidth}{\raggedright $-0.000$\\$[-0.015,\,+0.013]$\\$n=172/61$}\\
$S_s$ & 16 & \parbox[t]{\linewidth}{\raggedright $-0.019$\\$[-0.034,\,-0.003]$\\$n=172/61$} & \parbox[t]{\linewidth}{\raggedright $-0.004$\\$[-0.022,\,+0.016]$\\$n=172/61$}\\
$S_s$ & 24 & \parbox[t]{\linewidth}{\raggedright $+0.001$\\$[-0.009,\,+0.011]$\\$n=172/61$} & \parbox[t]{\linewidth}{\raggedright $-0.006$\\$[-0.019,\,+0.006]$\\$n=172/61$}\\
$S_{\rm gen}$ & 11 & \parbox[t]{\linewidth}{\raggedright $+0.219$\\$[+0.100,\,+0.325]$\\$n=172/61$} & \parbox[t]{\linewidth}{\raggedright $+0.336$\\$[+0.216,\,+0.457]$\\$n=172/61$}\\
$S_{\rm gen}$ & 14 & \parbox[t]{\linewidth}{\raggedright $+0.221$\\$[+0.104,\,+0.321]$\\$n=172/61$} & \parbox[t]{\linewidth}{\raggedright $+0.339$\\$[+0.224,\,+0.443]$\\$n=172/61$}\\
$S_{\rm gen}$ & 15 & \parbox[t]{\linewidth}{\raggedright $+0.270$\\$[+0.170,\,+0.373]$\\$n=172/61$} & \parbox[t]{\linewidth}{\raggedright $+0.402$\\$[+0.301,\,+0.504]$\\$n=172/61$}\\
$S_{\rm gen}$ & 16 & \parbox[t]{\linewidth}{\raggedright $+0.275$\\$[+0.164,\,+0.375]$\\$n=172/61$} & \parbox[t]{\linewidth}{\raggedright $+0.410$\\$[+0.309,\,+0.513]$\\$n=172/61$}\\
$S_{\rm gen}$ & 17 & \parbox[t]{\linewidth}{\raggedright $+0.289$\\$[+0.169,\,+0.393]$\\$n=172/61$} & \parbox[t]{\linewidth}{\raggedright $+0.411$\\$[+0.304,\,+0.518]$\\$n=172/61$}\\
$S_{\rm gen}$ & 18 & \parbox[t]{\linewidth}{\raggedright $+0.293$\\$[+0.176,\,+0.395]$\\$n=172/61$} & \parbox[t]{\linewidth}{\raggedright $+0.418$\\$[+0.313,\,+0.521]$\\$n=172/61$}\\
$S_{\rm gen}$ & 19 & \parbox[t]{\linewidth}{\raggedright $+0.361$\\$[+0.254,\,+0.467]$\\$n=172/61$} & \parbox[t]{\linewidth}{\raggedright $+0.493$\\$[+0.376,\,+0.598]$\\$n=172/61$}\\
$S_{\rm gen}$ & 20 & \parbox[t]{\linewidth}{\raggedright $+0.352$\\$[+0.231,\,+0.471]$\\$n=172/61$} & \parbox[t]{\linewidth}{\raggedright $+0.483$\\$[+0.363,\,+0.597]$\\$n=172/61$}\\
$S_{\rm gen}$ & 21 & \parbox[t]{\linewidth}{\raggedright $+0.354$\\$[+0.241,\,+0.465]$\\$n=172/61$} & \parbox[t]{\linewidth}{\raggedright $+0.482$\\$[+0.353,\,+0.601]$\\$n=172/61$}\\
$S_{\rm gen}$ & 22 & \parbox[t]{\linewidth}{\raggedright $+0.358$\\$[+0.236,\,+0.465]$\\$n=172/61$} & \parbox[t]{\linewidth}{\raggedright $+0.488$\\$[+0.362,\,+0.602]$\\$n=172/61$}\\
$S_{\rm gen}$ & 23 & \parbox[t]{\linewidth}{\raggedright $+0.485$\\$[+0.380,\,+0.581]$\\$n=172/61$} & \parbox[t]{\linewidth}{\raggedright $+0.617$\\$[+0.509,\,+0.720]$\\$n=172/61$}\\
$S_{\rm gen}$ & 24 & \parbox[t]{\linewidth}{\raggedright $+0.485$\\$[+0.392,\,+0.583]$\\$n=172/61$} & \parbox[t]{\linewidth}{\raggedright $+0.615$\\$[+0.496,\,+0.722]$\\$n=172/61$}\\
$S_{\rm gen}$ & 25 & \parbox[t]{\linewidth}{\raggedright $+0.499$\\$[+0.398,\,+0.594]$\\$n=172/61$} & \parbox[t]{\linewidth}{\raggedright $+0.630$\\$[+0.532,\,+0.724]$\\$n=172/61$}\\
$S_{\rm gen}$ & 26 & \parbox[t]{\linewidth}{\raggedright $+0.500$\\$[+0.408,\,+0.589]$\\$n=172/61$} & \parbox[t]{\linewidth}{\raggedright $+0.634$\\$[+0.534,\,+0.728]$\\$n=172/61$}\\
$S_{\rm gen}$ & 27 & \parbox[t]{\linewidth}{\raggedright $+0.738$\\$[+0.693,\,+0.785]$\\$n=172/61$} & \parbox[t]{\linewidth}{\raggedright $+0.817$\\$[+0.758,\,+0.867]$\\$n=172/61$}\\
$S_{\rm gen}$ & 28 & \parbox[t]{\linewidth}{\raggedright $+0.756$\\$[+0.709,\,+0.798]$\\$n=172/61$} & \parbox[t]{\linewidth}{\raggedright $+0.830$\\$[+0.766,\,+0.877]$\\$n=172/61$}\\
$S_{\rm gen}$ & 29 & \parbox[t]{\linewidth}{\raggedright $+0.773$\\$[+0.730,\,+0.814]$\\$n=172/61$} & \parbox[t]{\linewidth}{\raggedright $+0.845$\\$[+0.790,\,+0.889]$\\$n=172/61$}\\
$S_{\rm gen}$ & 30 & \parbox[t]{\linewidth}{\raggedright $+0.791$\\$[+0.744,\,+0.834]$\\$n=172/61$} & \parbox[t]{\linewidth}{\raggedright $+0.851$\\$[+0.799,\,+0.894]$\\$n=172/61$}\\
$S_{\rm gen}$ & 31 & \parbox[t]{\linewidth}{\raggedright $+0.943$\\$[+0.896,\,+0.978]$\\$n=172/61$} & \parbox[t]{\linewidth}{\raggedright $+0.941$\\$[+0.891,\,+0.975]$\\$n=172/61$}\\
\end{longtable}\endgroup

\begingroup\footnotesize
\setlength{\tabcolsep}{3pt}\renewcommand{\arraystretch}{1.08}
\begin{longtable}{>{\raggedright\arraybackslash}p{\dimexpr 0.16\linewidth-2\tabcolsep\relax}>{\raggedright\arraybackslash}p{\dimexpr 0.1\linewidth-2\tabcolsep\relax}>{\raggedright\arraybackslash}p{\dimexpr 0.37\linewidth-2\tabcolsep\relax}>{\raggedright\arraybackslash}p{\dimexpr 0.37\linewidth-2\tabcolsep\relax}}
\caption{9B M1$'$: test residual-state recovery across all sampled layers.}\label{tab:mech-patch-m1p}\\
\toprule
Site & Layer & Denoising recovery & Noising loss\\ \midrule
\endfirsthead
\multicolumn{4}{l}{\footnotesize Table \thetable\ (continued)}\\
\toprule
Site & Layer & Denoising recovery & Noising loss\\ \midrule
\endhead
\midrule\multicolumn{4}{r}{\footnotesize Continued on next page}\\\endfoot
\bottomrule\endlastfoot
$S_H/S_x$ & 2 & \parbox[t]{\linewidth}{\raggedright $+0.004$\\$[-0.024,\,+0.028]$\\$n=33/15$} & \parbox[t]{\linewidth}{\raggedright $-0.016$\\$[-0.043,\,+0.013]$\\$n=33/15$}\\
$S_H/S_x$ & 4 & \parbox[t]{\linewidth}{\raggedright $+0.015$\\$[-0.023,\,+0.048]$\\$n=33/15$} & \parbox[t]{\linewidth}{\raggedright $-0.005$\\$[-0.035,\,+0.023]$\\$n=33/15$}\\
$S_H/S_x$ & 8 & \parbox[t]{\linewidth}{\raggedright $-0.015$\\$[-0.042,\,+0.008]$\\$n=157/59$} & \parbox[t]{\linewidth}{\raggedright $+0.006$\\$[-0.012,\,+0.023]$\\$n=157/59$}\\
$S_H/S_x$ & 16 & \parbox[t]{\linewidth}{\raggedright $-0.017$\\$[-0.038,\,+0.001]$\\$n=157/59$} & \parbox[t]{\linewidth}{\raggedright $+0.011$\\$[-0.011,\,+0.032]$\\$n=157/59$}\\
$S_H/S_x$ & 24 & \parbox[t]{\linewidth}{\raggedright $-0.005$\\$[-0.014,\,+0.006]$\\$n=157/59$} & \parbox[t]{\linewidth}{\raggedright $+0.001$\\$[-0.018,\,+0.021]$\\$n=157/59$}\\
$S_s$ & 8 & \parbox[t]{\linewidth}{\raggedright $-0.057$\\$[-0.096,\,-0.023]$\\$n=157/59$} & \parbox[t]{\linewidth}{\raggedright $-0.009$\\$[-0.036,\,+0.021]$\\$n=157/59$}\\
$S_s$ & 16 & \parbox[t]{\linewidth}{\raggedright $-0.066$\\$[-0.103,\,-0.034]$\\$n=157/59$} & \parbox[t]{\linewidth}{\raggedright $-0.050$\\$[-0.085,\,-0.016]$\\$n=157/59$}\\
$S_s$ & 24 & \parbox[t]{\linewidth}{\raggedright $-0.044$\\$[-0.067,\,-0.021]$\\$n=157/59$} & \parbox[t]{\linewidth}{\raggedright $-0.047$\\$[-0.085,\,-0.005]$\\$n=157/59$}\\
$S_{\rm gen}$ & 11 & \parbox[t]{\linewidth}{\raggedright $-0.074$\\$[-0.300,\,+0.182]$\\$n=157/59$} & \parbox[t]{\linewidth}{\raggedright $+0.188$\\$[-0.026,\,+0.429]$\\$n=157/59$}\\
$S_{\rm gen}$ & 14 & \parbox[t]{\linewidth}{\raggedright $-0.076$\\$[-0.295,\,+0.166]$\\$n=157/59$} & \parbox[t]{\linewidth}{\raggedright $+0.188$\\$[-0.038,\,+0.450]$\\$n=157/59$}\\
$S_{\rm gen}$ & 15 & \parbox[t]{\linewidth}{\raggedright $-0.065$\\$[-0.272,\,+0.158]$\\$n=157/59$} & \parbox[t]{\linewidth}{\raggedright $+0.100$\\$[-0.090,\,+0.315]$\\$n=157/59$}\\
$S_{\rm gen}$ & 16 & \parbox[t]{\linewidth}{\raggedright $-0.067$\\$[-0.262,\,+0.150]$\\$n=157/59$} & \parbox[t]{\linewidth}{\raggedright $+0.087$\\$[-0.108,\,+0.312]$\\$n=157/59$}\\
$S_{\rm gen}$ & 17 & \parbox[t]{\linewidth}{\raggedright $-0.061$\\$[-0.272,\,+0.171]$\\$n=157/59$} & \parbox[t]{\linewidth}{\raggedright $+0.095$\\$[-0.103,\,+0.293]$\\$n=157/59$}\\
$S_{\rm gen}$ & 18 & \parbox[t]{\linewidth}{\raggedright $-0.062$\\$[-0.284,\,+0.179]$\\$n=157/59$} & \parbox[t]{\linewidth}{\raggedright $+0.117$\\$[-0.078,\,+0.329]$\\$n=157/59$}\\
$S_{\rm gen}$ & 19 & \parbox[t]{\linewidth}{\raggedright $-0.050$\\$[-0.250,\,+0.174]$\\$n=157/59$} & \parbox[t]{\linewidth}{\raggedright $+0.142$\\$[-0.035,\,+0.364]$\\$n=157/59$}\\
$S_{\rm gen}$ & 20 & \parbox[t]{\linewidth}{\raggedright $-0.067$\\$[-0.266,\,+0.163]$\\$n=157/59$} & \parbox[t]{\linewidth}{\raggedright $+0.111$\\$[-0.083,\,+0.306]$\\$n=157/59$}\\
$S_{\rm gen}$ & 21 & \parbox[t]{\linewidth}{\raggedright $-0.068$\\$[-0.264,\,+0.146]$\\$n=157/59$} & \parbox[t]{\linewidth}{\raggedright $+0.115$\\$[-0.068,\,+0.327]$\\$n=157/59$}\\
$S_{\rm gen}$ & 22 & \parbox[t]{\linewidth}{\raggedright $-0.064$\\$[-0.250,\,+0.155]$\\$n=157/59$} & \parbox[t]{\linewidth}{\raggedright $+0.121$\\$[-0.068,\,+0.339]$\\$n=157/59$}\\
$S_{\rm gen}$ & 23 & \parbox[t]{\linewidth}{\raggedright $+0.038$\\$[-0.138,\,+0.233]$\\$n=157/59$} & \parbox[t]{\linewidth}{\raggedright $+0.249$\\$[+0.084,\,+0.435]$\\$n=157/59$}\\
$S_{\rm gen}$ & 24 & \parbox[t]{\linewidth}{\raggedright $+0.037$\\$[-0.144,\,+0.232]$\\$n=157/59$} & \parbox[t]{\linewidth}{\raggedright $+0.249$\\$[+0.067,\,+0.439]$\\$n=157/59$}\\
$S_{\rm gen}$ & 25 & \parbox[t]{\linewidth}{\raggedright $+0.054$\\$[-0.131,\,+0.266]$\\$n=157/59$} & \parbox[t]{\linewidth}{\raggedright $+0.270$\\$[+0.094,\,+0.436]$\\$n=157/59$}\\
$S_{\rm gen}$ & 26 & \parbox[t]{\linewidth}{\raggedright $+0.070$\\$[-0.111,\,+0.274]$\\$n=157/59$} & \parbox[t]{\linewidth}{\raggedright $+0.285$\\$[+0.111,\,+0.448]$\\$n=157/59$}\\
$S_{\rm gen}$ & 27 & \parbox[t]{\linewidth}{\raggedright $+0.732$\\$[+0.657,\,+0.808]$\\$n=157/59$} & \parbox[t]{\linewidth}{\raggedright $+0.824$\\$[+0.768,\,+0.877]$\\$n=157/59$}\\
$S_{\rm gen}$ & 28 & \parbox[t]{\linewidth}{\raggedright $+0.744$\\$[+0.680,\,+0.806]$\\$n=157/59$} & \parbox[t]{\linewidth}{\raggedright $+0.835$\\$[+0.781,\,+0.884]$\\$n=157/59$}\\
$S_{\rm gen}$ & 29 & \parbox[t]{\linewidth}{\raggedright $+0.778$\\$[+0.719,\,+0.840]$\\$n=157/59$} & \parbox[t]{\linewidth}{\raggedright $+0.856$\\$[+0.808,\,+0.904]$\\$n=157/59$}\\
$S_{\rm gen}$ & 30 & \parbox[t]{\linewidth}{\raggedright $+0.788$\\$[+0.723,\,+0.850]$\\$n=157/59$} & \parbox[t]{\linewidth}{\raggedright $+0.869$\\$[+0.818,\,+0.914]$\\$n=157/59$}\\
$S_{\rm gen}$ & 31 & \parbox[t]{\linewidth}{\raggedright $+0.968$\\$[+0.920,\,+1.005]$\\$n=157/59$} & \parbox[t]{\linewidth}{\raggedright $+0.967$\\$[+0.926,\,+1.005]$\\$n=157/59$}\\
\end{longtable}\endgroup

\begingroup\footnotesize
\setlength{\tabcolsep}{3pt}\renewcommand{\arraystretch}{1.08}
\begin{longtable}{>{\raggedright\arraybackslash}p{\dimexpr 0.17\linewidth-2\tabcolsep\relax}>{\raggedright\arraybackslash}p{\dimexpr 0.13\linewidth-2\tabcolsep\relax}>{\raggedright\arraybackslash}p{\dimexpr 0.23\linewidth-2\tabcolsep\relax}>{\raggedright\arraybackslash}p{\dimexpr 0.23\linewidth-2\tabcolsep\relax}>{\raggedright\arraybackslash}p{\dimexpr 0.24\linewidth-2\tabcolsep\relax}}
\caption{Validation decomposition of $S_{\rm gen}$ into decision slot and assistant prefix. Components need not add linearly.}\label{tab:mech-slot}\\
\toprule
Model / layer & Direction & $S_{\rm slot}$ & $S_{\rm pre}$ & $S_{\rm gen}$\\ \midrule
\endfirsthead
\multicolumn{5}{l}{\footnotesize Table \thetable\ (continued)}\\
\toprule
Model / layer & Direction & $S_{\rm slot}$ & $S_{\rm pre}$ & $S_{\rm gen}$\\ \midrule
\endhead
\midrule\multicolumn{5}{r}{\footnotesize Continued on next page}\\\endfoot
\bottomrule\endlastfoot
9B M0 / L23 & denoise & \parbox[t]{\linewidth}{\raggedright $+0.375$\\$[+0.307,\,+0.447]$\\$n=168/64$} & \parbox[t]{\linewidth}{\raggedright $+0.202$\\$[+0.115,\,+0.293]$\\$n=168/64$} & \parbox[t]{\linewidth}{\raggedright $+0.569$\\$[+0.475,\,+0.659]$\\$n=168/64$}\\
9B M0 / L23 & noise & \parbox[t]{\linewidth}{\raggedright $+0.401$\\$[+0.307,\,+0.491]$\\$n=168/64$} & \parbox[t]{\linewidth}{\raggedright $+0.274$\\$[+0.169,\,+0.353]$\\$n=168/64$} & \parbox[t]{\linewidth}{\raggedright $+0.660$\\$[+0.538,\,+0.765]$\\$n=168/64$}\\
9B M0 / L27 & denoise & \parbox[t]{\linewidth}{\raggedright $+0.632$\\$[+0.561,\,+0.705]$\\$n=168/64$} & \parbox[t]{\linewidth}{\raggedright $+0.082$\\$[+0.041,\,+0.119]$\\$n=168/64$} & \parbox[t]{\linewidth}{\raggedright $+0.742$\\$[+0.683,\,+0.810]$\\$n=168/64$}\\
9B M0 / L27 & noise & \parbox[t]{\linewidth}{\raggedright $+0.751$\\$[+0.686,\,+0.820]$\\$n=168/64$} & \parbox[t]{\linewidth}{\raggedright $+0.155$\\$[+0.106,\,+0.199]$\\$n=168/64$} & \parbox[t]{\linewidth}{\raggedright $+0.819$\\$[+0.755,\,+0.872]$\\$n=168/64$}\\
9B M1$'$ / L23 & denoise & \parbox[t]{\linewidth}{\raggedright $-0.146$\\$[-0.382,\,+0.090]$\\$n=163/60$} & \parbox[t]{\linewidth}{\raggedright $+0.086$\\$[-0.214,\,+0.357]$\\$n=163/60$} & \parbox[t]{\linewidth}{\raggedright $+0.167$\\$[-0.060,\,+0.390]$\\$n=163/60$}\\
9B M1$'$ / L23 & noise & \parbox[t]{\linewidth}{\raggedright $+0.251$\\$[-0.058,\,+0.635]$\\$n=163/60$} & \parbox[t]{\linewidth}{\raggedright $+0.451$\\$[+0.251,\,+0.665]$\\$n=163/60$} & \parbox[t]{\linewidth}{\raggedright $+0.354$\\$[+0.193,\,+0.539]$\\$n=163/60$}\\
9B M1$'$ / L27 & denoise & \parbox[t]{\linewidth}{\raggedright $+0.448$\\$[+0.316,\,+0.590]$\\$n=163/60$} & \parbox[t]{\linewidth}{\raggedright $+0.168$\\$[+0.026,\,+0.274]$\\$n=163/60$} & \parbox[t]{\linewidth}{\raggedright $+0.725$\\$[+0.639,\,+0.807]$\\$n=163/60$}\\
9B M1$'$ / L27 & noise & \parbox[t]{\linewidth}{\raggedright $+0.640$\\$[+0.498,\,+0.807]$\\$n=163/60$} & \parbox[t]{\linewidth}{\raggedright $+0.318$\\$[+0.227,\,+0.409]$\\$n=163/60$} & \parbox[t]{\linewidth}{\raggedright $+0.835$\\$[+0.763,\,+0.902]$\\$n=163/60$}\\
\end{longtable}\endgroup

\subsection{Attention knockout and individual heads}
\label{app:mech-knockout}

At the decision slot, knockout masks attention to a class of key positions. The original-side loss is $(m_{\rm base}-m_{\rm knock})/e$; counterfactual-side recovery is $(m_{\rm knock}-m_{\rm base})/e$. Matched-control columns instead report the unnormalized change $\Delta m$ in nats. They must not be read as recovery fractions or mechanically subtracted from ratios computed on different records.

\rev{Each source is a set of key positions. On the document side, \emph{title} is the title, $s$ is the evidence sentence, $H_{\rm out}$ and $x_{\rm out}$ are the mentions of the protagonist $H$ and of the supporting entity $x$ outside $s$, and \emph{other} is the rest of the document. \emph{all\_cues} masks the title, $H_{\rm out}$ and $x_{\rm out}$ together, \emph{not\_s} masks the whole document except $s$, and \emph{doc} masks the whole document. On the prompt side, \emph{tmpl} is the instruction text and chat markup. The pre-entity classes refer to the entity list that the output begins with. \emph{pre\_H}, \emph{pre\_x} and \emph{pre\_by} are the entries of $H$, $x$ and the bystander entity, \emph{pre\_ents} is every entry, and \emph{pre\_all} is the whole output prefix before the decision slot.} Effects at pre-$H$ and pre-$x$ also occur in matched controls and therefore do not specifically identify document-role mediation. Joint or whole-document masks need not equal the sum of constituent masks. Individual heads are ablated at layer 27; all-head and selected-head combinations are reported alongside them.

Identity tests within one forward pass are near numerical zero (approximately $7\times10^{-5}$ and $2\times10^{-5}$ nats for M0 and M1$'$). Cross-batch identity differences are larger (approximately 0.064 and 0.0017 nats, respectively). The former is an implementation check; the latter is a raw-score numerical floor, not a normalized recovery threshold.

\begingroup\footnotesize
\setlength{\tabcolsep}{3pt}\renewcommand{\arraystretch}{1.08}
\begin{longtable}{>{\raggedright\arraybackslash}p{\dimexpr 0.16\linewidth-2\tabcolsep\relax}>{\raggedright\arraybackslash}p{\dimexpr 0.15\linewidth-2\tabcolsep\relax}>{\raggedright\arraybackslash}p{\dimexpr 0.23\linewidth-2\tabcolsep\relax}>{\raggedright\arraybackslash}p{\dimexpr 0.23\linewidth-2\tabcolsep\relax}>{\raggedright\arraybackslash}p{\dimexpr 0.23\linewidth-2\tabcolsep\relax}}
\caption{9B validation source knockouts at layer 27 and available joint-layer masks. Each statistic retains its own record/document denominator. \rev{M0 is the base model and M1$'$ the standard-target fine-tune. Original loss is the share of the swap effect removed when the source is masked in the original document. CF recovery is the share restored when the source is masked in the swapped document. Matched $\Delta m$ is the raw change in nats on matched-null records. The sources are defined in the text above. For example, all\_cues masks the title and the mentions of both scored entities outside the evidence sentence.}}
\label{tab:mech-knock}\\
\toprule
Model / layer & Source & Original loss & CF recovery & Matched $\Delta m$\\ \midrule
\endfirsthead
\multicolumn{5}{l}{\footnotesize Table \thetable\ (continued)}\\
\toprule
Model / layer & Source & Original loss & CF recovery & Matched $\Delta m$\\ \midrule
\endhead
\midrule\multicolumn{5}{r}{\footnotesize Continued on next page}\\\endfoot
\bottomrule\endlastfoot
9B M0 / L27 & H\_out & \parbox[t]{\linewidth}{\raggedright $+0.028$\\$[-0.014,\,+0.069]$\\$n=167/63$} & \parbox[t]{\linewidth}{\raggedright $-0.006$\\$[-0.035,\,+0.029]$\\$n=153/60$} & \parbox[t]{\linewidth}{\raggedright $-0.168$\\$[-0.260,\,-0.071]$\\$n=60/40$}\\
9B M0 / L27 & all\_cues & \parbox[t]{\linewidth}{\raggedright $+0.025$\\$[-0.026,\,+0.087]$\\$n=167/63$} & \parbox[t]{\linewidth}{\raggedright $-0.001$\\$[-0.113,\,+0.080]$\\$n=167/63$} & \parbox[t]{\linewidth}{\raggedright $+0.006$\\$[-0.191,\,+0.152]$\\$n=60/40$}\\
9B M0 / L27 & doc & \parbox[t]{\linewidth}{\raggedright $+0.103$\\$[+0.032,\,+0.191]$\\$n=167/63$} & \parbox[t]{\linewidth}{\raggedright $+0.038$\\$[-0.035,\,+0.109]$\\$n=167/63$} & \parbox[t]{\linewidth}{\raggedright $-0.377$\\$[-0.628,\,-0.146]$\\$n=60/40$}\\
9B M0 / L27 & not\_s & \parbox[t]{\linewidth}{\raggedright $+0.046$\\$[-0.006,\,+0.097]$\\$n=167/63$} & \parbox[t]{\linewidth}{\raggedright $+0.071$\\$[-0.022,\,+0.145]$\\$n=167/63$} & \parbox[t]{\linewidth}{\raggedright $-0.190$\\$[-0.459,\,+0.045]$\\$n=60/40$}\\
9B M0 / L27 & other & \parbox[t]{\linewidth}{\raggedright $+0.046$\\$[+0.011,\,+0.079]$\\$n=167/63$} & \parbox[t]{\linewidth}{\raggedright $+0.015$\\$[-0.029,\,+0.059]$\\$n=167/63$} & \parbox[t]{\linewidth}{\raggedright $-0.238$\\$[-0.381,\,-0.102]$\\$n=60/40$}\\
9B M0 / L27 & pre\_H & \parbox[t]{\linewidth}{\raggedright $+0.155$\\$[+0.068,\,+0.241]$\\$n=164/61$} & \parbox[t]{\linewidth}{\raggedright $-0.230$\\$[-0.330,\,-0.133]$\\$n=164/61$} & \parbox[t]{\linewidth}{\raggedright $-1.034$\\$[-1.389,\,-0.687]$\\$n=59/39$}\\
9B M0 / L27 & pre\_all & \parbox[t]{\linewidth}{\raggedright $-0.221$\\$[-0.383,\,-0.085]$\\$n=167/63$} & \parbox[t]{\linewidth}{\raggedright $-0.084$\\$[-0.162,\,+0.005]$\\$n=167/63$} & \parbox[t]{\linewidth}{\raggedright $+0.420$\\$[-0.100,\,+0.943]$\\$n=60/40$}\\
9B M0 / L27 & pre\_by & \parbox[t]{\linewidth}{\raggedright $-0.009$\\$[-0.040,\,+0.018]$\\$n=39/17$} & \parbox[t]{\linewidth}{\raggedright $-0.009$\\$[-0.037,\,+0.010]$\\$n=39/17$} & \parbox[t]{\linewidth}{\raggedright $+0.019$\\$[-0.123,\,+0.161]$\\$n=15/12$}\\
9B M0 / L27 & pre\_ents & \parbox[t]{\linewidth}{\raggedright $-0.218$\\$[-0.380,\,-0.077]$\\$n=167/63$} & \parbox[t]{\linewidth}{\raggedright $-0.084$\\$[-0.164,\,+0.006]$\\$n=167/63$} & \parbox[t]{\linewidth}{\raggedright $+0.398$\\$[-0.136,\,+0.904]$\\$n=60/40$}\\
9B M0 / L27 & pre\_x & \parbox[t]{\linewidth}{\raggedright $-0.356$\\$[-0.533,\,-0.180]$\\$n=167/63$} & \parbox[t]{\linewidth}{\raggedright $+0.166$\\$[+0.058,\,+0.288]$\\$n=167/63$} & \parbox[t]{\linewidth}{\raggedright $+1.580$\\$[+1.283,\,+1.938]$\\$n=60/40$}\\
9B M0 / L27 & s & \parbox[t]{\linewidth}{\raggedright $+0.032$\\$[+0.006,\,+0.071]$\\$n=167/63$} & \parbox[t]{\linewidth}{\raggedright $-0.021$\\$[-0.060,\,+0.008]$\\$n=167/63$} & \parbox[t]{\linewidth}{\raggedright $-0.078$\\$[-0.153,\,-0.011]$\\$n=60/40$}\\
9B M0 / L27 & title & \parbox[t]{\linewidth}{\raggedright $+0.046$\\$[+0.010,\,+0.097]$\\$n=158/61$} & \parbox[t]{\linewidth}{\raggedright $-0.023$\\$[-0.076,\,+0.016]$\\$n=158/61$} & \parbox[t]{\linewidth}{\raggedright $-0.150$\\$[-0.240,\,-0.068]$\\$n=55/38$}\\
9B M0 / L27 & tmpl & \parbox[t]{\linewidth}{\raggedright $+0.015$\\$[+0.003,\,+0.030]$\\$n=167/63$} & \parbox[t]{\linewidth}{\raggedright $+0.011$\\$[-0.007,\,+0.029]$\\$n=167/63$} & \parbox[t]{\linewidth}{\raggedright $-0.022$\\$[-0.080,\,+0.034]$\\$n=60/40$}\\
9B M0 / L27 & x\_out & \parbox[t]{\linewidth}{\raggedright $-0.035$\\$[-0.071,\,+0.009]$\\$n=153/60$} & \parbox[t]{\linewidth}{\raggedright $+0.025$\\$[-0.080,\,+0.091]$\\$n=167/63$} & \parbox[t]{\linewidth}{\raggedright $+0.379$\\$[+0.244,\,+0.511]$\\$n=55/37$}\\
9B M1$'$ / L27 & H\_out & \parbox[t]{\linewidth}{\raggedright $+0.186$\\$[+0.066,\,+0.303]$\\$n=160/61$} & \parbox[t]{\linewidth}{\raggedright $-0.045$\\$[-0.154,\,+0.058]$\\$n=149/60$} & \parbox[t]{\linewidth}{\raggedright $-0.697$\\$[-1.012,\,-0.446]$\\$n=60/40$}\\
9B M1$'$ / L27 & all\_cues & \parbox[t]{\linewidth}{\raggedright $+0.129$\\$[+0.005,\,+0.256]$\\$n=160/61$} & \parbox[t]{\linewidth}{\raggedright $+0.309$\\$[+0.156,\,+0.467]$\\$n=160/61$} & \parbox[t]{\linewidth}{\raggedright $-0.506$\\$[-0.866,\,-0.186]$\\$n=60/40$}\\
9B M1$'$ / L27 & doc & \parbox[t]{\linewidth}{\raggedright $+0.172$\\$[+0.023,\,+0.341]$\\$n=160/61$} & \parbox[t]{\linewidth}{\raggedright $+0.286$\\$[+0.143,\,+0.434]$\\$n=160/61$} & \parbox[t]{\linewidth}{\raggedright $-0.584$\\$[-0.945,\,-0.237]$\\$n=60/40$}\\
9B M1$'$ / L27 & not\_s & \parbox[t]{\linewidth}{\raggedright $+0.135$\\$[+0.026,\,+0.263]$\\$n=160/61$} & \parbox[t]{\linewidth}{\raggedright $+0.328$\\$[+0.192,\,+0.476]$\\$n=160/61$} & \parbox[t]{\linewidth}{\raggedright $-0.360$\\$[-0.734,\,+0.017]$\\$n=60/40$}\\
9B M1$'$ / L27 & other & \parbox[t]{\linewidth}{\raggedright $+0.018$\\$[-0.040,\,+0.081]$\\$n=160/61$} & \parbox[t]{\linewidth}{\raggedright $-0.048$\\$[-0.102,\,+0.008]$\\$n=160/61$} & \parbox[t]{\linewidth}{\raggedright $+0.046$\\$[-0.122,\,+0.201]$\\$n=60/40$}\\
9B M1$'$ / L27 & pre\_H & \parbox[t]{\linewidth}{\raggedright $+0.312$\\$[+0.133,\,+0.524]$\\$n=156/58$} & \parbox[t]{\linewidth}{\raggedright $-0.377$\\$[-0.572,\,-0.194]$\\$n=156/58$} & \parbox[t]{\linewidth}{\raggedright $-1.224$\\$[-1.658,\,-0.872]$\\$n=59/39$}\\
9B M1$'$ / L27 & pre\_all & \parbox[t]{\linewidth}{\raggedright $-0.154$\\$[-0.487,\,+0.238]$\\$n=160/61$} & \parbox[t]{\linewidth}{\raggedright $-0.321$\\$[-0.562,\,-0.115]$\\$n=160/61$} & \parbox[t]{\linewidth}{\raggedright $+0.807$\\$[+0.071,\,+1.573]$\\$n=60/40$}\\
9B M1$'$ / L27 & pre\_by & \parbox[t]{\linewidth}{\raggedright $-0.013$\\$[-0.072,\,+0.048]$\\$n=37/18$} & \parbox[t]{\linewidth}{\raggedright $+0.006$\\$[-0.051,\,+0.045]$\\$n=37/18$} & \parbox[t]{\linewidth}{\raggedright $+0.154$\\$[-0.013,\,+0.387]$\\$n=15/12$}\\
9B M1$'$ / L27 & pre\_ents & \parbox[t]{\linewidth}{\raggedright $-0.165$\\$[-0.489,\,+0.197]$\\$n=160/61$} & \parbox[t]{\linewidth}{\raggedright $-0.308$\\$[-0.529,\,-0.106]$\\$n=160/61$} & \parbox[t]{\linewidth}{\raggedright $+0.826$\\$[-0.010,\,+1.565]$\\$n=60/40$}\\
9B M1$'$ / L27 & pre\_x & \parbox[t]{\linewidth}{\raggedright $-0.280$\\$[-0.562,\,+0.031]$\\$n=160/61$} & \parbox[t]{\linewidth}{\raggedright $+0.166$\\$[-0.062,\,+0.360]$\\$n=160/61$} & \parbox[t]{\linewidth}{\raggedright $+1.498$\\$[+1.076,\,+2.020]$\\$n=60/40$}\\
9B M1$'$ / L27 & s & \parbox[t]{\linewidth}{\raggedright $+0.013$\\$[-0.047,\,+0.069]$\\$n=160/61$} & \parbox[t]{\linewidth}{\raggedright $-0.054$\\$[-0.131,\,+0.020]$\\$n=160/61$} & \parbox[t]{\linewidth}{\raggedright $-0.111$\\$[-0.292,\,+0.086]$\\$n=60/40$}\\
9B M1$'$ / L27 & title & \parbox[t]{\linewidth}{\raggedright $+0.124$\\$[+0.019,\,+0.235]$\\$n=153/59$} & \parbox[t]{\linewidth}{\raggedright $+0.090$\\$[+0.011,\,+0.180]$\\$n=153/59$} & \parbox[t]{\linewidth}{\raggedright $-0.570$\\$[-0.839,\,-0.319]$\\$n=55/38$}\\
9B M1$'$ / L27 & tmpl & \parbox[t]{\linewidth}{\raggedright $+0.003$\\$[-0.043,\,+0.051]$\\$n=160/61$} & \parbox[t]{\linewidth}{\raggedright $-0.030$\\$[-0.072,\,+0.013]$\\$n=160/61$} & \parbox[t]{\linewidth}{\raggedright $+0.081$\\$[-0.043,\,+0.204]$\\$n=60/40$}\\
9B M1$'$ / L27 & x\_out & \parbox[t]{\linewidth}{\raggedright $-0.103$\\$[-0.223,\,-0.000]$\\$n=149/60$} & \parbox[t]{\linewidth}{\raggedright $+0.354$\\$[+0.218,\,+0.519]$\\$n=160/61$} & \parbox[t]{\linewidth}{\raggedright $+0.425$\\$[+0.241,\,+0.640]$\\$n=55/37$}\\
\end{longtable}\endgroup

\begingroup\footnotesize
\setlength{\tabcolsep}{3pt}\renewcommand{\arraystretch}{1.08}
\begin{longtable}{>{\raggedright\arraybackslash}p{\dimexpr 0.13\linewidth-2\tabcolsep\relax}>{\raggedright\arraybackslash}p{\dimexpr 0.15\linewidth-2\tabcolsep\relax}>{\raggedright\arraybackslash}p{\dimexpr 0.24\linewidth-2\tabcolsep\relax}>{\raggedright\arraybackslash}p{\dimexpr 0.24\linewidth-2\tabcolsep\relax}>{\raggedright\arraybackslash}p{\dimexpr 0.24\linewidth-2\tabcolsep\relax}}
\caption{All individual layer-27 head ablations and tested combinations (validation).}\label{tab:mech-heads}\\
\toprule
Model & Head(s) & Original loss & CF recovery & Matched $\Delta m$\\ \midrule
\endfirsthead
\multicolumn{5}{l}{\footnotesize Table \thetable\ (continued)}\\
\toprule
Model & Head(s) & Original loss & CF recovery & Matched $\Delta m$\\ \midrule
\endhead
\midrule\multicolumn{5}{r}{\footnotesize Continued on next page}\\\endfoot
\bottomrule\endlastfoot
9B M0 & head0 & \parbox[t]{\linewidth}{\raggedright $-0.009$\\$[-0.040,\,+0.011]$\\$n=115/55$} & \parbox[t]{\linewidth}{\raggedright $+0.006$\\$[-0.008,\,+0.027]$\\$n=115/55$} & \parbox[t]{\linewidth}{\raggedright $+0.078$\\$[-0.018,\,+0.250]$\\$n=40/29$}\\
9B M0 & head1 & \parbox[t]{\linewidth}{\raggedright $+0.035$\\$[+0.010,\,+0.064]$\\$n=115/55$} & \parbox[t]{\linewidth}{\raggedright $+0.012$\\$[-0.011,\,+0.034]$\\$n=115/55$} & \parbox[t]{\linewidth}{\raggedright $-0.022$\\$[-0.114,\,+0.070]$\\$n=40/29$}\\
9B M0 & head2 & \parbox[t]{\linewidth}{\raggedright $-0.014$\\$[-0.029,\,-0.002]$\\$n=115/55$} & \parbox[t]{\linewidth}{\raggedright $-0.003$\\$[-0.011,\,+0.006]$\\$n=115/55$} & \parbox[t]{\linewidth}{\raggedright $+0.053$\\$[+0.002,\,+0.115]$\\$n=40/29$}\\
9B M0 & head3 & \parbox[t]{\linewidth}{\raggedright $+0.001$\\$[-0.015,\,+0.016]$\\$n=115/55$} & \parbox[t]{\linewidth}{\raggedright $+0.009$\\$[-0.002,\,+0.019]$\\$n=115/55$} & \parbox[t]{\linewidth}{\raggedright $+0.034$\\$[-0.027,\,+0.095]$\\$n=40/29$}\\
9B M0 & head4 & \parbox[t]{\linewidth}{\raggedright $+0.039$\\$[-0.032,\,+0.126]$\\$n=115/55$} & \parbox[t]{\linewidth}{\raggedright $-0.041$\\$[-0.123,\,+0.030]$\\$n=115/55$} & \parbox[t]{\linewidth}{\raggedright $-0.064$\\$[-0.241,\,+0.071]$\\$n=40/29$}\\
9B M0 & head5 & \parbox[t]{\linewidth}{\raggedright $+0.109$\\$[-0.051,\,+0.321]$\\$n=115/55$} & \parbox[t]{\linewidth}{\raggedright $-0.098$\\$[-0.263,\,+0.056]$\\$n=115/55$} & \parbox[t]{\linewidth}{\raggedright $-0.108$\\$[-0.798,\,+0.609]$\\$n=40/29$}\\
9B M0 & head6 & \parbox[t]{\linewidth}{\raggedright $-0.010$\\$[-0.072,\,+0.044]$\\$n=115/55$} & \parbox[t]{\linewidth}{\raggedright $+0.017$\\$[-0.035,\,+0.081]$\\$n=115/55$} & \parbox[t]{\linewidth}{\raggedright $+0.051$\\$[-0.299,\,+0.347]$\\$n=40/29$}\\
9B M0 & head7 & \parbox[t]{\linewidth}{\raggedright $+0.007$\\$[-0.010,\,+0.026]$\\$n=115/55$} & \parbox[t]{\linewidth}{\raggedright $-0.001$\\$[-0.014,\,+0.012]$\\$n=115/55$} & \parbox[t]{\linewidth}{\raggedright $-0.013$\\$[-0.062,\,+0.038]$\\$n=40/29$}\\
9B M0 & head8 & \parbox[t]{\linewidth}{\raggedright $+0.006$\\$[-0.027,\,+0.039]$\\$n=115/55$} & \parbox[t]{\linewidth}{\raggedright $+0.002$\\$[-0.025,\,+0.033]$\\$n=115/55$} & \parbox[t]{\linewidth}{\raggedright $-0.022$\\$[-0.125,\,+0.072]$\\$n=40/29$}\\
9B M0 & head9 & \parbox[t]{\linewidth}{\raggedright $+0.008$\\$[-0.002,\,+0.017]$\\$n=115/55$} & \parbox[t]{\linewidth}{\raggedright $+0.009$\\$[-0.002,\,+0.024]$\\$n=115/55$} & \parbox[t]{\linewidth}{\raggedright $-0.032$\\$[-0.073,\,+0.011]$\\$n=40/29$}\\
9B M0 & head10 & \parbox[t]{\linewidth}{\raggedright $+0.001$\\$[-0.175,\,+0.137]$\\$n=115/55$} & \parbox[t]{\linewidth}{\raggedright $+0.019$\\$[-0.099,\,+0.170]$\\$n=115/55$} & \parbox[t]{\linewidth}{\raggedright $-0.094$\\$[-0.584,\,+0.396]$\\$n=40/29$}\\
9B M0 & head11 & \parbox[t]{\linewidth}{\raggedright $-0.051$\\$[-0.146,\,+0.034]$\\$n=115/55$} & \parbox[t]{\linewidth}{\raggedright $+0.013$\\$[-0.076,\,+0.101]$\\$n=115/55$} & \parbox[t]{\linewidth}{\raggedright $+0.223$\\$[-0.121,\,+0.643]$\\$n=40/29$}\\
9B M0 & head12 & \parbox[t]{\linewidth}{\raggedright $+0.063$\\$[-0.082,\,+0.250]$\\$n=115/55$} & \parbox[t]{\linewidth}{\raggedright $-0.041$\\$[-0.221,\,+0.110]$\\$n=115/55$} & \parbox[t]{\linewidth}{\raggedright $+0.057$\\$[-0.185,\,+0.339]$\\$n=40/29$}\\
9B M0 & head13 & \parbox[t]{\linewidth}{\raggedright $+0.027$\\$[+0.007,\,+0.046]$\\$n=115/55$} & \parbox[t]{\linewidth}{\raggedright $+0.009$\\$[-0.009,\,+0.028]$\\$n=115/55$} & \parbox[t]{\linewidth}{\raggedright $-0.049$\\$[-0.122,\,+0.027]$\\$n=40/29$}\\
9B M0 & head14 & \parbox[t]{\linewidth}{\raggedright $+0.010$\\$[-0.000,\,+0.022]$\\$n=115/55$} & \parbox[t]{\linewidth}{\raggedright $-0.004$\\$[-0.012,\,+0.002]$\\$n=115/55$} & \parbox[t]{\linewidth}{\raggedright $-0.003$\\$[-0.024,\,+0.021]$\\$n=40/29$}\\
9B M0 & head15 & \parbox[t]{\linewidth}{\raggedright $+0.002$\\$[-0.019,\,+0.021]$\\$n=115/55$} & \parbox[t]{\linewidth}{\raggedright $+0.009$\\$[-0.002,\,+0.025]$\\$n=115/55$} & \parbox[t]{\linewidth}{\raggedright $+0.097$\\$[+0.013,\,+0.237]$\\$n=40/29$}\\
9B M0 & head\_all & \parbox[t]{\linewidth}{\raggedright $+0.064$\\$[-0.159,\,+0.293]$\\$n=115/55$} & \parbox[t]{\linewidth}{\raggedright $-0.155$\\$[-0.385,\,+0.055]$\\$n=115/55$} & \parbox[t]{\linewidth}{\raggedright $+0.507$\\$[-0.269,\,+1.266]$\\$n=40/29$}\\
9B M0 & top2 & \parbox[t]{\linewidth}{\raggedright $+0.145$\\$[+0.001,\,+0.362]$\\$n=115/55$} & \parbox[t]{\linewidth}{\raggedright $-0.124$\\$[-0.286,\,+0.007]$\\$n=115/55$} & \parbox[t]{\linewidth}{\raggedright $-0.070$\\$[-0.816,\,+0.707]$\\$n=40/29$}\\
9B M0 & top3 & \parbox[t]{\linewidth}{\raggedright $+0.175$\\$[-0.003,\,+0.398]$\\$n=115/55$} & \parbox[t]{\linewidth}{\raggedright $-0.171$\\$[-0.336,\,-0.024]$\\$n=115/55$} & \parbox[t]{\linewidth}{\raggedright $-0.141$\\$[-0.818,\,+0.635]$\\$n=40/29$}\\
9B M1$'$ & head0 & \parbox[t]{\linewidth}{\raggedright $+0.023$\\$[-0.030,\,+0.097]$\\$n=117/56$} & \parbox[t]{\linewidth}{\raggedright $-0.008$\\$[-0.084,\,+0.044]$\\$n=117/56$} & \parbox[t]{\linewidth}{\raggedright $+0.080$\\$[-0.027,\,+0.267]$\\$n=40/29$}\\
9B M1$'$ & head1 & \parbox[t]{\linewidth}{\raggedright $-0.037$\\$[-0.120,\,+0.043]$\\$n=117/56$} & \parbox[t]{\linewidth}{\raggedright $+0.020$\\$[-0.056,\,+0.094]$\\$n=117/56$} & \parbox[t]{\linewidth}{\raggedright $+0.110$\\$[-0.073,\,+0.280]$\\$n=40/29$}\\
9B M1$'$ & head2 & \parbox[t]{\linewidth}{\raggedright $-0.015$\\$[-0.047,\,+0.017]$\\$n=117/56$} & \parbox[t]{\linewidth}{\raggedright $+0.030$\\$[+0.007,\,+0.057]$\\$n=117/56$} & \parbox[t]{\linewidth}{\raggedright $+0.029$\\$[-0.057,\,+0.095]$\\$n=40/29$}\\
9B M1$'$ & head3 & \parbox[t]{\linewidth}{\raggedright $+0.012$\\$[-0.016,\,+0.042]$\\$n=117/56$} & \parbox[t]{\linewidth}{\raggedright $+0.014$\\$[-0.008,\,+0.037]$\\$n=117/56$} & \parbox[t]{\linewidth}{\raggedright $-0.079$\\$[-0.175,\,+0.001]$\\$n=40/29$}\\
9B M1$'$ & head4 & \parbox[t]{\linewidth}{\raggedright $-0.076$\\$[-0.194,\,+0.029]$\\$n=117/56$} & \parbox[t]{\linewidth}{\raggedright $+0.074$\\$[-0.026,\,+0.198]$\\$n=117/56$} & \parbox[t]{\linewidth}{\raggedright $-0.124$\\$[-0.376,\,+0.129]$\\$n=40/29$}\\
9B M1$'$ & head5 & \parbox[t]{\linewidth}{\raggedright $+0.031$\\$[-0.213,\,+0.261]$\\$n=117/56$} & \parbox[t]{\linewidth}{\raggedright $-0.034$\\$[-0.257,\,+0.193]$\\$n=117/56$} & \parbox[t]{\linewidth}{\raggedright $-0.141$\\$[-0.897,\,+0.619]$\\$n=40/29$}\\
9B M1$'$ & head6 & \parbox[t]{\linewidth}{\raggedright $-0.037$\\$[-0.157,\,+0.063]$\\$n=117/56$} & \parbox[t]{\linewidth}{\raggedright $+0.065$\\$[-0.036,\,+0.193]$\\$n=117/56$} & \parbox[t]{\linewidth}{\raggedright $+0.056$\\$[-0.367,\,+0.421]$\\$n=40/29$}\\
9B M1$'$ & head7 & \parbox[t]{\linewidth}{\raggedright $+0.026$\\$[-0.001,\,+0.061]$\\$n=117/56$} & \parbox[t]{\linewidth}{\raggedright $+0.010$\\$[-0.013,\,+0.030]$\\$n=117/56$} & \parbox[t]{\linewidth}{\raggedright $-0.011$\\$[-0.108,\,+0.084]$\\$n=40/29$}\\
9B M1$'$ & head8 & \parbox[t]{\linewidth}{\raggedright $+0.015$\\$[-0.053,\,+0.088]$\\$n=117/56$} & \parbox[t]{\linewidth}{\raggedright $-0.020$\\$[-0.098,\,+0.050]$\\$n=117/56$} & \parbox[t]{\linewidth}{\raggedright $+0.087$\\$[-0.080,\,+0.246]$\\$n=40/29$}\\
9B M1$'$ & head9 & \parbox[t]{\linewidth}{\raggedright $+0.023$\\$[-0.000,\,+0.053]$\\$n=117/56$} & \parbox[t]{\linewidth}{\raggedright $-0.001$\\$[-0.023,\,+0.022]$\\$n=117/56$} & \parbox[t]{\linewidth}{\raggedright $-0.013$\\$[-0.077,\,+0.048]$\\$n=40/29$}\\
9B M1$'$ & head10 & \parbox[t]{\linewidth}{\raggedright $+0.144$\\$[-0.046,\,+0.353]$\\$n=117/56$} & \parbox[t]{\linewidth}{\raggedright $-0.071$\\$[-0.270,\,+0.133]$\\$n=117/56$} & \parbox[t]{\linewidth}{\raggedright $-0.273$\\$[-0.844,\,+0.233]$\\$n=40/29$}\\
9B M1$'$ & head11 & \parbox[t]{\linewidth}{\raggedright $+0.178$\\$[-0.064,\,+0.458]$\\$n=117/56$} & \parbox[t]{\linewidth}{\raggedright $-0.052$\\$[-0.339,\,+0.186]$\\$n=117/56$} & \parbox[t]{\linewidth}{\raggedright $+0.069$\\$[-0.344,\,+0.536]$\\$n=40/29$}\\
9B M1$'$ & head12 & \parbox[t]{\linewidth}{\raggedright $+0.074$\\$[-0.093,\,+0.282]$\\$n=117/56$} & \parbox[t]{\linewidth}{\raggedright $-0.028$\\$[-0.247,\,+0.134]$\\$n=117/56$} & \parbox[t]{\linewidth}{\raggedright $+0.100$\\$[-0.295,\,+0.545]$\\$n=40/29$}\\
9B M1$'$ & head13 & \parbox[t]{\linewidth}{\raggedright $+0.005$\\$[-0.075,\,+0.097]$\\$n=117/56$} & \parbox[t]{\linewidth}{\raggedright $-0.010$\\$[-0.091,\,+0.067]$\\$n=117/56$} & \parbox[t]{\linewidth}{\raggedright $+0.020$\\$[-0.135,\,+0.166]$\\$n=40/29$}\\
9B M1$'$ & head14 & \parbox[t]{\linewidth}{\raggedright $+0.017$\\$[+0.001,\,+0.038]$\\$n=117/56$} & \parbox[t]{\linewidth}{\raggedright $+0.003$\\$[-0.018,\,+0.020]$\\$n=117/56$} & \parbox[t]{\linewidth}{\raggedright $-0.033$\\$[-0.082,\,+0.010]$\\$n=40/29$}\\
9B M1$'$ & head15 & \parbox[t]{\linewidth}{\raggedright $+0.006$\\$[-0.010,\,+0.025]$\\$n=117/56$} & \parbox[t]{\linewidth}{\raggedright $+0.001$\\$[-0.020,\,+0.021]$\\$n=117/56$} & \parbox[t]{\linewidth}{\raggedright $+0.057$\\$[-0.030,\,+0.195]$\\$n=40/29$}\\
9B M1$'$ & head\_all & \parbox[t]{\linewidth}{\raggedright $+0.265$\\$[-0.238,\,+0.845]$\\$n=117/56$} & \parbox[t]{\linewidth}{\raggedright $-0.024$\\$[-0.540,\,+0.429]$\\$n=117/56$} & \parbox[t]{\linewidth}{\raggedright $-0.315$\\$[-1.594,\,+1.169]$\\$n=40/29$}\\
9B M1$'$ & top2 & \parbox[t]{\linewidth}{\raggedright $+0.266$\\$[+0.040,\,+0.548]$\\$n=117/56$} & \parbox[t]{\linewidth}{\raggedright $-0.124$\\$[-0.398,\,+0.123]$\\$n=117/56$} & \parbox[t]{\linewidth}{\raggedright $-0.210$\\$[-0.747,\,+0.439]$\\$n=40/29$}\\
9B M1$'$ & top3 & \parbox[t]{\linewidth}{\raggedright $+0.347$\\$[+0.018,\,+0.720]$\\$n=117/56$} & \parbox[t]{\linewidth}{\raggedright $-0.176$\\$[-0.528,\,+0.131]$\\$n=117/56$} & \parbox[t]{\linewidth}{\raggedright $-0.124$\\$[-0.724,\,+0.553]$\\$n=40/29$}\\
\end{longtable}\endgroup

\subsection{Score steering: dose curves and controls}
\label{app:mech-steering}

For selected key positions, the intervention adds $\log\alpha$ to the attention logits before normalization. Thus $\alpha=1$ leaves the attention distribution unchanged and $\alpha=0$ masks the keys. The $x$ arm targets document mentions of $x$; the $H_{\rm out}$ arm targets protagonist mentions outside the evidence sentence. Despite the archived name \texttt{lower\_H}, the latter enhances $H_{\rm out}$ for $\alpha>1$ and suppresses it for $\alpha<1$. The joint arm enhances $x$ and suppresses $H_{\rm out}$ by reciprocal factors. Random-position controls use the same number of random document positions outside the target class; bystander controls target the bystander's mentions. In the joint arm the random control uses two disjoint sets with opposite logit shifts, whereas the bystander control uses a single set with the positive shift.

All score deltas compare the intervention with its own $\alpha=1$ baseline on the same record and side. The principal dose panel uses $\alpha\in\{0,0.5,2,4\}$; validation and adapter extensions also include other recorded doses. A negative $\Delta m$ favors $x$ relative to $H$. Validation curves are separated from test curves; a small positive control effect is not treated as identically zero.

\begingroup\footnotesize
\setlength{\tabcolsep}{3pt}\renewcommand{\arraystretch}{1.08}
\begin{longtable}{>{\raggedright\arraybackslash}p{\dimexpr 0.24\linewidth-2\tabcolsep\relax}>{\raggedright\arraybackslash}p{\dimexpr 0.19\linewidth-2\tabcolsep\relax}>{\raggedright\arraybackslash}p{\dimexpr 0.19\linewidth-2\tabcolsep\relax}>{\raggedright\arraybackslash}p{\dimexpr 0.19\linewidth-2\tabcolsep\relax}>{\raggedright\arraybackslash}p{\dimexpr 0.19\linewidth-2\tabcolsep\relax}}
\caption{Test head-margin changes ($\Delta m$, nats): complete dose curves for targets, random positions, and bystanders.}\label{tab:mech-score-test}\\
\toprule
Model / arm / control & $\alpha=0$ & $\alpha=0.5$ & $\alpha=2$ & $\alpha=4$\\ \midrule
\endfirsthead
\multicolumn{5}{l}{\footnotesize Table \thetable\ (continued)}\\
\toprule
Model / arm / control & $\alpha=0$ & $\alpha=0.5$ & $\alpha=2$ & $\alpha=4$\\ \midrule
\endhead
\midrule\multicolumn{5}{r}{\footnotesize Continued on next page}\\\endfoot
\bottomrule\endlastfoot
Gemma / L41\newline $H_{\rm out}$, bystander\newline $n=69/22$ & \parbox[t]{\linewidth}{\raggedright $+0.030$\\$[-0.083,\,+0.195]$} & \parbox[t]{\linewidth}{\raggedright $+0.004$\\$[-0.072,\,+0.107]$} & \parbox[t]{\linewidth}{\raggedright $+0.056$\\$[-0.097,\,+0.233]$} & \parbox[t]{\linewidth}{\raggedright $+0.104$\\$[-0.126,\,+0.349]$}\\
Gemma / L41\newline $H_{\rm out}$, random\newline $n=177/63$ & \parbox[t]{\linewidth}{\raggedright $+0.023$\\$[-0.019,\,+0.070]$} & \parbox[t]{\linewidth}{\raggedright $+0.001$\\$[-0.035,\,+0.037]$} & \parbox[t]{\linewidth}{\raggedright $+0.026$\\$[-0.017,\,+0.071]$} & \parbox[t]{\linewidth}{\raggedright $+0.051$\\$[-0.015,\,+0.122]$}\\
Gemma / L41\newline $H_{\rm out}$, target\newline $n=177/63$ & \parbox[t]{\linewidth}{\raggedright $-0.542$\\$[-0.722,\,-0.367]$} & \parbox[t]{\linewidth}{\raggedright $-0.186$\\$[-0.250,\,-0.125]$} & \parbox[t]{\linewidth}{\raggedright $+0.288$\\$[+0.186,\,+0.412]$} & \parbox[t]{\linewidth}{\raggedright $+0.632$\\$[+0.395,\,+0.951]$}\\
Gemma / L41\newline $x$ mentions, bystander\newline $n=69/22$ & \parbox[t]{\linewidth}{\raggedright $+0.030$\\$[-0.086,\,+0.175]$} & \parbox[t]{\linewidth}{\raggedright $+0.004$\\$[-0.067,\,+0.101]$} & \parbox[t]{\linewidth}{\raggedright $+0.056$\\$[-0.100,\,+0.219]$} & \parbox[t]{\linewidth}{\raggedright $+0.104$\\$[-0.175,\,+0.339]$}\\
Gemma / L41\newline $x$ mentions, random\newline $n=178/63$ & \parbox[t]{\linewidth}{\raggedright $+0.017$\\$[-0.020,\,+0.058]$} & \parbox[t]{\linewidth}{\raggedright $+0.006$\\$[-0.028,\,+0.055]$} & \parbox[t]{\linewidth}{\raggedright $-0.000$\\$[-0.040,\,+0.038]$} & \parbox[t]{\linewidth}{\raggedright $+0.011$\\$[-0.021,\,+0.050]$}\\
Gemma / L41\newline $x$ mentions, target\newline $n=178/63$ & \parbox[t]{\linewidth}{\raggedright $+0.511$\\$[+0.381,\,+0.665]$} & \parbox[t]{\linewidth}{\raggedright $+0.246$\\$[+0.173,\,+0.318]$} & \parbox[t]{\linewidth}{\raggedright $-0.370$\\$[-0.455,\,-0.280]$} & \parbox[t]{\linewidth}{\raggedright $-0.920$\\$[-1.157,\,-0.733]$}\\
9B M0 / L27\newline $H_{\rm out}$, bystander\newline $n=69/22$ & \parbox[t]{\linewidth}{\raggedright $-0.018$\\$[-0.096,\,+0.053]$} & \parbox[t]{\linewidth}{\raggedright $+0.022$\\$[-0.021,\,+0.063]$} & \parbox[t]{\linewidth}{\raggedright $+0.022$\\$[-0.064,\,+0.111]$} & \parbox[t]{\linewidth}{\raggedright $+0.037$\\$[-0.157,\,+0.237]$}\\
9B M0 / L27\newline $H_{\rm out}$, random\newline $n=174/62$ & \parbox[t]{\linewidth}{\raggedright $-0.002$\\$[-0.033,\,+0.028]$} & \parbox[t]{\linewidth}{\raggedright $+0.005$\\$[-0.013,\,+0.023]$} & \parbox[t]{\linewidth}{\raggedright $+0.030$\\$[+0.004,\,+0.060]$} & \parbox[t]{\linewidth}{\raggedright $+0.058$\\$[-0.014,\,+0.135]$}\\
9B M0 / L27\newline $H_{\rm out}$, target\newline $n=174/62$ & \parbox[t]{\linewidth}{\raggedright $-0.380$\\$[-0.555,\,-0.218]$} & \parbox[t]{\linewidth}{\raggedright $-0.158$\\$[-0.236,\,-0.087]$} & \parbox[t]{\linewidth}{\raggedright $+0.258$\\$[+0.161,\,+0.362]$} & \parbox[t]{\linewidth}{\raggedright $+0.568$\\$[+0.384,\,+0.768]$}\\
9B M0 / L27\newline $x$ mentions, bystander\newline $n=69/22$ & \parbox[t]{\linewidth}{\raggedright $-0.018$\\$[-0.099,\,+0.056]$} & \parbox[t]{\linewidth}{\raggedright $+0.022$\\$[-0.022,\,+0.064]$} & \parbox[t]{\linewidth}{\raggedright $+0.022$\\$[-0.063,\,+0.102]$} & \parbox[t]{\linewidth}{\raggedright $+0.037$\\$[-0.149,\,+0.224]$}\\
9B M0 / L27\newline $x$ mentions, random\newline $n=175/62$ & \parbox[t]{\linewidth}{\raggedright $-0.001$\\$[-0.015,\,+0.014]$} & \parbox[t]{\linewidth}{\raggedright $+0.013$\\$[-0.002,\,+0.028]$} & \parbox[t]{\linewidth}{\raggedright $+0.016$\\$[-0.000,\,+0.032]$} & \parbox[t]{\linewidth}{\raggedright $+0.023$\\$[-0.006,\,+0.051]$}\\
9B M0 / L27\newline $x$ mentions, target\newline $n=175/62$ & \parbox[t]{\linewidth}{\raggedright $+0.527$\\$[+0.334,\,+0.740]$} & \parbox[t]{\linewidth}{\raggedright $+0.254$\\$[+0.165,\,+0.351]$} & \parbox[t]{\linewidth}{\raggedright $-0.373$\\$[-0.520,\,-0.245]$} & \parbox[t]{\linewidth}{\raggedright $-0.845$\\$[-1.099,\,-0.574]$}\\
9B M1$'$ / L27\newline $H_{\rm out}$, bystander\newline $n=69/22$ & \parbox[t]{\linewidth}{\raggedright $+0.015$\\$[-0.078,\,+0.111]$} & \parbox[t]{\linewidth}{\raggedright $+0.002$\\$[-0.049,\,+0.055]$} & \parbox[t]{\linewidth}{\raggedright $-0.034$\\$[-0.090,\,+0.027]$} & \parbox[t]{\linewidth}{\raggedright $-0.064$\\$[-0.201,\,+0.078]$}\\
9B M1$'$ / L27\newline $H_{\rm out}$, random\newline $n=174/62$ & \parbox[t]{\linewidth}{\raggedright $+0.047$\\$[+0.017,\,+0.076]$} & \parbox[t]{\linewidth}{\raggedright $+0.024$\\$[-0.007,\,+0.052]$} & \parbox[t]{\linewidth}{\raggedright $-0.007$\\$[-0.042,\,+0.027]$} & \parbox[t]{\linewidth}{\raggedright $-0.043$\\$[-0.098,\,+0.008]$}\\
9B M1$'$ / L27\newline $H_{\rm out}$, target\newline $n=174/62$ & \parbox[t]{\linewidth}{\raggedright $-0.613$\\$[-0.783,\,-0.439]$} & \parbox[t]{\linewidth}{\raggedright $-0.267$\\$[-0.342,\,-0.193]$} & \parbox[t]{\linewidth}{\raggedright $+0.472$\\$[+0.339,\,+0.605]$} & \parbox[t]{\linewidth}{\raggedright $+1.080$\\$[+0.793,\,+1.368]$}\\
9B M1$'$ / L27\newline $x$ mentions, bystander\newline $n=69/22$ & \parbox[t]{\linewidth}{\raggedright $+0.015$\\$[-0.081,\,+0.108]$} & \parbox[t]{\linewidth}{\raggedright $+0.002$\\$[-0.051,\,+0.055]$} & \parbox[t]{\linewidth}{\raggedright $-0.034$\\$[-0.088,\,+0.031]$} & \parbox[t]{\linewidth}{\raggedright $-0.064$\\$[-0.193,\,+0.077]$}\\
9B M1$'$ / L27\newline $x$ mentions, random\newline $n=175/62$ & \parbox[t]{\linewidth}{\raggedright $+0.016$\\$[-0.012,\,+0.044]$} & \parbox[t]{\linewidth}{\raggedright $+0.017$\\$[-0.003,\,+0.037]$} & \parbox[t]{\linewidth}{\raggedright $+0.011$\\$[-0.014,\,+0.039]$} & \parbox[t]{\linewidth}{\raggedright $+0.014$\\$[-0.025,\,+0.057]$}\\
9B M1$'$ / L27\newline $x$ mentions, target\newline $n=175/62$ & \parbox[t]{\linewidth}{\raggedright $+0.446$\\$[+0.331,\,+0.557]$} & \parbox[t]{\linewidth}{\raggedright $+0.211$\\$[+0.161,\,+0.268]$} & \parbox[t]{\linewidth}{\raggedright $-0.354$\\$[-0.459,\,-0.253]$} & \parbox[t]{\linewidth}{\raggedright $-0.954$\\$[-1.220,\,-0.719]$}\\
Phi-4 / L27\newline $H_{\rm out}$, bystander\newline $n=69/22$ & \parbox[t]{\linewidth}{\raggedright $+0.034$\\$[-0.012,\,+0.086]$} & \parbox[t]{\linewidth}{\raggedright $-0.008$\\$[-0.038,\,+0.024]$} & \parbox[t]{\linewidth}{\raggedright $-0.045$\\$[-0.080,\,-0.005]$} & \parbox[t]{\linewidth}{\raggedright $-0.044$\\$[-0.108,\,+0.029]$}\\
Phi-4 / L27\newline $H_{\rm out}$, random\newline $n=177/63$ & \parbox[t]{\linewidth}{\raggedright $+0.000$\\$[-0.018,\,+0.017]$} & \parbox[t]{\linewidth}{\raggedright $+0.005$\\$[-0.010,\,+0.022]$} & \parbox[t]{\linewidth}{\raggedright $-0.007$\\$[-0.022,\,+0.007]$} & \parbox[t]{\linewidth}{\raggedright $-0.032$\\$[-0.054,\,-0.011]$}\\
Phi-4 / L27\newline $H_{\rm out}$, target\newline $n=177/63$ & \parbox[t]{\linewidth}{\raggedright $-0.107$\\$[-0.142,\,-0.073]$} & \parbox[t]{\linewidth}{\raggedright $-0.056$\\$[-0.078,\,-0.034]$} & \parbox[t]{\linewidth}{\raggedright $+0.056$\\$[+0.025,\,+0.086]$} & \parbox[t]{\linewidth}{\raggedright $+0.163$\\$[+0.106,\,+0.229]$}\\
Phi-4 / L27\newline $x$ mentions, bystander\newline $n=69/22$ & \parbox[t]{\linewidth}{\raggedright $+0.034$\\$[-0.013,\,+0.082]$} & \parbox[t]{\linewidth}{\raggedright $-0.008$\\$[-0.042,\,+0.022]$} & \parbox[t]{\linewidth}{\raggedright $-0.045$\\$[-0.082,\,-0.003]$} & \parbox[t]{\linewidth}{\raggedright $-0.044$\\$[-0.113,\,+0.029]$}\\
Phi-4 / L27\newline $x$ mentions, random\newline $n=178/63$ & \parbox[t]{\linewidth}{\raggedright $-0.016$\\$[-0.034,\,+0.001]$} & \parbox[t]{\linewidth}{\raggedright $-0.010$\\$[-0.027,\,+0.007]$} & \parbox[t]{\linewidth}{\raggedright $-0.012$\\$[-0.027,\,+0.005]$} & \parbox[t]{\linewidth}{\raggedright $-0.002$\\$[-0.017,\,+0.016]$}\\
Phi-4 / L27\newline $x$ mentions, target\newline $n=178/63$ & \parbox[t]{\linewidth}{\raggedright $+0.047$\\$[+0.031,\,+0.064]$} & \parbox[t]{\linewidth}{\raggedright $+0.022$\\$[+0.007,\,+0.036]$} & \parbox[t]{\linewidth}{\raggedright $-0.057$\\$[-0.078,\,-0.034]$} & \parbox[t]{\linewidth}{\raggedright $-0.141$\\$[-0.177,\,-0.104]$}\\
\end{longtable}\endgroup

\begingroup\footnotesize
\setlength{\tabcolsep}{3pt}\renewcommand{\arraystretch}{1.08}
\begin{longtable}{>{\raggedright\arraybackslash}p{\dimexpr 0.21\linewidth-2\tabcolsep\relax}>{\raggedright\arraybackslash}p{\dimexpr 0.2\linewidth-2\tabcolsep\relax}>{\raggedright\arraybackslash}p{\dimexpr 0.09\linewidth-2\tabcolsep\relax}>{\raggedright\arraybackslash}p{\dimexpr 0.3\linewidth-2\tabcolsep\relax}>{\raggedright\arraybackslash}p{\dimexpr 0.2\linewidth-2\tabcolsep\relax}}
\caption{Validation target-dose exploration, including Phi-4's additional layers. Test claims use the held-out panel above.}\label{tab:mech-score-dev}\\
\toprule
Model / layer & Arm & $\alpha$ & $\Delta m$ & Records / docs\\ \midrule
\endfirsthead
\multicolumn{5}{l}{\footnotesize Table \thetable\ (continued)}\\
\toprule
Model / layer & Arm & $\alpha$ & $\Delta m$ & Records / docs\\ \midrule
\endhead
\midrule\multicolumn{5}{r}{\footnotesize Continued on next page}\\\endfoot
\bottomrule\endlastfoot
9B M0 / L23 & $H_{\rm out}$ & 0 & \parbox[t]{\linewidth}{\raggedright $-0.079$\\$[-0.120,\,-0.040]$} & 148/65\\
9B M0 / L23 & $H_{\rm out}$ & 0.25 & \parbox[t]{\linewidth}{\raggedright $-0.053$\\$[-0.083,\,-0.025]$} & 148/65\\
9B M0 / L23 & $H_{\rm out}$ & 0.5 & \parbox[t]{\linewidth}{\raggedright $-0.033$\\$[-0.058,\,-0.008]$} & 148/65\\
9B M0 / L23 & $H_{\rm out}$ & 2 & \parbox[t]{\linewidth}{\raggedright $+0.043$\\$[+0.012,\,+0.078]$} & 148/65\\
9B M0 / L23 & $H_{\rm out}$ & 4 & \parbox[t]{\linewidth}{\raggedright $+0.124$\\$[+0.054,\,+0.199]$} & 148/65\\
9B M0 / L23 & $H_{\rm out}$ & 8 & \parbox[t]{\linewidth}{\raggedright $+0.166$\\$[+0.043,\,+0.298]$} & 148/65\\
9B M0 / L23 & $x$ mentions & 0 & \parbox[t]{\linewidth}{\raggedright $+0.094$\\$[+0.050,\,+0.147]$} & 148/65\\
9B M0 / L23 & $x$ mentions & 0.25 & \parbox[t]{\linewidth}{\raggedright $+0.085$\\$[+0.046,\,+0.131]$} & 148/65\\
9B M0 / L23 & $x$ mentions & 0.5 & \parbox[t]{\linewidth}{\raggedright $+0.045$\\$[+0.014,\,+0.085]$} & 148/65\\
9B M0 / L23 & $x$ mentions & 2 & \parbox[t]{\linewidth}{\raggedright $-0.101$\\$[-0.136,\,-0.074]$} & 148/65\\
9B M0 / L23 & $x$ mentions & 4 & \parbox[t]{\linewidth}{\raggedright $-0.219$\\$[-0.286,\,-0.158]$} & 148/65\\
9B M0 / L23 & $x$ mentions & 8 & \parbox[t]{\linewidth}{\raggedright $-0.410$\\$[-0.538,\,-0.299]$} & 148/65\\
9B M0 / L27 & $H_{\rm out}$ & 0 & \parbox[t]{\linewidth}{\raggedright $-0.269$\\$[-0.400,\,-0.173]$} & 148/65\\
9B M0 / L27 & $H_{\rm out}$ & 0.25 & \parbox[t]{\linewidth}{\raggedright $-0.184$\\$[-0.258,\,-0.119]$} & 148/65\\
9B M0 / L27 & $H_{\rm out}$ & 0.5 & \parbox[t]{\linewidth}{\raggedright $-0.114$\\$[-0.156,\,-0.076]$} & 148/65\\
9B M0 / L27 & $H_{\rm out}$ & 2 & \parbox[t]{\linewidth}{\raggedright $+0.184$\\$[+0.128,\,+0.248]$} & 148/65\\
9B M0 / L27 & $H_{\rm out}$ & 4 & \parbox[t]{\linewidth}{\raggedright $+0.470$\\$[+0.349,\,+0.606]$} & 148/65\\
9B M0 / L27 & $H_{\rm out}$ & 8 & \parbox[t]{\linewidth}{\raggedright $+0.863$\\$[+0.662,\,+1.095]$} & 148/65\\
9B M0 / L27 & $x$ mentions & 0 & \parbox[t]{\linewidth}{\raggedright $+0.380$\\$[+0.279,\,+0.483]$} & 148/65\\
9B M0 / L27 & $x$ mentions & 0.25 & \parbox[t]{\linewidth}{\raggedright $+0.275$\\$[+0.204,\,+0.348]$} & 148/65\\
9B M0 / L27 & $x$ mentions & 0.5 & \parbox[t]{\linewidth}{\raggedright $+0.169$\\$[+0.128,\,+0.221]$} & 148/65\\
9B M0 / L27 & $x$ mentions & 2 & \parbox[t]{\linewidth}{\raggedright $-0.276$\\$[-0.351,\,-0.203]$} & 148/65\\
9B M0 / L27 & $x$ mentions & 4 & \parbox[t]{\linewidth}{\raggedright $-0.698$\\$[-0.882,\,-0.539]$} & 148/65\\
9B M0 / L27 & $x$ mentions & 8 & \parbox[t]{\linewidth}{\raggedright $-1.229$\\$[-1.555,\,-0.940]$} & 148/65\\
9B M1$'$ / L27 & $H_{\rm out}$ & 0 & \parbox[t]{\linewidth}{\raggedright $-0.822$\\$[-1.094,\,-0.572]$} & 148/65\\
9B M1$'$ / L27 & $H_{\rm out}$ & 0.25 & \parbox[t]{\linewidth}{\raggedright $-0.570$\\$[-0.754,\,-0.408]$} & 148/65\\
9B M1$'$ / L27 & $H_{\rm out}$ & 0.5 & \parbox[t]{\linewidth}{\raggedright $-0.365$\\$[-0.476,\,-0.261]$} & 148/65\\
9B M1$'$ / L27 & $H_{\rm out}$ & 2 & \parbox[t]{\linewidth}{\raggedright $+0.512$\\$[+0.369,\,+0.666]$} & 148/65\\
9B M1$'$ / L27 & $H_{\rm out}$ & 4 & \parbox[t]{\linewidth}{\raggedright $+1.170$\\$[+0.897,\,+1.449]$} & 148/65\\
9B M1$'$ / L27 & $H_{\rm out}$ & 8 & \parbox[t]{\linewidth}{\raggedright $+1.856$\\$[+1.467,\,+2.258]$} & 148/65\\
9B M1$'$ / L27 & $x$ mentions & 0 & \parbox[t]{\linewidth}{\raggedright $+0.456$\\$[+0.299,\,+0.654]$} & 148/65\\
9B M1$'$ / L27 & $x$ mentions & 0.25 & \parbox[t]{\linewidth}{\raggedright $+0.309$\\$[+0.196,\,+0.440]$} & 148/65\\
9B M1$'$ / L27 & $x$ mentions & 0.5 & \parbox[t]{\linewidth}{\raggedright $+0.187$\\$[+0.120,\,+0.259]$} & 148/65\\
9B M1$'$ / L27 & $x$ mentions & 2 & \parbox[t]{\linewidth}{\raggedright $-0.347$\\$[-0.443,\,-0.259]$} & 148/65\\
9B M1$'$ / L27 & $x$ mentions & 4 & \parbox[t]{\linewidth}{\raggedright $-0.840$\\$[-1.044,\,-0.654]$} & 148/65\\
9B M1$'$ / L27 & $x$ mentions & 8 & \parbox[t]{\linewidth}{\raggedright $-1.518$\\$[-1.858,\,-1.230]$} & 148/65\\
Gemma / L41 & $H_{\rm out}$ & 0 & \parbox[t]{\linewidth}{\raggedright $-0.278$\\$[-0.485,\,-0.066]$} & 128/60\\
Gemma / L41 & $H_{\rm out}$ & 0.5 & \parbox[t]{\linewidth}{\raggedright $-0.120$\\$[-0.234,\,+0.017]$} & 128/60\\
Gemma / L41 & $H_{\rm out}$ & 2 & \parbox[t]{\linewidth}{\raggedright $+0.169$\\$[-0.038,\,+0.358]$} & 128/60\\
Gemma / L41 & $H_{\rm out}$ & 4 & \parbox[t]{\linewidth}{\raggedright $+0.408$\\$[+0.065,\,+0.743]$} & 128/60\\
Gemma / L41 & $H_{\rm out}$ & 8 & \parbox[t]{\linewidth}{\raggedright $+0.744$\\$[+0.252,\,+1.205]$} & 128/60\\
Gemma / L41 & $x$ mentions & 0 & \parbox[t]{\linewidth}{\raggedright $+0.616$\\$[+0.447,\,+0.842]$} & 128/60\\
Gemma / L41 & $x$ mentions & 0.5 & \parbox[t]{\linewidth}{\raggedright $+0.279$\\$[+0.180,\,+0.376]$} & 128/60\\
Gemma / L41 & $x$ mentions & 2 & \parbox[t]{\linewidth}{\raggedright $-0.443$\\$[-0.583,\,-0.300]$} & 128/60\\
Gemma / L41 & $x$ mentions & 4 & \parbox[t]{\linewidth}{\raggedright $-1.056$\\$[-1.384,\,-0.748]$} & 128/60\\
Gemma / L41 & $x$ mentions & 8 & \parbox[t]{\linewidth}{\raggedright $-1.786$\\$[-2.334,\,-1.377]$} & 128/60\\
Phi-4 / L23 & $H_{\rm out}$ & 0 & \parbox[t]{\linewidth}{\raggedright $+0.010$\\$[-0.017,\,+0.035]$} & 128/60\\
Phi-4 / L23 & $H_{\rm out}$ & 0.5 & \parbox[t]{\linewidth}{\raggedright $+0.023$\\$[+0.000,\,+0.042]$} & 128/60\\
Phi-4 / L23 & $H_{\rm out}$ & 2 & \parbox[t]{\linewidth}{\raggedright $+0.009$\\$[-0.009,\,+0.028]$} & 128/60\\
Phi-4 / L23 & $H_{\rm out}$ & 4 & \parbox[t]{\linewidth}{\raggedright $+0.025$\\$[-0.011,\,+0.060]$} & 128/60\\
Phi-4 / L23 & $H_{\rm out}$ & 8 & \parbox[t]{\linewidth}{\raggedright $+0.022$\\$[-0.030,\,+0.087]$} & 128/60\\
Phi-4 / L23 & $x$ mentions & 0 & \parbox[t]{\linewidth}{\raggedright $+0.017$\\$[-0.010,\,+0.040]$} & 128/60\\
Phi-4 / L23 & $x$ mentions & 0.5 & \parbox[t]{\linewidth}{\raggedright $+0.015$\\$[-0.004,\,+0.034]$} & 128/60\\
Phi-4 / L23 & $x$ mentions & 2 & \parbox[t]{\linewidth}{\raggedright $+0.009$\\$[-0.009,\,+0.025]$} & 128/60\\
Phi-4 / L23 & $x$ mentions & 4 & \parbox[t]{\linewidth}{\raggedright $+0.019$\\$[-0.005,\,+0.043]$} & 128/60\\
Phi-4 / L23 & $x$ mentions & 8 & \parbox[t]{\linewidth}{\raggedright $-0.017$\\$[-0.049,\,+0.015]$} & 128/60\\
Phi-4 / L27 & $H_{\rm out}$ & 0 & \parbox[t]{\linewidth}{\raggedright $-0.087$\\$[-0.120,\,-0.055]$} & 128/60\\
Phi-4 / L27 & $H_{\rm out}$ & 0.5 & \parbox[t]{\linewidth}{\raggedright $-0.027$\\$[-0.053,\,-0.003]$} & 128/60\\
Phi-4 / L27 & $H_{\rm out}$ & 2 & \parbox[t]{\linewidth}{\raggedright $+0.076$\\$[+0.056,\,+0.096]$} & 128/60\\
Phi-4 / L27 & $H_{\rm out}$ & 4 & \parbox[t]{\linewidth}{\raggedright $+0.179$\\$[+0.136,\,+0.229]$} & 128/60\\
Phi-4 / L27 & $H_{\rm out}$ & 8 & \parbox[t]{\linewidth}{\raggedright $+0.307$\\$[+0.244,\,+0.383]$} & 128/60\\
Phi-4 / L27 & $x$ mentions & 0 & \parbox[t]{\linewidth}{\raggedright $+0.100$\\$[+0.070,\,+0.136]$} & 128/60\\
Phi-4 / L27 & $x$ mentions & 0.5 & \parbox[t]{\linewidth}{\raggedright $+0.053$\\$[+0.033,\,+0.074]$} & 128/60\\
Phi-4 / L27 & $x$ mentions & 2 & \parbox[t]{\linewidth}{\raggedright $-0.059$\\$[-0.085,\,-0.033]$} & 128/60\\
Phi-4 / L27 & $x$ mentions & 4 & \parbox[t]{\linewidth}{\raggedright $-0.162$\\$[-0.231,\,-0.105]$} & 128/60\\
Phi-4 / L27 & $x$ mentions & 8 & \parbox[t]{\linewidth}{\raggedright $-0.317$\\$[-0.419,\,-0.227]$} & 128/60\\
Phi-4 / L31 & $H_{\rm out}$ & 0 & \parbox[t]{\linewidth}{\raggedright $-0.008$\\$[-0.038,\,+0.027]$} & 128/60\\
Phi-4 / L31 & $H_{\rm out}$ & 0.5 & \parbox[t]{\linewidth}{\raggedright $-0.002$\\$[-0.020,\,+0.015]$} & 128/60\\
Phi-4 / L31 & $H_{\rm out}$ & 2 & \parbox[t]{\linewidth}{\raggedright $+0.039$\\$[+0.013,\,+0.064]$} & 128/60\\
Phi-4 / L31 & $H_{\rm out}$ & 4 & \parbox[t]{\linewidth}{\raggedright $+0.063$\\$[+0.025,\,+0.104]$} & 128/60\\
Phi-4 / L31 & $H_{\rm out}$ & 8 & \parbox[t]{\linewidth}{\raggedright $+0.108$\\$[+0.048,\,+0.181]$} & 128/60\\
Phi-4 / L31 & $x$ mentions & 0 & \parbox[t]{\linewidth}{\raggedright $+0.070$\\$[+0.040,\,+0.114]$} & 128/60\\
Phi-4 / L31 & $x$ mentions & 0.5 & \parbox[t]{\linewidth}{\raggedright $+0.025$\\$[+0.005,\,+0.046]$} & 128/60\\
Phi-4 / L31 & $x$ mentions & 2 & \parbox[t]{\linewidth}{\raggedright $-0.013$\\$[-0.038,\,+0.009]$} & 128/60\\
Phi-4 / L31 & $x$ mentions & 4 & \parbox[t]{\linewidth}{\raggedright $-0.093$\\$[-0.150,\,-0.045]$} & 128/60\\
Phi-4 / L31 & $x$ mentions & 8 & \parbox[t]{\linewidth}{\raggedright $-0.180$\\$[-0.273,\,-0.094]$} & 128/60\\
Phi-4 / L35 & $H_{\rm out}$ & 0 & \parbox[t]{\linewidth}{\raggedright $-0.027$\\$[-0.047,\,-0.006]$} & 128/60\\
Phi-4 / L35 & $H_{\rm out}$ & 0.5 & \parbox[t]{\linewidth}{\raggedright $-0.011$\\$[-0.028,\,+0.004]$} & 128/60\\
Phi-4 / L35 & $H_{\rm out}$ & 2 & \parbox[t]{\linewidth}{\raggedright $+0.059$\\$[+0.036,\,+0.082]$} & 128/60\\
Phi-4 / L35 & $H_{\rm out}$ & 4 & \parbox[t]{\linewidth}{\raggedright $+0.115$\\$[+0.089,\,+0.142]$} & 128/60\\
Phi-4 / L35 & $H_{\rm out}$ & 8 & \parbox[t]{\linewidth}{\raggedright $+0.213$\\$[+0.169,\,+0.257]$} & 128/60\\
Phi-4 / L35 & $x$ mentions & 0 & \parbox[t]{\linewidth}{\raggedright $+0.069$\\$[+0.041,\,+0.097]$} & 128/60\\
Phi-4 / L35 & $x$ mentions & 0.5 & \parbox[t]{\linewidth}{\raggedright $+0.036$\\$[+0.019,\,+0.049]$} & 128/60\\
Phi-4 / L35 & $x$ mentions & 2 & \parbox[t]{\linewidth}{\raggedright $-0.043$\\$[-0.064,\,-0.022]$} & 128/60\\
Phi-4 / L35 & $x$ mentions & 4 & \parbox[t]{\linewidth}{\raggedright $-0.087$\\$[-0.125,\,-0.054]$} & 128/60\\
Phi-4 / L35 & $x$ mentions & 8 & \parbox[t]{\linewidth}{\raggedright $-0.181$\\$[-0.248,\,-0.121]$} & 128/60\\
\end{longtable}\endgroup

The dose slope is computed for each record by regressing $\Delta m$ on $\log_2\alpha$ over positive doses, including the baseline $(\alpha,\Delta m)=(1,0)$; record slopes are then averaged with document-clustered intervals. The masked $\alpha=0$ condition is excluded from the log-dose fit.

\begingroup\footnotesize
\setlength{\tabcolsep}{3pt}\renewcommand{\arraystretch}{1.08}
\begin{longtable}{>{\raggedright\arraybackslash}p{\dimexpr 0.19\linewidth-2\tabcolsep\relax}>{\raggedright\arraybackslash}p{\dimexpr 0.2\linewidth-2\tabcolsep\relax}>{\raggedright\arraybackslash}p{\dimexpr 0.13\linewidth-2\tabcolsep\relax}>{\raggedright\arraybackslash}p{\dimexpr 0.29\linewidth-2\tabcolsep\relax}>{\raggedright\arraybackslash}p{\dimexpr 0.19\linewidth-2\tabcolsep\relax}}
\caption{Test score slopes for all four models and all target/control arms, in nats per doubling of dose.}\label{tab:mech-score-slopes}\\
\toprule
Model / layer & Arm & Control & Slope & Records / docs\\ \midrule
\endfirsthead
\multicolumn{5}{l}{\footnotesize Table \thetable\ (continued)}\\
\toprule
Model / layer & Arm & Control & Slope & Records / docs\\ \midrule
\endhead
\midrule\multicolumn{5}{r}{\footnotesize Continued on next page}\\\endfoot
\bottomrule\endlastfoot
9B M0 / L27 & $H_{\rm out}$ & bystander & \parbox[t]{\linewidth}{\raggedright $+0.007$\\$[-0.068,\,+0.085]$} & 69/22\\
9B M0 / L27 & $H_{\rm out}$ & random & \parbox[t]{\linewidth}{\raggedright $+0.019$\\$[-0.008,\,+0.048]$} & 174/62\\
9B M0 / L27 & $H_{\rm out}$ & target & \parbox[t]{\linewidth}{\raggedright $+0.244$\\$[+0.160,\,+0.349]$} & 174/62\\
9B M0 / L27 & $x$ mentions & bystander & \parbox[t]{\linewidth}{\raggedright $+0.007$\\$[-0.073,\,+0.093]$} & 69/22\\
9B M0 / L27 & $x$ mentions & random & \parbox[t]{\linewidth}{\raggedright $+0.004$\\$[-0.007,\,+0.015]$} & 175/62\\
9B M0 / L27 & $x$ mentions & target & \parbox[t]{\linewidth}{\raggedright $-0.367$\\$[-0.505,\,-0.249]$} & 175/62\\
9B M1$'$ / L27 & $H_{\rm out}$ & bystander & \parbox[t]{\linewidth}{\raggedright $-0.023$\\$[-0.077,\,+0.037]$} & 69/22\\
9B M1$'$ / L27 & $H_{\rm out}$ & random & \parbox[t]{\linewidth}{\raggedright $-0.021$\\$[-0.040,\,-0.003]$} & 174/62\\
9B M1$'$ / L27 & $H_{\rm out}$ & target & \parbox[t]{\linewidth}{\raggedright $+0.451$\\$[+0.328,\,+0.570]$} & 174/62\\
9B M1$'$ / L27 & $x$ mentions & bystander & \parbox[t]{\linewidth}{\raggedright $-0.023$\\$[-0.079,\,+0.036]$} & 69/22\\
9B M1$'$ / L27 & $x$ mentions & random & \parbox[t]{\linewidth}{\raggedright $+0.000$\\$[-0.015,\,+0.017]$} & 175/62\\
9B M1$'$ / L27 & $x$ mentions & target & \parbox[t]{\linewidth}{\raggedright $-0.385$\\$[-0.490,\,-0.293]$} & 175/62\\
Gemma / L41 & $H_{\rm out}$ & bystander & \parbox[t]{\linewidth}{\raggedright $+0.035$\\$[-0.078,\,+0.122]$} & 69/22\\
Gemma / L41 & $H_{\rm out}$ & random & \parbox[t]{\linewidth}{\raggedright $+0.018$\\$[-0.008,\,+0.042]$} & 177/63\\
Gemma / L41 & $H_{\rm out}$ & target & \parbox[t]{\linewidth}{\raggedright $+0.274$\\$[+0.186,\,+0.370]$} & 177/63\\
Gemma / L41 & $x$ mentions & bystander & \parbox[t]{\linewidth}{\raggedright $+0.035$\\$[-0.078,\,+0.126]$} & 69/22\\
Gemma / L41 & $x$ mentions & random & \parbox[t]{\linewidth}{\raggedright $+0.001$\\$[-0.010,\,+0.013]$} & 178/63\\
Gemma / L41 & $x$ mentions & target & \parbox[t]{\linewidth}{\raggedright $-0.387$\\$[-0.480,\,-0.302]$} & 178/63\\
Phi-4 / L27 & $H_{\rm out}$ & bystander & \parbox[t]{\linewidth}{\raggedright $-0.015$\\$[-0.046,\,+0.013]$} & 69/22\\
Phi-4 / L27 & $H_{\rm out}$ & random & \parbox[t]{\linewidth}{\raggedright $-0.012$\\$[-0.019,\,-0.004]$} & 177/63\\
Phi-4 / L27 & $H_{\rm out}$ & target & \parbox[t]{\linewidth}{\raggedright $+0.071$\\$[+0.048,\,+0.100]$} & 177/63\\
Phi-4 / L27 & $x$ mentions & bystander & \parbox[t]{\linewidth}{\raggedright $-0.015$\\$[-0.046,\,+0.013]$} & 69/22\\
Phi-4 / L27 & $x$ mentions & random & \parbox[t]{\linewidth}{\raggedright $+0.001$\\$[-0.004,\,+0.008]$} & 178/63\\
Phi-4 / L27 & $x$ mentions & target & \parbox[t]{\linewidth}{\raggedright $-0.055$\\$[-0.068,\,-0.042]$} & 178/63\\
\end{longtable}\endgroup

\subsection{Free generation: participation, controls, and quality}
\label{app:mech-generation}

Generation uses greedy decoding with the intervention active across query positions at the selected layer, including prompt processing and decoding. It therefore tests control under a broader protocol than fixed-prefix scoring. For each condition, the baseline is the unmodified generation from the same run and chunk.

$P_x=P(x\in{\rm rel})$ is the fraction of target records whose output contains at least one relation with $x$ as an endpoint; $P_H$ is defined analogously. These are participation rates, not relation precision or recall. For a metric $Y$, the paired random-control-adjusted change is
\[
 \Delta_{\rm adj}Y=(Y_{\rm target,\alpha}-Y_{\rm target,1})
                  -(Y_{\rm random,\alpha}-Y_{\rm random,1}).
\]
Only records with both contrasts enter this paired estimate. Consequently, the adjusted estimate cannot in general be reconstructed by subtracting the full-panel averages in Table~\ref{tab:mech-gen-raw}. Rates and their deltas are proportions; changes in gold and non-gold relations are counts per target record.

The M1$'$ $x$-arm raw panel contains 100 records from 57 documents; the adjusted panel retains 94 records from the same 57 documents. At $\alpha=4$, the adjusted participation increase is 0.138 [0.055, 0.228], whereas the gold-relation count change is 0.064 [-0.047, 0.182]. Phi-4's 0.080 [0.019, 0.158] adjusted participation contrast coexists with an unchanged raw treated rate (0.56) and a random-control decline (0.56 to 0.48). Its entity F1 decreases at this dose. Gemma's adjusted participation contrast is negative and its interval reaches zero. These results support controllability in the tested fine-tuned extractor, but neither universal monotonic generation control nor a consistent extraction-quality gain.

\begingroup\footnotesize
\setlength{\tabcolsep}{3pt}\renewcommand{\arraystretch}{1.08}
\begin{longtable}{>{\raggedright\arraybackslash}p{\dimexpr 0.12\linewidth-2\tabcolsep\relax}>{\raggedright\arraybackslash}p{\dimexpr 0.15\linewidth-2\tabcolsep\relax}>{\raggedright\arraybackslash}p{\dimexpr 0.13\linewidth-2\tabcolsep\relax}>{\raggedright\arraybackslash}p{\dimexpr 0.07\linewidth-2\tabcolsep\relax}>{\raggedright\arraybackslash}p{\dimexpr 0.13\linewidth-2\tabcolsep\relax}>{\raggedright\arraybackslash}p{\dimexpr 0.2\linewidth-2\tabcolsep\relax}>{\raggedright\arraybackslash}p{\dimexpr 0.2\linewidth-2\tabcolsep\relax}}
\caption{Test generation: same-run baseline $\to$ intervention participation rates. All tested doses and controls are retained.}\label{tab:mech-gen-raw}\\
\toprule
Model & Arm & Control & $\alpha$ & Records (docs) & $P_x$ & $P_H$\\ \midrule
\endfirsthead
\multicolumn{7}{l}{\footnotesize Table \thetable\ (continued)}\\
\toprule
Model & Arm & Control & $\alpha$ & Records (docs) & $P_x$ & $P_H$\\ \midrule
\endhead
\midrule\multicolumn{7}{r}{\footnotesize Continued on next page}\\\endfoot
\bottomrule\endlastfoot
9B M0 & $H_{\rm out}$ & target & 0 & 100 (44) & 0.410$\to$0.440 & 0.930$\to$0.800\\
9B M0 & $H_{\rm out}$ & target & 0.5 & 100 (44) & 0.410$\to$0.420 & 0.930$\to$0.910\\
9B M0 & $H_{\rm out}$ & target & 2 & 100 (44) & 0.410$\to$0.420 & 0.930$\to$0.860\\
9B M0 & $H_{\rm out}$ & target & 4 & 100 (44) & 0.410$\to$0.430 & 0.930$\to$0.790\\
9B M0 & $H_{\rm out}$ & bystander & 0 & 25 (22) & 0.280$\to$0.360 & 0.920$\to$0.960\\
9B M0 & $H_{\rm out}$ & bystander & 0.5 & 25 (22) & 0.280$\to$0.280 & 0.920$\to$0.880\\
9B M0 & $H_{\rm out}$ & bystander & 2 & 25 (22) & 0.280$\to$0.280 & 0.920$\to$0.880\\
9B M0 & $H_{\rm out}$ & bystander & 4 & 25 (22) & 0.280$\to$0.320 & 0.920$\to$0.920\\
9B M0 & $H_{\rm out}$ & random & 0 & 100 (44) & 0.400$\to$0.410 & 0.940$\to$0.900\\
9B M0 & $H_{\rm out}$ & random & 0.5 & 100 (44) & 0.400$\to$0.420 & 0.940$\to$0.950\\
9B M0 & $H_{\rm out}$ & random & 2 & 100 (44) & 0.400$\to$0.400 & 0.940$\to$0.930\\
9B M0 & $H_{\rm out}$ & random & 4 & 100 (44) & 0.400$\to$0.380 & 0.940$\to$0.910\\
9B M0 & $x$ mentions & target & 0 & 100 (57) & 0.380$\to$0.340 & 0.910$\to$0.930\\
9B M0 & $x$ mentions & target & 0.5 & 100 (57) & 0.380$\to$0.360 & 0.910$\to$0.900\\
9B M0 & $x$ mentions & target & 2 & 100 (57) & 0.380$\to$0.410 & 0.910$\to$0.880\\
9B M0 & $x$ mentions & target & 4 & 100 (57) & 0.380$\to$0.430 & 0.910$\to$0.890\\
9B M0 & $x$ mentions & bystander & 0 & 25 (22) & 0.280$\to$0.320 & 0.920$\to$0.880\\
9B M0 & $x$ mentions & bystander & 0.5 & 25 (22) & 0.280$\to$0.280 & 0.920$\to$0.880\\
9B M0 & $x$ mentions & bystander & 2 & 25 (22) & 0.280$\to$0.320 & 0.920$\to$0.960\\
9B M0 & $x$ mentions & bystander & 4 & 25 (22) & 0.280$\to$0.280 & 0.920$\to$0.960\\
9B M0 & $x$ mentions & random & 0 & 100 (61) & 0.410$\to$0.390 & 0.930$\to$0.950\\
9B M0 & $x$ mentions & random & 0.5 & 100 (61) & 0.410$\to$0.410 & 0.930$\to$0.930\\
9B M0 & $x$ mentions & random & 2 & 100 (61) & 0.410$\to$0.400 & 0.930$\to$0.920\\
9B M0 & $x$ mentions & random & 4 & 100 (61) & 0.410$\to$0.430 & 0.930$\to$0.900\\
9B M1$'$ & $H_{\rm out}$ & target & 0 & 100 (44) & 0.360$\to$0.370 & 1.000$\to$0.870\\
9B M1$'$ & $H_{\rm out}$ & target & 0.5 & 100 (44) & 0.360$\to$0.390 & 1.000$\to$1.000\\
9B M1$'$ & $H_{\rm out}$ & target & 2 & 100 (44) & 0.360$\to$0.330 & 1.000$\to$1.000\\
9B M1$'$ & $H_{\rm out}$ & target & 4 & 100 (44) & 0.360$\to$0.260 & 1.000$\to$0.980\\
9B M1$'$ & $H_{\rm out}$ & bystander & 0 & 25 (22) & 0.400$\to$0.360 & 1.000$\to$0.960\\
9B M1$'$ & $H_{\rm out}$ & bystander & 0.5 & 25 (22) & 0.400$\to$0.400 & 1.000$\to$0.960\\
9B M1$'$ & $H_{\rm out}$ & bystander & 2 & 25 (22) & 0.400$\to$0.360 & 1.000$\to$0.960\\
9B M1$'$ & $H_{\rm out}$ & bystander & 4 & 25 (22) & 0.400$\to$0.320 & 1.000$\to$0.960\\
9B M1$'$ & $H_{\rm out}$ & random & 0 & 100 (44) & 0.360$\to$0.310 & 1.000$\to$0.980\\
9B M1$'$ & $H_{\rm out}$ & random & 0.5 & 100 (44) & 0.360$\to$0.350 & 1.000$\to$1.000\\
9B M1$'$ & $H_{\rm out}$ & random & 2 & 100 (44) & 0.360$\to$0.350 & 1.000$\to$0.970\\
9B M1$'$ & $H_{\rm out}$ & random & 4 & 100 (44) & 0.360$\to$0.380 & 1.000$\to$0.970\\
9B M1$'$ & $x$ mentions & target & 0 & 100 (57) & 0.500$\to$0.310 & 1.000$\to$0.990\\
9B M1$'$ & $x$ mentions & target & 0.5 & 100 (57) & 0.500$\to$0.440 & 1.000$\to$0.990\\
9B M1$'$ & $x$ mentions & target & 2 & 100 (57) & 0.500$\to$0.590 & 1.000$\to$0.990\\
9B M1$'$ & $x$ mentions & target & 4 & 100 (57) & 0.500$\to$0.660 & 1.000$\to$1.000\\
9B M1$'$ & $x$ mentions & bystander & 0 & 25 (22) & 0.400$\to$0.360 & 1.000$\to$0.960\\
9B M1$'$ & $x$ mentions & bystander & 0.5 & 25 (22) & 0.400$\to$0.400 & 1.000$\to$1.000\\
9B M1$'$ & $x$ mentions & bystander & 2 & 25 (22) & 0.400$\to$0.400 & 1.000$\to$1.000\\
9B M1$'$ & $x$ mentions & bystander & 4 & 25 (22) & 0.400$\to$0.320 & 1.000$\to$0.960\\
9B M1$'$ & $x$ mentions & random & 0 & 100 (61) & 0.510$\to$0.540 & 1.000$\to$0.990\\
9B M1$'$ & $x$ mentions & random & 0.5 & 100 (61) & 0.510$\to$0.520 & 1.000$\to$1.000\\
9B M1$'$ & $x$ mentions & random & 2 & 100 (61) & 0.510$\to$0.540 & 1.000$\to$1.000\\
9B M1$'$ & $x$ mentions & random & 4 & 100 (61) & 0.510$\to$0.540 & 1.000$\to$1.000\\
Phi-4 & $H_{\rm out}$ & target & 0 & 50 (23) & 0.640$\to$0.560 & 0.960$\to$0.920\\
Phi-4 & $H_{\rm out}$ & target & 0.5 & 50 (23) & 0.640$\to$0.580 & 0.960$\to$0.920\\
Phi-4 & $H_{\rm out}$ & target & 2 & 50 (23) & 0.640$\to$0.540 & 0.960$\to$0.960\\
Phi-4 & $H_{\rm out}$ & target & 4 & 50 (23) & 0.640$\to$0.480 & 0.960$\to$0.940\\
Phi-4 & $H_{\rm out}$ & bystander & 0 & 22 (19) & 0.318$\to$0.318 & 0.864$\to$0.864\\
Phi-4 & $H_{\rm out}$ & bystander & 0.5 & 22 (19) & 0.318$\to$0.364 & 0.864$\to$0.864\\
Phi-4 & $H_{\rm out}$ & bystander & 2 & 22 (19) & 0.318$\to$0.318 & 0.864$\to$0.909\\
Phi-4 & $H_{\rm out}$ & bystander & 4 & 22 (19) & 0.318$\to$0.227 & 0.864$\to$0.909\\
Phi-4 & $H_{\rm out}$ & random & 0 & 50 (23) & 0.640$\to$0.560 & 0.960$\to$0.960\\
Phi-4 & $H_{\rm out}$ & random & 0.5 & 50 (23) & 0.640$\to$0.560 & 0.960$\to$0.960\\
Phi-4 & $H_{\rm out}$ & random & 2 & 50 (23) & 0.640$\to$0.600 & 0.960$\to$0.940\\
Phi-4 & $H_{\rm out}$ & random & 4 & 50 (23) & 0.640$\to$0.580 & 0.960$\to$0.960\\
Phi-4 & $x$ mentions & target & 0 & 50 (29) & 0.560$\to$0.460 & 0.880$\to$0.880\\
Phi-4 & $x$ mentions & target & 0.5 & 50 (29) & 0.560$\to$0.500 & 0.880$\to$0.880\\
Phi-4 & $x$ mentions & target & 2 & 50 (29) & 0.560$\to$0.560 & 0.880$\to$0.880\\
Phi-4 & $x$ mentions & target & 4 & 50 (29) & 0.560$\to$0.560 & 0.880$\to$0.860\\
Phi-4 & $x$ mentions & bystander & 0 & 22 (19) & 0.318$\to$0.318 & 0.864$\to$0.864\\
Phi-4 & $x$ mentions & bystander & 0.5 & 22 (19) & 0.318$\to$0.318 & 0.864$\to$0.864\\
Phi-4 & $x$ mentions & bystander & 2 & 22 (19) & 0.318$\to$0.273 & 0.864$\to$0.909\\
Phi-4 & $x$ mentions & bystander & 4 & 22 (19) & 0.318$\to$0.227 & 0.864$\to$0.909\\
Phi-4 & $x$ mentions & random & 0 & 50 (29) & 0.560$\to$0.540 & 0.880$\to$0.880\\
Phi-4 & $x$ mentions & random & 0.5 & 50 (29) & 0.560$\to$0.540 & 0.880$\to$0.880\\
Phi-4 & $x$ mentions & random & 2 & 50 (29) & 0.560$\to$0.560 & 0.880$\to$0.880\\
Phi-4 & $x$ mentions & random & 4 & 50 (29) & 0.560$\to$0.480 & 0.880$\to$0.860\\
Gemma & $H_{\rm out}$ & target & 0 & 50 (23) & 0.460$\to$0.520 & 0.960$\to$0.980\\
Gemma & $H_{\rm out}$ & target & 0.5 & 50 (23) & 0.460$\to$0.500 & 0.960$\to$0.980\\
Gemma & $H_{\rm out}$ & target & 2 & 50 (23) & 0.460$\to$0.480 & 0.960$\to$1.000\\
Gemma & $H_{\rm out}$ & target & 4 & 50 (23) & 0.460$\to$0.460 & 0.960$\to$1.000\\
Gemma & $H_{\rm out}$ & bystander & 0 & 22 (19) & 0.364$\to$0.500 & 0.909$\to$0.955\\
Gemma & $H_{\rm out}$ & bystander & 0.5 & 22 (19) & 0.364$\to$0.455 & 0.909$\to$0.909\\
Gemma & $H_{\rm out}$ & bystander & 2 & 22 (19) & 0.364$\to$0.409 & 0.909$\to$0.955\\
Gemma & $H_{\rm out}$ & bystander & 4 & 22 (19) & 0.364$\to$0.409 & 0.909$\to$1.000\\
Gemma & $H_{\rm out}$ & random & 0 & 50 (23) & 0.460$\to$0.460 & 0.960$\to$0.980\\
Gemma & $H_{\rm out}$ & random & 0.5 & 50 (23) & 0.460$\to$0.460 & 0.960$\to$0.980\\
Gemma & $H_{\rm out}$ & random & 2 & 50 (23) & 0.460$\to$0.460 & 0.960$\to$0.980\\
Gemma & $H_{\rm out}$ & random & 4 & 50 (23) & 0.460$\to$0.440 & 0.960$\to$0.960\\
Gemma & $x$ mentions & target & 0 & 50 (29) & 0.460$\to$0.460 & 0.920$\to$0.940\\
Gemma & $x$ mentions & target & 0.5 & 50 (29) & 0.460$\to$0.460 & 0.920$\to$0.940\\
Gemma & $x$ mentions & target & 2 & 50 (29) & 0.460$\to$0.460 & 0.920$\to$0.960\\
Gemma & $x$ mentions & target & 4 & 50 (29) & 0.460$\to$0.420 & 0.920$\to$0.960\\
Gemma & $x$ mentions & bystander & 0 & 22 (19) & 0.364$\to$0.455 & 0.909$\to$0.955\\
Gemma & $x$ mentions & bystander & 0.5 & 22 (19) & 0.364$\to$0.455 & 0.909$\to$0.909\\
Gemma & $x$ mentions & bystander & 2 & 22 (19) & 0.364$\to$0.409 & 0.909$\to$0.955\\
Gemma & $x$ mentions & bystander & 4 & 22 (19) & 0.364$\to$0.409 & 0.909$\to$1.000\\
Gemma & $x$ mentions & random & 0 & 50 (31) & 0.460$\to$0.460 & 0.920$\to$0.940\\
Gemma & $x$ mentions & random & 0.5 & 50 (31) & 0.460$\to$0.460 & 0.920$\to$0.940\\
Gemma & $x$ mentions & random & 2 & 50 (31) & 0.460$\to$0.460 & 0.920$\to$0.940\\
Gemma & $x$ mentions & random & 4 & 50 (31) & 0.460$\to$0.460 & 0.920$\to$0.960\\
\end{longtable}\endgroup

\begingroup\footnotesize
\setlength{\tabcolsep}{3pt}\renewcommand{\arraystretch}{1.08}
\begin{longtable}{>{\raggedright\arraybackslash}p{\dimexpr 0.3\linewidth-2\tabcolsep\relax}>{\raggedright\arraybackslash}p{\dimexpr 0.35\linewidth-2\tabcolsep\relax}>{\raggedright\arraybackslash}p{\dimexpr 0.35\linewidth-2\tabcolsep\relax}}
\caption{Test generation: paired random-control-adjusted participation changes, with 95\% document-clustered intervals. Denominators are records (documents).}\label{tab:mech-gen-paired}\\
\toprule
Model / arm / dose / sample & Adjusted $\Delta P_x$ & Adjusted $\Delta P_H$\\ \midrule
\endfirsthead
\multicolumn{3}{l}{\footnotesize Table \thetable\ (continued)}\\
\toprule
Model / arm / dose / sample & Adjusted $\Delta P_x$ & Adjusted $\Delta P_H$\\ \midrule
\endhead
\midrule\multicolumn{3}{r}{\footnotesize Continued on next page}\\\endfoot
\bottomrule\endlastfoot
9B M0\newline $H_{\rm out}$, $\alpha=0$\newline 99 (44) & \parbox[t]{\linewidth}{\raggedright $+0.020$\\$[-0.074,\,+0.113]$} & \parbox[t]{\linewidth}{\raggedright $-0.091$\\$[-0.200,\,+0.011]$}\\
9B M0\newline $H_{\rm out}$, $\alpha=0.5$\newline 99 (44) & \parbox[t]{\linewidth}{\raggedright $-0.010$\\$[-0.094,\,+0.085]$} & \parbox[t]{\linewidth}{\raggedright $-0.030$\\$[-0.084,\,+0.000]$}\\
9B M0\newline $H_{\rm out}$, $\alpha=2$\newline 99 (44) & \parbox[t]{\linewidth}{\raggedright $+0.010$\\$[-0.063,\,+0.074]$} & \parbox[t]{\linewidth}{\raggedright $-0.061$\\$[-0.139,\,+0.000]$}\\
9B M0\newline $H_{\rm out}$, $\alpha=4$\newline 99 (44) & \parbox[t]{\linewidth}{\raggedright $+0.040$\\$[-0.100,\,+0.178]$} & \parbox[t]{\linewidth}{\raggedright $-0.111$\\$[-0.221,\,-0.028]$}\\
9B M0\newline $x$ mentions, $\alpha=0$\newline 94 (57) & \parbox[t]{\linewidth}{\raggedright $-0.021$\\$[-0.098,\,+0.052]$} & \parbox[t]{\linewidth}{\raggedright $-0.011$\\$[-0.051,\,+0.024]$}\\
9B M0\newline $x$ mentions, $\alpha=0.5$\newline 94 (57) & \parbox[t]{\linewidth}{\raggedright $-0.032$\\$[-0.110,\,+0.044]$} & \parbox[t]{\linewidth}{\raggedright $-0.021$\\$[-0.058,\,+0.000]$}\\
9B M0\newline $x$ mentions, $\alpha=2$\newline 94 (57) & \parbox[t]{\linewidth}{\raggedright $+0.053$\\$[-0.018,\,+0.131]$} & \parbox[t]{\linewidth}{\raggedright $-0.032$\\$[-0.072,\,+0.000]$}\\
9B M0\newline $x$ mentions, $\alpha=4$\newline 94 (57) & \parbox[t]{\linewidth}{\raggedright $+0.043$\\$[-0.023,\,+0.111]$} & \parbox[t]{\linewidth}{\raggedright $+0.011$\\$[-0.042,\,+0.066]$}\\
9B M1$'$\newline $H_{\rm out}$, $\alpha=0$\newline 99 (44) & \parbox[t]{\linewidth}{\raggedright $+0.061$\\$[-0.028,\,+0.161]$} & \parbox[t]{\linewidth}{\raggedright $-0.111$\\$[-0.198,\,-0.039]$}\\
9B M1$'$\newline $H_{\rm out}$, $\alpha=0.5$\newline 99 (44) & \parbox[t]{\linewidth}{\raggedright $+0.040$\\$[-0.011,\,+0.094]$} & \parbox[t]{\linewidth}{\raggedright $+0.000$\\$[+0.000,\,+0.000]$}\\
9B M1$'$\newline $H_{\rm out}$, $\alpha=2$\newline 99 (44) & \parbox[t]{\linewidth}{\raggedright $-0.020$\\$[-0.080,\,+0.036]$} & \parbox[t]{\linewidth}{\raggedright $+0.030$\\$[+0.000,\,+0.080]$}\\
9B M1$'$\newline $H_{\rm out}$, $\alpha=4$\newline 99 (44) & \parbox[t]{\linewidth}{\raggedright $-0.121$\\$[-0.210,\,-0.036]$} & \parbox[t]{\linewidth}{\raggedright $+0.000$\\$[-0.044,\,+0.053]$}\\
9B M1$'$\newline $x$ mentions, $\alpha=0$\newline 94 (57) & \parbox[t]{\linewidth}{\raggedright $-0.234$\\$[-0.316,\,-0.159]$} & \parbox[t]{\linewidth}{\raggedright $+0.000$\\$[-0.028,\,+0.030]$}\\
9B M1$'$\newline $x$ mentions, $\alpha=0.5$\newline 94 (57) & \parbox[t]{\linewidth}{\raggedright $-0.085$\\$[-0.153,\,-0.022]$} & \parbox[t]{\linewidth}{\raggedright $-0.011$\\$[-0.034,\,+0.000]$}\\
9B M1$'$\newline $x$ mentions, $\alpha=2$\newline 94 (57) & \parbox[t]{\linewidth}{\raggedright $+0.064$\\$[+0.021,\,+0.116]$} & \parbox[t]{\linewidth}{\raggedright $-0.011$\\$[-0.034,\,+0.000]$}\\
9B M1$'$\newline $x$ mentions, $\alpha=4$\newline 94 (57) & \parbox[t]{\linewidth}{\raggedright $+0.138$\\$[+0.055,\,+0.228]$} & \parbox[t]{\linewidth}{\raggedright $+0.000$\\$[+0.000,\,+0.000]$}\\
Phi-4\newline $H_{\rm out}$, $\alpha=0$\newline 50 (23) & \parbox[t]{\linewidth}{\raggedright $+0.000$\\$[-0.073,\,+0.077]$} & \parbox[t]{\linewidth}{\raggedright $-0.040$\\$[-0.120,\,+0.000]$}\\
Phi-4\newline $H_{\rm out}$, $\alpha=0.5$\newline 50 (23) & \parbox[t]{\linewidth}{\raggedright $+0.020$\\$[-0.052,\,+0.079]$} & \parbox[t]{\linewidth}{\raggedright $-0.040$\\$[-0.098,\,+0.000]$}\\
Phi-4\newline $H_{\rm out}$, $\alpha=2$\newline 50 (23) & \parbox[t]{\linewidth}{\raggedright $-0.060$\\$[-0.235,\,+0.059]$} & \parbox[t]{\linewidth}{\raggedright $+0.020$\\$[+0.000,\,+0.061]$}\\
Phi-4\newline $H_{\rm out}$, $\alpha=4$\newline 50 (23) & \parbox[t]{\linewidth}{\raggedright $-0.100$\\$[-0.290,\,+0.070]$} & \parbox[t]{\linewidth}{\raggedright $-0.020$\\$[-0.068,\,+0.000]$}\\
Phi-4\newline $x$ mentions, $\alpha=0$\newline 50 (29) & \parbox[t]{\linewidth}{\raggedright $-0.080$\\$[-0.182,\,+0.000]$} & \parbox[t]{\linewidth}{\raggedright $+0.000$\\$[+0.000,\,+0.000]$}\\
Phi-4\newline $x$ mentions, $\alpha=0.5$\newline 50 (29) & \parbox[t]{\linewidth}{\raggedright $-0.040$\\$[-0.098,\,+0.000]$} & \parbox[t]{\linewidth}{\raggedright $+0.000$\\$[+0.000,\,+0.000]$}\\
Phi-4\newline $x$ mentions, $\alpha=2$\newline 50 (29) & \parbox[t]{\linewidth}{\raggedright $+0.000$\\$[-0.059,\,+0.055]$} & \parbox[t]{\linewidth}{\raggedright $+0.000$\\$[+0.000,\,+0.000]$}\\
Phi-4\newline $x$ mentions, $\alpha=4$\newline 50 (29) & \parbox[t]{\linewidth}{\raggedright $+0.080$\\$[+0.019,\,+0.158]$} & \parbox[t]{\linewidth}{\raggedright $+0.000$\\$[+0.000,\,+0.000]$}\\
Gemma\newline $H_{\rm out}$, $\alpha=0$\newline 50 (23) & \parbox[t]{\linewidth}{\raggedright $+0.060$\\$[-0.109,\,+0.213]$} & \parbox[t]{\linewidth}{\raggedright $+0.000$\\$[+0.000,\,+0.000]$}\\
Gemma\newline $H_{\rm out}$, $\alpha=0.5$\newline 50 (23) & \parbox[t]{\linewidth}{\raggedright $+0.040$\\$[+0.000,\,+0.121]$} & \parbox[t]{\linewidth}{\raggedright $+0.000$\\$[+0.000,\,+0.000]$}\\
Gemma\newline $H_{\rm out}$, $\alpha=2$\newline 50 (23) & \parbox[t]{\linewidth}{\raggedright $+0.020$\\$[-0.043,\,+0.098]$} & \parbox[t]{\linewidth}{\raggedright $+0.020$\\$[+0.000,\,+0.073]$}\\
Gemma\newline $H_{\rm out}$, $\alpha=4$\newline 50 (23) & \parbox[t]{\linewidth}{\raggedright $+0.020$\\$[-0.114,\,+0.135]$} & \parbox[t]{\linewidth}{\raggedright $+0.040$\\$[+0.000,\,+0.110]$}\\
Gemma\newline $x$ mentions, $\alpha=0$\newline 48 (29) & \parbox[t]{\linewidth}{\raggedright $+0.000$\\$[-0.059,\,+0.068]$} & \parbox[t]{\linewidth}{\raggedright $+0.000$\\$[+0.000,\,+0.000]$}\\
Gemma\newline $x$ mentions, $\alpha=0.5$\newline 48 (29) & \parbox[t]{\linewidth}{\raggedright $+0.000$\\$[+0.000,\,+0.000]$} & \parbox[t]{\linewidth}{\raggedright $+0.000$\\$[+0.000,\,+0.000]$}\\
Gemma\newline $x$ mentions, $\alpha=2$\newline 48 (29) & \parbox[t]{\linewidth}{\raggedright $+0.000$\\$[-0.053,\,+0.059]$} & \parbox[t]{\linewidth}{\raggedright $+0.021$\\$[+0.000,\,+0.074]$}\\
Gemma\newline $x$ mentions, $\alpha=4$\newline 48 (29) & \parbox[t]{\linewidth}{\raggedright $-0.042$\\$[-0.132,\,+0.000]$} & \parbox[t]{\linewidth}{\raggedright $+0.000$\\$[-0.050,\,+0.063]$}\\
\end{longtable}\endgroup

\begingroup\footnotesize
\setlength{\tabcolsep}{3pt}\renewcommand{\arraystretch}{1.08}
\begin{longtable}{>{\raggedright\arraybackslash}p{\dimexpr 0.25\linewidth-2\tabcolsep\relax}>{\raggedright\arraybackslash}p{\dimexpr 0.25\linewidth-2\tabcolsep\relax}>{\raggedright\arraybackslash}p{\dimexpr 0.25\linewidth-2\tabcolsep\relax}>{\raggedright\arraybackslash}p{\dimexpr 0.25\linewidth-2\tabcolsep\relax}}
\caption{Test generation: paired adjusted changes in gold relations involving each entity and entity F1.}\label{tab:mech-gen-quality}\\
\toprule
Model / arm / dose / sample & $\Delta x$ gold count & $\Delta H$ gold count & $\Delta$ entity F1\\ \midrule
\endfirsthead
\multicolumn{4}{l}{\footnotesize Table \thetable\ (continued)}\\
\toprule
Model / arm / dose / sample & $\Delta x$ gold count & $\Delta H$ gold count & $\Delta$ entity F1\\ \midrule
\endhead
\midrule\multicolumn{4}{r}{\footnotesize Continued on next page}\\\endfoot
\bottomrule\endlastfoot
9B M0\newline $H_{\rm out}$, $\alpha=0$\newline 99 (44) & \parbox[t]{\linewidth}{\raggedright $-0.010$\\$[-0.101,\,+0.073]$} & \parbox[t]{\linewidth}{\raggedright $+0.000$\\$[-0.229,\,+0.256]$} & \parbox[t]{\linewidth}{\raggedright $-0.011$\\$[-0.061,\,+0.032]$}\\
9B M0\newline $H_{\rm out}$, $\alpha=0.5$\newline 99 (44) & \parbox[t]{\linewidth}{\raggedright $+0.020$\\$[-0.050,\,+0.093]$} & \parbox[t]{\linewidth}{\raggedright $-0.172$\\$[-0.553,\,+0.069]$} & \parbox[t]{\linewidth}{\raggedright $+0.018$\\$[-0.009,\,+0.048]$}\\
9B M0\newline $H_{\rm out}$, $\alpha=2$\newline 99 (44) & \parbox[t]{\linewidth}{\raggedright $-0.010$\\$[-0.061,\,+0.022]$} & \parbox[t]{\linewidth}{\raggedright $+0.051$\\$[-0.165,\,+0.271]$} & \parbox[t]{\linewidth}{\raggedright $-0.016$\\$[-0.044,\,+0.006]$}\\
9B M0\newline $H_{\rm out}$, $\alpha=4$\newline 99 (44) & \parbox[t]{\linewidth}{\raggedright $-0.020$\\$[-0.099,\,+0.069]$} & \parbox[t]{\linewidth}{\raggedright $-0.192$\\$[-0.441,\,+0.038]$} & \parbox[t]{\linewidth}{\raggedright $-0.047$\\$[-0.098,\,-0.004]$}\\
9B M0\newline $x$ mentions, $\alpha=0$\newline 94 (57) & \parbox[t]{\linewidth}{\raggedright $-0.011$\\$[-0.064,\,+0.033]$} & \parbox[t]{\linewidth}{\raggedright $+0.000$\\$[-0.138,\,+0.159]$} & \parbox[t]{\linewidth}{\raggedright $-0.008$\\$[-0.024,\,+0.012]$}\\
9B M0\newline $x$ mentions, $\alpha=0.5$\newline 94 (57) & \parbox[t]{\linewidth}{\raggedright $-0.021$\\$[-0.063,\,+0.021]$} & \parbox[t]{\linewidth}{\raggedright $-0.287$\\$[-0.852,\,+0.036]$} & \parbox[t]{\linewidth}{\raggedright $+0.007$\\$[-0.009,\,+0.023]$}\\
9B M0\newline $x$ mentions, $\alpha=2$\newline 94 (57) & \parbox[t]{\linewidth}{\raggedright $-0.021$\\$[-0.066,\,+0.020]$} & \parbox[t]{\linewidth}{\raggedright $-0.138$\\$[-0.319,\,+0.029]$} & \parbox[t]{\linewidth}{\raggedright $-0.019$\\$[-0.038,\,-0.002]$}\\
9B M0\newline $x$ mentions, $\alpha=4$\newline 94 (57) & \parbox[t]{\linewidth}{\raggedright $+0.011$\\$[-0.035,\,+0.073]$} & \parbox[t]{\linewidth}{\raggedright $-0.223$\\$[-0.426,\,-0.049]$} & \parbox[t]{\linewidth}{\raggedright $-0.009$\\$[-0.031,\,+0.013]$}\\
9B M1$'$\newline $H_{\rm out}$, $\alpha=0$\newline 99 (44) & \parbox[t]{\linewidth}{\raggedright $+0.020$\\$[-0.053,\,+0.094]$} & \parbox[t]{\linewidth}{\raggedright $-0.010$\\$[-0.274,\,+0.236]$} & \parbox[t]{\linewidth}{\raggedright $+0.028$\\$[-0.003,\,+0.065]$}\\
9B M1$'$\newline $H_{\rm out}$, $\alpha=0.5$\newline 99 (44) & \parbox[t]{\linewidth}{\raggedright $+0.051$\\$[-0.009,\,+0.124]$} & \parbox[t]{\linewidth}{\raggedright $+0.232$\\$[-0.088,\,+0.633]$} & \parbox[t]{\linewidth}{\raggedright $+0.015$\\$[+0.000,\,+0.034]$}\\
9B M1$'$\newline $H_{\rm out}$, $\alpha=2$\newline 99 (44) & \parbox[t]{\linewidth}{\raggedright $+0.000$\\$[-0.058,\,+0.056]$} & \parbox[t]{\linewidth}{\raggedright $+0.495$\\$[-0.033,\,+1.320]$} & \parbox[t]{\linewidth}{\raggedright $+0.012$\\$[-0.019,\,+0.048]$}\\
9B M1$'$\newline $H_{\rm out}$, $\alpha=4$\newline 99 (44) & \parbox[t]{\linewidth}{\raggedright $-0.081$\\$[-0.167,\,-0.011]$} & \parbox[t]{\linewidth}{\raggedright $+0.141$\\$[-0.221,\,+0.670]$} & \parbox[t]{\linewidth}{\raggedright $-0.020$\\$[-0.044,\,+0.002]$}\\
9B M1$'$\newline $x$ mentions, $\alpha=0$\newline 94 (57) & \parbox[t]{\linewidth}{\raggedright $-0.043$\\$[-0.136,\,+0.051]$} & \parbox[t]{\linewidth}{\raggedright $-0.032$\\$[-0.290,\,+0.195]$} & \parbox[t]{\linewidth}{\raggedright $-0.015$\\$[-0.033,\,+0.003]$}\\
9B M1$'$\newline $x$ mentions, $\alpha=0.5$\newline 94 (57) & \parbox[t]{\linewidth}{\raggedright $-0.021$\\$[-0.112,\,+0.060]$} & \parbox[t]{\linewidth}{\raggedright $+0.170$\\$[+0.034,\,+0.326]$} & \parbox[t]{\linewidth}{\raggedright $-0.004$\\$[-0.016,\,+0.007]$}\\
9B M1$'$\newline $x$ mentions, $\alpha=2$\newline 94 (57) & \parbox[t]{\linewidth}{\raggedright $+0.032$\\$[-0.022,\,+0.090]$} & \parbox[t]{\linewidth}{\raggedright $+0.085$\\$[-0.097,\,+0.250]$} & \parbox[t]{\linewidth}{\raggedright $+0.011$\\$[-0.000,\,+0.023]$}\\
9B M1$'$\newline $x$ mentions, $\alpha=4$\newline 94 (57) & \parbox[t]{\linewidth}{\raggedright $+0.064$\\$[-0.047,\,+0.182]$} & \parbox[t]{\linewidth}{\raggedright $+0.043$\\$[-0.295,\,+0.366]$} & \parbox[t]{\linewidth}{\raggedright $+0.006$\\$[-0.010,\,+0.025]$}\\
Phi-4\newline $H_{\rm out}$, $\alpha=0$\newline 50 (23) & \parbox[t]{\linewidth}{\raggedright $-0.080$\\$[-0.176,\,+0.000]$} & \parbox[t]{\linewidth}{\raggedright $-0.100$\\$[-0.547,\,+0.311]$} & \parbox[t]{\linewidth}{\raggedright $+0.014$\\$[-0.001,\,+0.031]$}\\
Phi-4\newline $H_{\rm out}$, $\alpha=0.5$\newline 50 (23) & \parbox[t]{\linewidth}{\raggedright $+0.100$\\$[+0.000,\,+0.236]$} & \parbox[t]{\linewidth}{\raggedright $+0.040$\\$[-0.104,\,+0.218]$} & \parbox[t]{\linewidth}{\raggedright $+0.005$\\$[-0.002,\,+0.012]$}\\
Phi-4\newline $H_{\rm out}$, $\alpha=2$\newline 50 (23) & \parbox[t]{\linewidth}{\raggedright $-0.080$\\$[-0.170,\,+0.000]$} & \parbox[t]{\linewidth}{\raggedright $+0.100$\\$[-0.041,\,+0.255]$} & \parbox[t]{\linewidth}{\raggedright $+0.002$\\$[-0.006,\,+0.013]$}\\
Phi-4\newline $H_{\rm out}$, $\alpha=4$\newline 50 (23) & \parbox[t]{\linewidth}{\raggedright $-0.040$\\$[-0.186,\,+0.112]$} & \parbox[t]{\linewidth}{\raggedright $+0.140$\\$[-0.043,\,+0.319]$} & \parbox[t]{\linewidth}{\raggedright $-0.014$\\$[-0.037,\,+0.010]$}\\
Phi-4\newline $x$ mentions, $\alpha=0$\newline 50 (29) & \parbox[t]{\linewidth}{\raggedright $-0.080$\\$[-0.155,\,-0.019]$} & \parbox[t]{\linewidth}{\raggedright $-0.020$\\$[-0.125,\,+0.077]$} & \parbox[t]{\linewidth}{\raggedright $-0.006$\\$[-0.019,\,+0.005]$}\\
Phi-4\newline $x$ mentions, $\alpha=0.5$\newline 50 (29) & \parbox[t]{\linewidth}{\raggedright $-0.020$\\$[-0.080,\,+0.046]$} & \parbox[t]{\linewidth}{\raggedright $+0.000$\\$[-0.115,\,+0.163]$} & \parbox[t]{\linewidth}{\raggedright $-0.007$\\$[-0.030,\,+0.008]$}\\
Phi-4\newline $x$ mentions, $\alpha=2$\newline 50 (29) & \parbox[t]{\linewidth}{\raggedright $+0.000$\\$[-0.059,\,+0.055]$} & \parbox[t]{\linewidth}{\raggedright $-0.080$\\$[-0.218,\,+0.063]$} & \parbox[t]{\linewidth}{\raggedright $-0.003$\\$[-0.007,\,+0.003]$}\\
Phi-4\newline $x$ mentions, $\alpha=4$\newline 50 (29) & \parbox[t]{\linewidth}{\raggedright $+0.000$\\$[-0.049,\,+0.055]$} & \parbox[t]{\linewidth}{\raggedright $-0.160$\\$[-0.354,\,-0.020]$} & \parbox[t]{\linewidth}{\raggedright $-0.021$\\$[-0.045,\,-0.005]$}\\
Gemma\newline $H_{\rm out}$, $\alpha=0$\newline 50 (23) & \parbox[t]{\linewidth}{\raggedright $+0.000$\\$[-0.095,\,+0.096]$} & \parbox[t]{\linewidth}{\raggedright $+0.180$\\$[-0.224,\,+0.609]$} & \parbox[t]{\linewidth}{\raggedright $+0.037$\\$[+0.007,\,+0.078]$}\\
Gemma\newline $H_{\rm out}$, $\alpha=0.5$\newline 50 (23) & \parbox[t]{\linewidth}{\raggedright $+0.020$\\$[+0.000,\,+0.067]$} & \parbox[t]{\linewidth}{\raggedright $-0.040$\\$[-0.275,\,+0.211]$} & \parbox[t]{\linewidth}{\raggedright $+0.004$\\$[-0.003,\,+0.013]$}\\
Gemma\newline $H_{\rm out}$, $\alpha=2$\newline 50 (23) & \parbox[t]{\linewidth}{\raggedright $-0.020$\\$[-0.064,\,+0.000]$} & \parbox[t]{\linewidth}{\raggedright $+0.140$\\$[+0.022,\,+0.315]$} & \parbox[t]{\linewidth}{\raggedright $+0.007$\\$[-0.004,\,+0.025]$}\\
Gemma\newline $H_{\rm out}$, $\alpha=4$\newline 50 (23) & \parbox[t]{\linewidth}{\raggedright $-0.020$\\$[-0.169,\,+0.139]$} & \parbox[t]{\linewidth}{\raggedright $+0.140$\\$[-0.170,\,+0.479]$} & \parbox[t]{\linewidth}{\raggedright $+0.027$\\$[-0.003,\,+0.083]$}\\
Gemma\newline $x$ mentions, $\alpha=0$\newline 48 (29) & \parbox[t]{\linewidth}{\raggedright $+0.000$\\$[-0.089,\,+0.078]$} & \parbox[t]{\linewidth}{\raggedright $-0.146$\\$[-0.375,\,+0.086]$} & \parbox[t]{\linewidth}{\raggedright $-0.003$\\$[-0.011,\,+0.006]$}\\
Gemma\newline $x$ mentions, $\alpha=0.5$\newline 48 (29) & \parbox[t]{\linewidth}{\raggedright $-0.021$\\$[-0.070,\,+0.000]$} & \parbox[t]{\linewidth}{\raggedright $+0.062$\\$[+0.000,\,+0.174]$} & \parbox[t]{\linewidth}{\raggedright $+0.001$\\$[-0.002,\,+0.003]$}\\
Gemma\newline $x$ mentions, $\alpha=2$\newline 48 (29) & \parbox[t]{\linewidth}{\raggedright $+0.021$\\$[-0.071,\,+0.114]$} & \parbox[t]{\linewidth}{\raggedright $+0.208$\\$[+0.040,\,+0.394]$} & \parbox[t]{\linewidth}{\raggedright $+0.004$\\$[-0.000,\,+0.011]$}\\
Gemma\newline $x$ mentions, $\alpha=4$\newline 48 (29) & \parbox[t]{\linewidth}{\raggedright $+0.021$\\$[-0.065,\,+0.117]$} & \parbox[t]{\linewidth}{\raggedright $+0.000$\\$[-0.062,\,+0.062]$} & \parbox[t]{\linewidth}{\raggedright $+0.001$\\$[-0.008,\,+0.013]$}\\
\end{longtable}\endgroup

\begingroup\footnotesize
\setlength{\tabcolsep}{3pt}\renewcommand{\arraystretch}{1.08}
\begin{longtable}{>{\raggedright\arraybackslash}p{\dimexpr 0.25\linewidth-2\tabcolsep\relax}>{\raggedright\arraybackslash}p{\dimexpr 0.25\linewidth-2\tabcolsep\relax}>{\raggedright\arraybackslash}p{\dimexpr 0.25\linewidth-2\tabcolsep\relax}>{\raggedright\arraybackslash}p{\dimexpr 0.25\linewidth-2\tabcolsep\relax}}
\caption{Test generation: paired adjusted non-gold relation counts and parseability after closing incomplete JSON.}\label{tab:mech-gen-sidefx}\\
\toprule
Model / arm / dose / sample & $\Delta x$ non-gold & $\Delta H$ non-gold & $\Delta$ parse-ok\\ \midrule
\endfirsthead
\multicolumn{4}{l}{\footnotesize Table \thetable\ (continued)}\\
\toprule
Model / arm / dose / sample & $\Delta x$ non-gold & $\Delta H$ non-gold & $\Delta$ parse-ok\\ \midrule
\endhead
\midrule\multicolumn{4}{r}{\footnotesize Continued on next page}\\\endfoot
\bottomrule\endlastfoot
9B M0\newline $H_{\rm out}$, $\alpha=0$\newline 99 (44) & \parbox[t]{\linewidth}{\raggedright $-0.051$\\$[-0.208,\,+0.101]$} & \parbox[t]{\linewidth}{\raggedright $-0.960$\\$[-2.833,\,+0.165]$} & \parbox[t]{\linewidth}{\raggedright $+0.000$\\$[+0.000,\,+0.000]$}\\
9B M0\newline $H_{\rm out}$, $\alpha=0.5$\newline 99 (44) & \parbox[t]{\linewidth}{\raggedright $-0.242$\\$[-0.667,\,+0.010]$} & \parbox[t]{\linewidth}{\raggedright $+4.030$\\$[-0.124,\,+10.063]$} & \parbox[t]{\linewidth}{\raggedright $+0.000$\\$[+0.000,\,+0.000]$}\\
9B M0\newline $H_{\rm out}$, $\alpha=2$\newline 99 (44) & \parbox[t]{\linewidth}{\raggedright $+0.495$\\$[-0.134,\,+1.671]$} & \parbox[t]{\linewidth}{\raggedright $+1.111$\\$[-0.176,\,+3.281]$} & \parbox[t]{\linewidth}{\raggedright $+0.000$\\$[+0.000,\,+0.000]$}\\
9B M0\newline $H_{\rm out}$, $\alpha=4$\newline 99 (44) & \parbox[t]{\linewidth}{\raggedright $+0.131$\\$[-0.580,\,+1.020]$} & \parbox[t]{\linewidth}{\raggedright $+1.273$\\$[-1.253,\,+5.288]$} & \parbox[t]{\linewidth}{\raggedright $+0.000$\\$[+0.000,\,+0.000]$}\\
9B M0\newline $x$ mentions, $\alpha=0$\newline 94 (57) & \parbox[t]{\linewidth}{\raggedright $+0.032$\\$[-0.077,\,+0.143]$} & \parbox[t]{\linewidth}{\raggedright $-0.511$\\$[-3.163,\,+1.361]$} & \parbox[t]{\linewidth}{\raggedright $+0.000$\\$[+0.000,\,+0.000]$}\\
9B M0\newline $x$ mentions, $\alpha=0.5$\newline 94 (57) & \parbox[t]{\linewidth}{\raggedright $-0.223$\\$[-0.677,\,+0.073]$} & \parbox[t]{\linewidth}{\raggedright $-0.660$\\$[-1.867,\,+0.280]$} & \parbox[t]{\linewidth}{\raggedright $+0.000$\\$[+0.000,\,+0.000]$}\\
9B M0\newline $x$ mentions, $\alpha=2$\newline 94 (57) & \parbox[t]{\linewidth}{\raggedright $+1.883$\\$[+0.059,\,+4.414]$} & \parbox[t]{\linewidth}{\raggedright $+1.362$\\$[-0.169,\,+3.467]$} & \parbox[t]{\linewidth}{\raggedright $+0.000$\\$[+0.000,\,+0.000]$}\\
9B M0\newline $x$ mentions, $\alpha=4$\newline 94 (57) & \parbox[t]{\linewidth}{\raggedright $+0.489$\\$[-1.262,\,+3.129]$} & \parbox[t]{\linewidth}{\raggedright $+1.255$\\$[-0.348,\,+3.677]$} & \parbox[t]{\linewidth}{\raggedright $+0.011$\\$[+0.000,\,+0.034]$}\\
9B M1$'$\newline $H_{\rm out}$, $\alpha=0$\newline 99 (44) & \parbox[t]{\linewidth}{\raggedright $+0.192$\\$[+0.021,\,+0.387]$} & \parbox[t]{\linewidth}{\raggedright $-0.071$\\$[-0.421,\,+0.278]$} & \parbox[t]{\linewidth}{\raggedright $+0.000$\\$[-0.025,\,+0.030]$}\\
9B M1$'$\newline $H_{\rm out}$, $\alpha=0.5$\newline 99 (44) & \parbox[t]{\linewidth}{\raggedright $+0.030$\\$[-0.102,\,+0.196]$} & \parbox[t]{\linewidth}{\raggedright $+0.030$\\$[-0.402,\,+0.490]$} & \parbox[t]{\linewidth}{\raggedright $+0.000$\\$[+0.000,\,+0.000]$}\\
9B M1$'$\newline $H_{\rm out}$, $\alpha=2$\newline 99 (44) & \parbox[t]{\linewidth}{\raggedright $-0.131$\\$[-0.402,\,+0.032]$} & \parbox[t]{\linewidth}{\raggedright $+0.293$\\$[-0.333,\,+0.957]$} & \parbox[t]{\linewidth}{\raggedright $+0.000$\\$[+0.000,\,+0.000]$}\\
9B M1$'$\newline $H_{\rm out}$, $\alpha=4$\newline 99 (44) & \parbox[t]{\linewidth}{\raggedright $-0.182$\\$[-0.371,\,-0.050]$} & \parbox[t]{\linewidth}{\raggedright $-0.010$\\$[-0.600,\,+0.513]$} & \parbox[t]{\linewidth}{\raggedright $+0.000$\\$[+0.000,\,+0.000]$}\\
9B M1$'$\newline $x$ mentions, $\alpha=0$\newline 94 (57) & \parbox[t]{\linewidth}{\raggedright $-0.234$\\$[-0.443,\,-0.031]$} & \parbox[t]{\linewidth}{\raggedright $-0.298$\\$[-0.981,\,+0.236]$} & \parbox[t]{\linewidth}{\raggedright $-0.011$\\$[-0.032,\,+0.000]$}\\
9B M1$'$\newline $x$ mentions, $\alpha=0.5$\newline 94 (57) & \parbox[t]{\linewidth}{\raggedright $-0.074$\\$[-0.266,\,+0.082]$} & \parbox[t]{\linewidth}{\raggedright $-0.426$\\$[-0.955,\,-0.033]$} & \parbox[t]{\linewidth}{\raggedright $+0.000$\\$[+0.000,\,+0.000]$}\\
9B M1$'$\newline $x$ mentions, $\alpha=2$\newline 94 (57) & \parbox[t]{\linewidth}{\raggedright $+0.181$\\$[-0.245,\,+0.489]$} & \parbox[t]{\linewidth}{\raggedright $+0.245$\\$[-0.139,\,+0.613]$} & \parbox[t]{\linewidth}{\raggedright $+0.000$\\$[+0.000,\,+0.000]$}\\
9B M1$'$\newline $x$ mentions, $\alpha=4$\newline 94 (57) & \parbox[t]{\linewidth}{\raggedright $+0.213$\\$[-0.245,\,+0.671]$} & \parbox[t]{\linewidth}{\raggedright $+0.053$\\$[-0.579,\,+0.800]$} & \parbox[t]{\linewidth}{\raggedright $+0.000$\\$[+0.000,\,+0.000]$}\\
Phi-4\newline $H_{\rm out}$, $\alpha=0$\newline 50 (23) & \parbox[t]{\linewidth}{\raggedright $+0.080$\\$[-0.036,\,+0.211]$} & \parbox[t]{\linewidth}{\raggedright $+0.080$\\$[-0.175,\,+0.364]$} & \parbox[t]{\linewidth}{\raggedright $+0.000$\\$[+0.000,\,+0.000]$}\\
Phi-4\newline $H_{\rm out}$, $\alpha=0.5$\newline 50 (23) & \parbox[t]{\linewidth}{\raggedright $+0.040$\\$[-0.047,\,+0.141]$} & \parbox[t]{\linewidth}{\raggedright $+0.160$\\$[-0.041,\,+0.416]$} & \parbox[t]{\linewidth}{\raggedright $+0.000$\\$[+0.000,\,+0.000]$}\\
Phi-4\newline $H_{\rm out}$, $\alpha=2$\newline 50 (23) & \parbox[t]{\linewidth}{\raggedright $-0.100$\\$[-0.475,\,+0.204]$} & \parbox[t]{\linewidth}{\raggedright $+0.260$\\$[-0.137,\,+0.723]$} & \parbox[t]{\linewidth}{\raggedright $+0.000$\\$[+0.000,\,+0.000]$}\\
Phi-4\newline $H_{\rm out}$, $\alpha=4$\newline 50 (23) & \parbox[t]{\linewidth}{\raggedright $-0.060$\\$[-0.431,\,+0.261]$} & \parbox[t]{\linewidth}{\raggedright $+0.160$\\$[-0.204,\,+0.563]$} & \parbox[t]{\linewidth}{\raggedright $+0.000$\\$[+0.000,\,+0.000]$}\\
Phi-4\newline $x$ mentions, $\alpha=0$\newline 50 (29) & \parbox[t]{\linewidth}{\raggedright $-0.020$\\$[-0.125,\,+0.055]$} & \parbox[t]{\linewidth}{\raggedright $+0.040$\\$[-0.061,\,+0.163]$} & \parbox[t]{\linewidth}{\raggedright $+0.000$\\$[+0.000,\,+0.000]$}\\
Phi-4\newline $x$ mentions, $\alpha=0.5$\newline 50 (29) & \parbox[t]{\linewidth}{\raggedright $-0.040$\\$[-0.130,\,+0.000]$} & \parbox[t]{\linewidth}{\raggedright $-0.040$\\$[-0.153,\,+0.101]$} & \parbox[t]{\linewidth}{\raggedright $+0.000$\\$[+0.000,\,+0.000]$}\\
Phi-4\newline $x$ mentions, $\alpha=2$\newline 50 (29) & \parbox[t]{\linewidth}{\raggedright $-0.040$\\$[-0.099,\,+0.000]$} & \parbox[t]{\linewidth}{\raggedright $-0.060$\\$[-0.180,\,+0.083]$} & \parbox[t]{\linewidth}{\raggedright $+0.000$\\$[+0.000,\,+0.000]$}\\
Phi-4\newline $x$ mentions, $\alpha=4$\newline 50 (29) & \parbox[t]{\linewidth}{\raggedright $+0.060$\\$[+0.000,\,+0.135]$} & \parbox[t]{\linewidth}{\raggedright $-0.020$\\$[-0.146,\,+0.093]$} & \parbox[t]{\linewidth}{\raggedright $+0.000$\\$[+0.000,\,+0.000]$}\\
Gemma\newline $H_{\rm out}$, $\alpha=0$\newline 50 (23) & \parbox[t]{\linewidth}{\raggedright $+0.060$\\$[-0.086,\,+0.200]$} & \parbox[t]{\linewidth}{\raggedright $-0.120$\\$[-0.660,\,+0.354]$} & \parbox[t]{\linewidth}{\raggedright $+0.000$\\$[+0.000,\,+0.000]$}\\
Gemma\newline $H_{\rm out}$, $\alpha=0.5$\newline 50 (23) & \parbox[t]{\linewidth}{\raggedright $+0.040$\\$[+0.000,\,+0.135]$} & \parbox[t]{\linewidth}{\raggedright $+0.040$\\$[-0.122,\,+0.238]$} & \parbox[t]{\linewidth}{\raggedright $+0.000$\\$[+0.000,\,+0.000]$}\\
Gemma\newline $H_{\rm out}$, $\alpha=2$\newline 50 (23) & \parbox[t]{\linewidth}{\raggedright $+0.000$\\$[-0.079,\,+0.078]$} & \parbox[t]{\linewidth}{\raggedright $-0.240$\\$[-0.520,\,-0.023]$} & \parbox[t]{\linewidth}{\raggedright $+0.000$\\$[+0.000,\,+0.000]$}\\
Gemma\newline $H_{\rm out}$, $\alpha=4$\newline 50 (23) & \parbox[t]{\linewidth}{\raggedright $+0.000$\\$[-0.137,\,+0.106]$} & \parbox[t]{\linewidth}{\raggedright $-0.160$\\$[-0.832,\,+0.457]$} & \parbox[t]{\linewidth}{\raggedright $+0.020$\\$[+0.000,\,+0.065]$}\\
Gemma\newline $x$ mentions, $\alpha=0$\newline 48 (29) & \parbox[t]{\linewidth}{\raggedright $-0.104$\\$[-0.224,\,+0.024]$} & \parbox[t]{\linewidth}{\raggedright $-0.042$\\$[-0.394,\,+0.278]$} & \parbox[t]{\linewidth}{\raggedright $+0.000$\\$[+0.000,\,+0.000]$}\\
Gemma\newline $x$ mentions, $\alpha=0.5$\newline 48 (29) & \parbox[t]{\linewidth}{\raggedright $+0.021$\\$[+0.000,\,+0.069]$} & \parbox[t]{\linewidth}{\raggedright $-0.062$\\$[-0.183,\,+0.000]$} & \parbox[t]{\linewidth}{\raggedright $+0.000$\\$[+0.000,\,+0.000]$}\\
Gemma\newline $x$ mentions, $\alpha=2$\newline 48 (29) & \parbox[t]{\linewidth}{\raggedright $+0.000$\\$[-0.112,\,+0.111]$} & \parbox[t]{\linewidth}{\raggedright $-0.208$\\$[-0.480,\,-0.019]$} & \parbox[t]{\linewidth}{\raggedright $+0.000$\\$[+0.000,\,+0.000]$}\\
Gemma\newline $x$ mentions, $\alpha=4$\newline 48 (29) & \parbox[t]{\linewidth}{\raggedright $-0.104$\\$[-0.202,\,-0.021]$} & \parbox[t]{\linewidth}{\raggedright $-0.104$\\$[-0.370,\,+0.114]$} & \parbox[t]{\linewidth}{\raggedright $+0.000$\\$[+0.000,\,+0.000]$}\\
\end{longtable}\endgroup

\noindent \textbf{Parsing diagnostics} Strict JSON success and success after closure repair are distinct outcomes. We retain both raw rates for the target arms below; the adjusted parseability panel above uses the latter. A valid or repairable output is not necessarily a correct extraction.

\begingroup\footnotesize
\setlength{\tabcolsep}{3pt}\renewcommand{\arraystretch}{1.08}
\begin{longtable}{>{\raggedright\arraybackslash}p{\dimexpr 0.13\linewidth-2\tabcolsep\relax}>{\raggedright\arraybackslash}p{\dimexpr 0.19\linewidth-2\tabcolsep\relax}>{\raggedright\arraybackslash}p{\dimexpr 0.08\linewidth-2\tabcolsep\relax}>{\raggedright\arraybackslash}p{\dimexpr 0.16\linewidth-2\tabcolsep\relax}>{\raggedright\arraybackslash}p{\dimexpr 0.22\linewidth-2\tabcolsep\relax}>{\raggedright\arraybackslash}p{\dimexpr 0.22\linewidth-2\tabcolsep\relax}}
\caption{Target-arm generation parsing rates: same-run baseline $\to$ intervention. Strict and repaired parsing are kept separate.}\label{tab:mech-gen-parse}\\
\toprule
Model & Arm & $\alpha$ & Records (docs) & Strict JSON & After closure repair\\ \midrule
\endfirsthead
\multicolumn{6}{l}{\footnotesize Table \thetable\ (continued)}\\
\toprule
Model & Arm & $\alpha$ & Records (docs) & Strict JSON & After closure repair\\ \midrule
\endhead
\midrule\multicolumn{6}{r}{\footnotesize Continued on next page}\\\endfoot
\bottomrule\endlastfoot
9B M0 & $H_{\rm out}$ & 0 & 100 & 0.840$\to$0.760 & 1.000$\to$1.000\\
9B M0 & $H_{\rm out}$ & 0.5 & 100 & 0.840$\to$0.740 & 1.000$\to$1.000\\
9B M0 & $H_{\rm out}$ & 2 & 100 & 0.840$\to$0.710 & 1.000$\to$1.000\\
9B M0 & $H_{\rm out}$ & 4 & 100 & 0.840$\to$0.690 & 1.000$\to$1.000\\
9B M0 & $x$ mentions & 0 & 100 & 0.840$\to$0.830 & 1.000$\to$1.000\\
9B M0 & $x$ mentions & 0.5 & 100 & 0.840$\to$0.770 & 1.000$\to$1.000\\
9B M0 & $x$ mentions & 2 & 100 & 0.840$\to$0.780 & 1.000$\to$1.000\\
9B M0 & $x$ mentions & 4 & 100 & 0.840$\to$0.760 & 1.000$\to$1.000\\
9B M1$'$ & $H_{\rm out}$ & 0 & 100 & 0.980$\to$0.960 & 1.000$\to$0.990\\
9B M1$'$ & $H_{\rm out}$ & 0.5 & 100 & 0.980$\to$1.000 & 1.000$\to$1.000\\
9B M1$'$ & $H_{\rm out}$ & 2 & 100 & 0.980$\to$1.000 & 1.000$\to$1.000\\
9B M1$'$ & $H_{\rm out}$ & 4 & 100 & 0.980$\to$0.990 & 1.000$\to$1.000\\
9B M1$'$ & $x$ mentions & 0 & 100 & 0.980$\to$0.990 & 1.000$\to$0.990\\
9B M1$'$ & $x$ mentions & 0.5 & 100 & 0.980$\to$1.000 & 1.000$\to$1.000\\
9B M1$'$ & $x$ mentions & 2 & 100 & 0.980$\to$1.000 & 1.000$\to$1.000\\
9B M1$'$ & $x$ mentions & 4 & 100 & 0.980$\to$1.000 & 1.000$\to$1.000\\
Phi-4 & $H_{\rm out}$ & 0 & 50 & 1.000$\to$1.000 & 1.000$\to$1.000\\
Phi-4 & $H_{\rm out}$ & 0.5 & 50 & 1.000$\to$1.000 & 1.000$\to$1.000\\
Phi-4 & $H_{\rm out}$ & 2 & 50 & 1.000$\to$1.000 & 1.000$\to$1.000\\
Phi-4 & $H_{\rm out}$ & 4 & 50 & 1.000$\to$1.000 & 1.000$\to$1.000\\
Phi-4 & $x$ mentions & 0 & 50 & 1.000$\to$1.000 & 1.000$\to$1.000\\
Phi-4 & $x$ mentions & 0.5 & 50 & 1.000$\to$1.000 & 1.000$\to$1.000\\
Phi-4 & $x$ mentions & 2 & 50 & 1.000$\to$1.000 & 1.000$\to$1.000\\
Phi-4 & $x$ mentions & 4 & 50 & 1.000$\to$1.000 & 1.000$\to$1.000\\
Gemma & $H_{\rm out}$ & 0 & 50 & 1.000$\to$1.000 & 1.000$\to$1.000\\
Gemma & $H_{\rm out}$ & 0.5 & 50 & 1.000$\to$1.000 & 1.000$\to$1.000\\
Gemma & $H_{\rm out}$ & 2 & 50 & 1.000$\to$1.000 & 1.000$\to$1.000\\
Gemma & $H_{\rm out}$ & 4 & 50 & 1.000$\to$1.000 & 1.000$\to$1.000\\
Gemma & $x$ mentions & 0 & 50 & 1.000$\to$1.000 & 1.000$\to$1.000\\
Gemma & $x$ mentions & 0.5 & 50 & 1.000$\to$1.000 & 1.000$\to$1.000\\
Gemma & $x$ mentions & 2 & 50 & 1.000$\to$1.000 & 1.000$\to$1.000\\
Gemma & $x$ mentions & 4 & 50 & 1.000$\to$1.000 & 1.000$\to$1.000\\
\end{longtable}\endgroup

\subsection{Training variants and adapter ablations}
\label{app:mech-training}

The four evidence-format training variants have protagonist-target shares 0.456 (M1, natural), 0.459 (M2, random-drop), 0.274 (M3, low-hub), and 0.607 (M4, high-hub). Their fixed-prefix contrasts use paired controls; these must not be confused with the unadjusted original-minus-counterfactual margins in the adapter-ablation panel. The validation knockout scan evaluates layers 23, 27, and 31. The test steering slopes for the $x$ arm have overlapping intervals; overlap alone is not an equivalence test.

For the LoRA experiment we zero the selected trained \texttt{lora\_B} increments while keeping the base weights fixed. Removing attention increments is not removal of the base attention module. The tested \texttt{linear\_attn} selection has no applicable trained LoRA tensors and is a no-op control. Configurations with a relation-F1 loss greater than 0.05 or parseability below 0.95 are marked degraded; the M3 baseline itself has parseability 0.947. Broad MLP or late-layer ablations that degrade extraction cannot be used as selective mechanistic evidence.

\begingroup\footnotesize
\setlength{\tabcolsep}{3pt}\renewcommand{\arraystretch}{1.08}
\begin{longtable}{>{\raggedright\arraybackslash}p{\dimexpr 0.12\linewidth-2\tabcolsep\relax}>{\raggedright\arraybackslash}p{\dimexpr 0.26\linewidth-2\tabcolsep\relax}>{\raggedright\arraybackslash}p{\dimexpr 0.31\linewidth-2\tabcolsep\relax}>{\raggedright\arraybackslash}p{\dimexpr 0.31\linewidth-2\tabcolsep\relax}}
\caption{Evidence-format adapters: fixed-prefix, paired-control-adjusted head contrasts, validation and test pooled.}\label{tab:mech-training-effects}\\
\toprule
Adapter & Targets (hub share) & Demotion & Promotion\\ \midrule
\endfirsthead
\multicolumn{4}{l}{\footnotesize Table \thetable\ (continued)}\\
\toprule
Adapter & Targets (hub share) & Demotion & Promotion\\ \midrule
\endhead
\midrule\multicolumn{4}{r}{\footnotesize Continued on next page}\\\endfoot
\bottomrule\endlastfoot
M1 & Natural (0.456) & \parbox[t]{\linewidth}{\raggedright $-3.431$\\$[-4.501,\,-2.480]$\\$n=384/79$\\$p_H=1.8\times 10^{-13}$} & \parbox[t]{\linewidth}{\raggedright $-2.376$\\$[-3.858,\,-0.974]$\\$n=98/32$\\$p_H=5.35\times 10^{-5}$}\\*
M2 & Random-drop (0.459) & \parbox[t]{\linewidth}{\raggedright $-2.821$\\$[-3.739,\,-2.017]$\\$n=384/79$\\$p_H=1.52\times 10^{-12}$} & \parbox[t]{\linewidth}{\raggedright $-1.841$\\$[-3.208,\,-0.730]$\\$n=98/32$\\$p_H=0.000917$}\\*
M3 & Low-hub (0.274) & \parbox[t]{\linewidth}{\raggedright $-2.150$\\$[-2.893,\,-1.413]$\\$n=384/79$\\$p_H=3.32\times 10^{-10}$} & \parbox[t]{\linewidth}{\raggedright $-1.350$\\$[-2.538,\,-0.405]$\\$n=98/32$\\$p_H=0.00342$}\\*
M4 & High-hub (0.607) & \parbox[t]{\linewidth}{\raggedright $-3.539$\\$[-4.651,\,-2.511]$\\$n=384/79$\\$p_H=1.02\times 10^{-14}$} & \parbox[t]{\linewidth}{\raggedright $-2.415$\\$[-4.072,\,-1.010]$\\$n=98/32$\\$p_H=0.000106$}\\
\end{longtable}\endgroup

\begingroup\footnotesize
\setlength{\tabcolsep}{3pt}\renewcommand{\arraystretch}{1.08}
\begin{longtable}{>{\raggedright\arraybackslash}p{\dimexpr 0.12\linewidth-2\tabcolsep\relax}>{\raggedright\arraybackslash}p{\dimexpr 0.1\linewidth-2\tabcolsep\relax}>{\raggedright\arraybackslash}p{\dimexpr 0.26\linewidth-2\tabcolsep\relax}>{\raggedright\arraybackslash}p{\dimexpr 0.26\linewidth-2\tabcolsep\relax}>{\raggedright\arraybackslash}p{\dimexpr 0.26\linewidth-2\tabcolsep\relax}}
\caption{Validation layer selection: $H_{\rm cues}$ knockout (title and out-of-sentence protagonist cues) for all four adapters.}\label{tab:mech-training-layers}\\
\toprule
Adapter & Layer & Original loss & CF recovery & Matched $\Delta m$\\ \midrule
\endfirsthead
\multicolumn{5}{l}{\footnotesize Table \thetable\ (continued)}\\
\toprule
Adapter & Layer & Original loss & CF recovery & Matched $\Delta m$\\ \midrule
\endhead
\midrule\multicolumn{5}{r}{\footnotesize Continued on next page}\\\endfoot
\bottomrule\endlastfoot
M1 & 23 & \parbox[t]{\linewidth}{\raggedright $-0.001$\\$[-0.016,\,+0.012]$\\$n=100/56$} & \parbox[t]{\linewidth}{\raggedright $-0.001$\\$[-0.013,\,+0.012]$\\$n=99/56$} & \parbox[t]{\linewidth}{\raggedright $-0.018$\\$[-0.081,\,+0.041]$\\$n=30/22$}\\
M1 & 27 & \parbox[t]{\linewidth}{\raggedright $+0.064$\\$[+0.019,\,+0.115]$\\$n=100/56$} & \parbox[t]{\linewidth}{\raggedright $+0.027$\\$[-0.014,\,+0.068]$\\$n=99/56$} & \parbox[t]{\linewidth}{\raggedright $-0.177$\\$[-0.277,\,-0.075]$\\$n=30/22$}\\
M1 & 31 & \parbox[t]{\linewidth}{\raggedright $+0.006$\\$[-0.014,\,+0.024]$\\$n=100/56$} & \parbox[t]{\linewidth}{\raggedright $+0.019$\\$[+0.001,\,+0.042]$\\$n=99/56$} & \parbox[t]{\linewidth}{\raggedright $-0.066$\\$[-0.092,\,-0.038]$\\$n=30/22$}\\
M2 & 23 & \parbox[t]{\linewidth}{\raggedright $+0.010$\\$[-0.000,\,+0.021]$\\$n=96/52$} & \parbox[t]{\linewidth}{\raggedright $+0.004$\\$[-0.008,\,+0.016]$\\$n=95/52$} & \parbox[t]{\linewidth}{\raggedright $-0.048$\\$[-0.106,\,+0.003]$\\$n=30/22$}\\
M2 & 27 & \parbox[t]{\linewidth}{\raggedright $+0.090$\\$[+0.035,\,+0.149]$\\$n=96/52$} & \parbox[t]{\linewidth}{\raggedright $+0.016$\\$[-0.035,\,+0.058]$\\$n=95/52$} & \parbox[t]{\linewidth}{\raggedright $-0.189$\\$[-0.293,\,-0.087]$\\$n=30/22$}\\
M2 & 31 & \parbox[t]{\linewidth}{\raggedright $+0.024$\\$[+0.008,\,+0.041]$\\$n=96/52$} & \parbox[t]{\linewidth}{\raggedright $+0.016$\\$[+0.002,\,+0.031]$\\$n=95/52$} & \parbox[t]{\linewidth}{\raggedright $-0.068$\\$[-0.120,\,-0.024]$\\$n=30/22$}\\
M3 & 23 & \parbox[t]{\linewidth}{\raggedright $+0.013$\\$[-0.006,\,+0.031]$\\$n=100/54$} & \parbox[t]{\linewidth}{\raggedright $-0.007$\\$[-0.024,\,+0.010]$\\$n=99/54$} & \parbox[t]{\linewidth}{\raggedright $-0.075$\\$[-0.132,\,-0.012]$\\$n=30/22$}\\
M3 & 27 & \parbox[t]{\linewidth}{\raggedright $+0.100$\\$[+0.055,\,+0.156]$\\$n=100/54$} & \parbox[t]{\linewidth}{\raggedright $+0.032$\\$[-0.018,\,+0.085]$\\$n=99/54$} & \parbox[t]{\linewidth}{\raggedright $-0.164$\\$[-0.254,\,-0.083]$\\$n=30/22$}\\
M3 & 31 & \parbox[t]{\linewidth}{\raggedright $+0.015$\\$[-0.009,\,+0.037]$\\$n=100/54$} & \parbox[t]{\linewidth}{\raggedright $+0.013$\\$[-0.010,\,+0.035]$\\$n=99/54$} & \parbox[t]{\linewidth}{\raggedright $-0.073$\\$[-0.098,\,-0.045]$\\$n=30/22$}\\
M4 & 23 & \parbox[t]{\linewidth}{\raggedright $-0.005$\\$[-0.028,\,+0.011]$\\$n=100/56$} & \parbox[t]{\linewidth}{\raggedright $+0.004$\\$[-0.011,\,+0.022]$\\$n=99/56$} & \parbox[t]{\linewidth}{\raggedright $-0.055$\\$[-0.116,\,+0.012]$\\$n=30/22$}\\
M4 & 27 & \parbox[t]{\linewidth}{\raggedright $+0.081$\\$[+0.026,\,+0.140]$\\$n=100/56$} & \parbox[t]{\linewidth}{\raggedright $+0.025$\\$[-0.025,\,+0.075]$\\$n=99/56$} & \parbox[t]{\linewidth}{\raggedright $-0.235$\\$[-0.369,\,-0.132]$\\$n=30/22$}\\
M4 & 31 & \parbox[t]{\linewidth}{\raggedright $+0.018$\\$[-0.002,\,+0.037]$\\$n=100/56$} & \parbox[t]{\linewidth}{\raggedright $+0.024$\\$[+0.001,\,+0.055]$\\$n=99/56$} & \parbox[t]{\linewidth}{\raggedright $-0.081$\\$[-0.113,\,-0.046]$\\$n=30/22$}\\
\end{longtable}\endgroup

\begingroup\footnotesize
\setlength{\tabcolsep}{3pt}\renewcommand{\arraystretch}{1.08}
\begin{longtable}{>{\raggedright\arraybackslash}p{\dimexpr 0.24\linewidth-2\tabcolsep\relax}>{\raggedright\arraybackslash}p{\dimexpr 0.19\linewidth-2\tabcolsep\relax}>{\raggedright\arraybackslash}p{\dimexpr 0.19\linewidth-2\tabcolsep\relax}>{\raggedright\arraybackslash}p{\dimexpr 0.19\linewidth-2\tabcolsep\relax}>{\raggedright\arraybackslash}p{\dimexpr 0.19\linewidth-2\tabcolsep\relax}}
\caption{Adapter test steering: suppression endpoint, enhancement endpoints, and fitted slope (nats per doubling), retaining all target and control arms. The joint arm has no $\alpha=0$ condition.}\label{tab:mech-adapter-steer}\\
\toprule
Adapter / arm / control & $\Delta m,\alpha=0$ & $\Delta m,\alpha=4$ & $\Delta m,\alpha=8$ & Slope\\ \midrule
\endfirsthead
\multicolumn{5}{l}{\footnotesize Table \thetable\ (continued)}\\
\toprule
Adapter / arm / control & $\Delta m,\alpha=0$ & $\Delta m,\alpha=4$ & $\Delta m,\alpha=8$ & Slope\\ \midrule
\endhead
\midrule\multicolumn{5}{r}{\footnotesize Continued on next page}\\\endfoot
\bottomrule\endlastfoot
M1 / L27\newline $H_{\rm out}$, target\newline $n=177/63$ & \parbox[t]{\linewidth}{\raggedright $-0.201$\\$[-0.358,\,-0.103]$} & \parbox[t]{\linewidth}{\raggedright $+0.302$\\$[+0.197,\,+0.410]$} & \parbox[t]{\linewidth}{\raggedright $+0.552$\\$[+0.386,\,+0.727]$} & \parbox[t]{\linewidth}{\raggedright $+0.156$\\$[+0.102,\,+0.210]$}\\
M1 / L27\newline $H_{\rm out}$, bystander\newline $n=69/22$ & \parbox[t]{\linewidth}{\raggedright $+0.024$\\$[-0.049,\,+0.103]$} & \parbox[t]{\linewidth}{\raggedright $-0.050$\\$[-0.218,\,+0.107]$} & \parbox[t]{\linewidth}{\raggedright $-0.062$\\$[-0.329,\,+0.222]$} & \parbox[t]{\linewidth}{\raggedright $-0.015$\\$[-0.093,\,+0.064]$}\\
M1 / L27\newline $H_{\rm out}$, random\newline $n=177/63$ & \parbox[t]{\linewidth}{\raggedright $-0.010$\\$[-0.030,\,+0.011]$} & \parbox[t]{\linewidth}{\raggedright $+0.008$\\$[-0.033,\,+0.045]$} & \parbox[t]{\linewidth}{\raggedright $+0.040$\\$[-0.026,\,+0.106]$} & \parbox[t]{\linewidth}{\raggedright $+0.011$\\$[-0.007,\,+0.029]$}\\
M1 / L27\newline $x$ mentions, target\newline $n=178/63$ & \parbox[t]{\linewidth}{\raggedright $+0.136$\\$[+0.097,\,+0.174]$} & \parbox[t]{\linewidth}{\raggedright $-0.355$\\$[-0.453,\,-0.270]$} & \parbox[t]{\linewidth}{\raggedright $-0.739$\\$[-0.929,\,-0.564]$} & \parbox[t]{\linewidth}{\raggedright $-0.197$\\$[-0.245,\,-0.150]$}\\
M1 / L27\newline $x$ mentions, bystander\newline $n=69/22$ & \parbox[t]{\linewidth}{\raggedright $+0.024$\\$[-0.050,\,+0.105]$} & \parbox[t]{\linewidth}{\raggedright $-0.050$\\$[-0.211,\,+0.099]$} & \parbox[t]{\linewidth}{\raggedright $-0.062$\\$[-0.326,\,+0.204]$} & \parbox[t]{\linewidth}{\raggedright $-0.015$\\$[-0.098,\,+0.062]$}\\
M1 / L27\newline $x$ mentions, random\newline $n=178/63$ & \parbox[t]{\linewidth}{\raggedright $+0.001$\\$[-0.017,\,+0.017]$} & \parbox[t]{\linewidth}{\raggedright $+0.007$\\$[-0.023,\,+0.041]$} & \parbox[t]{\linewidth}{\raggedright $+0.013$\\$[-0.037,\,+0.076]$} & \parbox[t]{\linewidth}{\raggedright $+0.004$\\$[-0.008,\,+0.018]$}\\
M1 / L27\newline $x\uparrow,H\downarrow$, target\newline $n=177/63$ & -- & \parbox[t]{\linewidth}{\raggedright $-0.488$\\$[-0.603,\,-0.371]$} & \parbox[t]{\linewidth}{\raggedright $-0.905$\\$[-1.111,\,-0.707]$} & \parbox[t]{\linewidth}{\raggedright $-0.266$\\$[-0.324,\,-0.208]$}\\
M1 / L27\newline $x\uparrow,H\downarrow$, bystander\newline $n=69/22$ & -- & \parbox[t]{\linewidth}{\raggedright $-0.050$\\$[-0.208,\,+0.112]$} & \parbox[t]{\linewidth}{\raggedright $-0.062$\\$[-0.345,\,+0.247]$} & \parbox[t]{\linewidth}{\raggedright $-0.015$\\$[-0.089,\,+0.064]$}\\
M1 / L27\newline $x\uparrow,H\downarrow$, random\newline $n=177/63$ & -- & \parbox[t]{\linewidth}{\raggedright $-0.011$\\$[-0.033,\,+0.007]$} & \parbox[t]{\linewidth}{\raggedright $-0.001$\\$[-0.030,\,+0.025]$} & \parbox[t]{\linewidth}{\raggedright $-0.006$\\$[-0.014,\,+0.002]$}\\
M2 / L27\newline $H_{\rm out}$, target\newline $n=177/63$ & \parbox[t]{\linewidth}{\raggedright $-0.206$\\$[-0.361,\,-0.102]$} & \parbox[t]{\linewidth}{\raggedright $+0.287$\\$[+0.198,\,+0.386]$} & \parbox[t]{\linewidth}{\raggedright $+0.528$\\$[+0.377,\,+0.688]$} & \parbox[t]{\linewidth}{\raggedright $+0.151$\\$[+0.106,\,+0.196]$}\\
M2 / L27\newline $H_{\rm out}$, bystander\newline $n=69/22$ & \parbox[t]{\linewidth}{\raggedright $-0.016$\\$[-0.064,\,+0.030]$} & \parbox[t]{\linewidth}{\raggedright $+0.012$\\$[-0.059,\,+0.099]$} & \parbox[t]{\linewidth}{\raggedright $+0.051$\\$[-0.098,\,+0.243]$} & \parbox[t]{\linewidth}{\raggedright $+0.016$\\$[-0.027,\,+0.068]$}\\
M2 / L27\newline $H_{\rm out}$, random\newline $n=177/63$ & \parbox[t]{\linewidth}{\raggedright $-0.011$\\$[-0.032,\,+0.008]$} & \parbox[t]{\linewidth}{\raggedright $+0.024$\\$[-0.003,\,+0.054]$} & \parbox[t]{\linewidth}{\raggedright $+0.071$\\$[+0.014,\,+0.126]$} & \parbox[t]{\linewidth}{\raggedright $+0.018$\\$[+0.002,\,+0.033]$}\\
M2 / L27\newline $x$ mentions, target\newline $n=178/63$ & \parbox[t]{\linewidth}{\raggedright $+0.144$\\$[+0.098,\,+0.204]$} & \parbox[t]{\linewidth}{\raggedright $-0.368$\\$[-0.488,\,-0.255]$} & \parbox[t]{\linewidth}{\raggedright $-0.734$\\$[-0.944,\,-0.539]$} & \parbox[t]{\linewidth}{\raggedright $-0.197$\\$[-0.260,\,-0.142]$}\\
M2 / L27\newline $x$ mentions, bystander\newline $n=69/22$ & \parbox[t]{\linewidth}{\raggedright $-0.016$\\$[-0.067,\,+0.033]$} & \parbox[t]{\linewidth}{\raggedright $+0.012$\\$[-0.063,\,+0.102]$} & \parbox[t]{\linewidth}{\raggedright $+0.051$\\$[-0.089,\,+0.241]$} & \parbox[t]{\linewidth}{\raggedright $+0.016$\\$[-0.028,\,+0.068]$}\\
M2 / L27\newline $x$ mentions, random\newline $n=178/63$ & \parbox[t]{\linewidth}{\raggedright $-0.014$\\$[-0.030,\,+0.002]$} & \parbox[t]{\linewidth}{\raggedright $+0.018$\\$[-0.002,\,+0.037]$} & \parbox[t]{\linewidth}{\raggedright $+0.044$\\$[+0.013,\,+0.078]$} & \parbox[t]{\linewidth}{\raggedright $+0.011$\\$[+0.003,\,+0.022]$}\\
M2 / L27\newline $x\uparrow,H\downarrow$, target\newline $n=177/63$ & -- & \parbox[t]{\linewidth}{\raggedright $-0.496$\\$[-0.632,\,-0.377]$} & \parbox[t]{\linewidth}{\raggedright $-0.907$\\$[-1.156,\,-0.692]$} & \parbox[t]{\linewidth}{\raggedright $-0.269$\\$[-0.334,\,-0.205]$}\\
M2 / L27\newline $x\uparrow,H\downarrow$, bystander\newline $n=69/22$ & -- & \parbox[t]{\linewidth}{\raggedright $+0.012$\\$[-0.058,\,+0.101]$} & \parbox[t]{\linewidth}{\raggedright $+0.051$\\$[-0.089,\,+0.260]$} & \parbox[t]{\linewidth}{\raggedright $+0.016$\\$[-0.025,\,+0.066]$}\\
M2 / L27\newline $x\uparrow,H\downarrow$, random\newline $n=177/63$ & -- & \parbox[t]{\linewidth}{\raggedright $-0.012$\\$[-0.026,\,+0.002]$} & \parbox[t]{\linewidth}{\raggedright $-0.003$\\$[-0.023,\,+0.017]$} & \parbox[t]{\linewidth}{\raggedright $-0.005$\\$[-0.012,\,+0.002]$}\\
M3 / L27\newline $H_{\rm out}$, target\newline $n=177/63$ & \parbox[t]{\linewidth}{\raggedright $-0.166$\\$[-0.323,\,-0.070]$} & \parbox[t]{\linewidth}{\raggedright $+0.280$\\$[+0.199,\,+0.375]$} & \parbox[t]{\linewidth}{\raggedright $+0.489$\\$[+0.348,\,+0.633]$} & \parbox[t]{\linewidth}{\raggedright $+0.137$\\$[+0.096,\,+0.178]$}\\
M3 / L27\newline $H_{\rm out}$, bystander\newline $n=69/22$ & \parbox[t]{\linewidth}{\raggedright $-0.021$\\$[-0.070,\,+0.017]$} & \parbox[t]{\linewidth}{\raggedright $+0.047$\\$[-0.023,\,+0.120]$} & \parbox[t]{\linewidth}{\raggedright $+0.086$\\$[-0.045,\,+0.235]$} & \parbox[t]{\linewidth}{\raggedright $+0.022$\\$[-0.014,\,+0.059]$}\\
M3 / L27\newline $H_{\rm out}$, random\newline $n=177/63$ & \parbox[t]{\linewidth}{\raggedright $-0.003$\\$[-0.018,\,+0.010]$} & \parbox[t]{\linewidth}{\raggedright $+0.044$\\$[+0.013,\,+0.074]$} & \parbox[t]{\linewidth}{\raggedright $+0.092$\\$[+0.036,\,+0.154]$} & \parbox[t]{\linewidth}{\raggedright $+0.022$\\$[+0.007,\,+0.038]$}\\
M3 / L27\newline $x$ mentions, target\newline $n=178/63$ & \parbox[t]{\linewidth}{\raggedright $+0.140$\\$[+0.095,\,+0.189]$} & \parbox[t]{\linewidth}{\raggedright $-0.312$\\$[-0.430,\,-0.216]$} & \parbox[t]{\linewidth}{\raggedright $-0.628$\\$[-0.830,\,-0.453]$} & \parbox[t]{\linewidth}{\raggedright $-0.175$\\$[-0.233,\,-0.125]$}\\
M3 / L27\newline $x$ mentions, bystander\newline $n=69/22$ & \parbox[t]{\linewidth}{\raggedright $-0.021$\\$[-0.067,\,+0.016]$} & \parbox[t]{\linewidth}{\raggedright $+0.047$\\$[-0.026,\,+0.122]$} & \parbox[t]{\linewidth}{\raggedright $+0.086$\\$[-0.045,\,+0.220]$} & \parbox[t]{\linewidth}{\raggedright $+0.022$\\$[-0.012,\,+0.061]$}\\
M3 / L27\newline $x$ mentions, random\newline $n=178/63$ & \parbox[t]{\linewidth}{\raggedright $+0.015$\\$[+0.003,\,+0.027]$} & \parbox[t]{\linewidth}{\raggedright $+0.024$\\$[+0.000,\,+0.048]$} & \parbox[t]{\linewidth}{\raggedright $+0.045$\\$[+0.008,\,+0.084]$} & \parbox[t]{\linewidth}{\raggedright $+0.010$\\$[+0.001,\,+0.019]$}\\
M3 / L27\newline $x\uparrow,H\downarrow$, target\newline $n=177/63$ & -- & \parbox[t]{\linewidth}{\raggedright $-0.426$\\$[-0.566,\,-0.308]$} & \parbox[t]{\linewidth}{\raggedright $-0.780$\\$[-1.003,\,-0.571]$} & \parbox[t]{\linewidth}{\raggedright $-0.235$\\$[-0.304,\,-0.182]$}\\
M3 / L27\newline $x\uparrow,H\downarrow$, bystander\newline $n=69/22$ & -- & \parbox[t]{\linewidth}{\raggedright $+0.047$\\$[-0.026,\,+0.126]$} & \parbox[t]{\linewidth}{\raggedright $+0.086$\\$[-0.043,\,+0.231]$} & \parbox[t]{\linewidth}{\raggedright $+0.022$\\$[-0.012,\,+0.062]$}\\
M3 / L27\newline $x\uparrow,H\downarrow$, random\newline $n=177/63$ & -- & \parbox[t]{\linewidth}{\raggedright $+0.012$\\$[-0.006,\,+0.028]$} & \parbox[t]{\linewidth}{\raggedright $+0.018$\\$[-0.007,\,+0.041]$} & \parbox[t]{\linewidth}{\raggedright $-0.002$\\$[-0.009,\,+0.004]$}\\
M4 / L27\newline $H_{\rm out}$, target\newline $n=177/63$ & \parbox[t]{\linewidth}{\raggedright $-0.226$\\$[-0.398,\,-0.114]$} & \parbox[t]{\linewidth}{\raggedright $+0.332$\\$[+0.225,\,+0.445]$} & \parbox[t]{\linewidth}{\raggedright $+0.602$\\$[+0.431,\,+0.765]$} & \parbox[t]{\linewidth}{\raggedright $+0.172$\\$[+0.118,\,+0.222]$}\\
M4 / L27\newline $H_{\rm out}$, bystander\newline $n=69/22$ & \parbox[t]{\linewidth}{\raggedright $-0.023$\\$[-0.092,\,+0.043]$} & \parbox[t]{\linewidth}{\raggedright $+0.009$\\$[-0.108,\,+0.146]$} & \parbox[t]{\linewidth}{\raggedright $-0.005$\\$[-0.208,\,+0.276]$} & \parbox[t]{\linewidth}{\raggedright $+0.004$\\$[-0.054,\,+0.072]$}\\
M4 / L27\newline $H_{\rm out}$, random\newline $n=177/63$ & \parbox[t]{\linewidth}{\raggedright $-0.011$\\$[-0.031,\,+0.009]$} & \parbox[t]{\linewidth}{\raggedright $+0.007$\\$[-0.032,\,+0.047]$} & \parbox[t]{\linewidth}{\raggedright $+0.034$\\$[-0.039,\,+0.115]$} & \parbox[t]{\linewidth}{\raggedright $+0.008$\\$[-0.010,\,+0.027]$}\\
M4 / L27\newline $x$ mentions, target\newline $n=178/63$ & \parbox[t]{\linewidth}{\raggedright $+0.142$\\$[+0.100,\,+0.184]$} & \parbox[t]{\linewidth}{\raggedright $-0.387$\\$[-0.483,\,-0.292]$} & \parbox[t]{\linewidth}{\raggedright $-0.786$\\$[-0.986,\,-0.601]$} & \parbox[t]{\linewidth}{\raggedright $-0.210$\\$[-0.258,\,-0.163]$}\\
M4 / L27\newline $x$ mentions, bystander\newline $n=69/22$ & \parbox[t]{\linewidth}{\raggedright $-0.023$\\$[-0.087,\,+0.048]$} & \parbox[t]{\linewidth}{\raggedright $+0.009$\\$[-0.100,\,+0.148]$} & \parbox[t]{\linewidth}{\raggedright $-0.005$\\$[-0.208,\,+0.250]$} & \parbox[t]{\linewidth}{\raggedright $+0.004$\\$[-0.054,\,+0.070]$}\\
M4 / L27\newline $x$ mentions, random\newline $n=178/63$ & \parbox[t]{\linewidth}{\raggedright $-0.002$\\$[-0.022,\,+0.019]$} & \parbox[t]{\linewidth}{\raggedright $-0.008$\\$[-0.031,\,+0.016]$} & \parbox[t]{\linewidth}{\raggedright $+0.004$\\$[-0.027,\,+0.046]$} & \parbox[t]{\linewidth}{\raggedright $+0.001$\\$[-0.009,\,+0.012]$}\\
M4 / L27\newline $x\uparrow,H\downarrow$, target\newline $n=177/63$ & -- & \parbox[t]{\linewidth}{\raggedright $-0.533$\\$[-0.661,\,-0.416]$} & \parbox[t]{\linewidth}{\raggedright $-0.986$\\$[-1.191,\,-0.786]$} & \parbox[t]{\linewidth}{\raggedright $-0.290$\\$[-0.351,\,-0.233]$}\\
M4 / L27\newline $x\uparrow,H\downarrow$, bystander\newline $n=69/22$ & -- & \parbox[t]{\linewidth}{\raggedright $+0.009$\\$[-0.098,\,+0.149]$} & \parbox[t]{\linewidth}{\raggedright $-0.005$\\$[-0.228,\,+0.237]$} & \parbox[t]{\linewidth}{\raggedright $+0.004$\\$[-0.050,\,+0.072]$}\\
M4 / L27\newline $x\uparrow,H\downarrow$, random\newline $n=177/63$ & -- & \parbox[t]{\linewidth}{\raggedright $-0.024$\\$[-0.046,\,-0.005]$} & \parbox[t]{\linewidth}{\raggedright $-0.027$\\$[-0.055,\,-0.001]$} & \parbox[t]{\linewidth}{\raggedright $-0.013$\\$[-0.024,\,-0.003]$}\\
\end{longtable}\endgroup

\begingroup\footnotesize
\setlength{\tabcolsep}{3pt}\renewcommand{\arraystretch}{1.08}
\begin{longtable}{>{\raggedright\arraybackslash}p{\dimexpr 0.21\linewidth-2\tabcolsep\relax}>{\raggedright\arraybackslash}p{\dimexpr 0.13\linewidth-2\tabcolsep\relax}>{\raggedright\arraybackslash}p{\dimexpr 0.27\linewidth-2\tabcolsep\relax}>{\raggedright\arraybackslash}p{\dimexpr 0.25\linewidth-2\tabcolsep\relax}>{\raggedright\arraybackslash}p{\dimexpr 0.14\linewidth-2\tabcolsep\relax}}
\caption{Validation LoRA-increment ablations. The natural swap margin is unadjusted; matched controls are separate raw changes in nats. F1 is relation F1; parse is the archived capability-panel parse rate.}\label{tab:mech-lora}\\
\toprule
Adapter / removed increments & F1 / parse & Natural swap margin & Matched $\Delta m$ & Status\\ \midrule
\endfirsthead
\multicolumn{5}{l}{\footnotesize Table \thetable\ (continued)}\\
\toprule
Adapter / removed increments & F1 / parse & Natural swap margin & Matched $\Delta m$ & Status\\ \midrule
\endhead
\midrule\multicolumn{5}{r}{\footnotesize Continued on next page}\\\endfoot
\bottomrule\endlastfoot
M1\newline Baseline & 0.419 / 1.000 & \parbox[t]{\linewidth}{\raggedright $+5.102$\\$[+3.964,\,+6.294]$\\$n=189/68$} & \parbox[t]{\linewidth}{\raggedright $+0.722$\\$[+0.082,\,+1.610]$} & Baseline\\
M1\newline Attention L27 & 0.447 / 0.992 & \parbox[t]{\linewidth}{\raggedright $+5.131$\\$[+3.962,\,+6.246]$\\$n=189/68$} & \parbox[t]{\linewidth}{\raggedright $+0.745$\\$[+0.092,\,+1.549]$} & Retained\\
M1\newline All attention & 0.456 / 0.992 & \parbox[t]{\linewidth}{\raggedright $+5.171$\\$[+4.001,\,+6.321]$\\$n=189/68$} & \parbox[t]{\linewidth}{\raggedright $+0.699$\\$[+0.046,\,+1.427]$} & Retained\\
M1\newline Linear attention & 0.419 / 1.000 & \parbox[t]{\linewidth}{\raggedright $+5.102$\\$[+3.971,\,+6.274]$\\$n=189/68$} & \parbox[t]{\linewidth}{\raggedright $+0.722$\\$[+0.076,\,+1.573]$} & No-op\\
M1\newline All MLP & 0.225 / 0.940 & \parbox[t]{\linewidth}{\raggedright $+4.703$\\$[+3.569,\,+6.003]$\\$n=189/68$} & \parbox[t]{\linewidth}{\raggedright $+0.014$\\$[-0.492,\,+0.451]$} & Degraded\\
M1\newline Layers 22--31 & 0.321 / 0.992 & \parbox[t]{\linewidth}{\raggedright $+5.223$\\$[+4.056,\,+6.409]$\\$n=189/68$} & \parbox[t]{\linewidth}{\raggedright $+0.721$\\$[+0.049,\,+1.517]$} & Degraded\\
M3\newline Baseline & 0.338 / 0.947 & \parbox[t]{\linewidth}{\raggedright $+3.072$\\$[+2.152,\,+3.900]$\\$n=189/68$} & \parbox[t]{\linewidth}{\raggedright $+0.265$\\$[+0.003,\,+0.541]$} & Baseline\\
M3\newline Attention L27 & 0.353 / 0.985 & \parbox[t]{\linewidth}{\raggedright $+3.124$\\$[+2.263,\,+4.067]$\\$n=189/68$} & \parbox[t]{\linewidth}{\raggedright $+0.252$\\$[-0.035,\,+0.563]$} & Retained\\
M3\newline All attention & 0.424 / 0.970 & \parbox[t]{\linewidth}{\raggedright $+3.686$\\$[+2.791,\,+4.600]$\\$n=189/68$} & \parbox[t]{\linewidth}{\raggedright $+0.380$\\$[+0.004,\,+0.750]$} & Retained\\
M3\newline Linear attention & 0.338 / 0.947 & \parbox[t]{\linewidth}{\raggedright $+3.072$\\$[+2.303,\,+3.997]$\\$n=189/68$} & \parbox[t]{\linewidth}{\raggedright $+0.265$\\$[+0.006,\,+0.551]$} & No-op\\
M3\newline All MLP & 0.236 / 0.947 & \parbox[t]{\linewidth}{\raggedright $+3.857$\\$[+2.816,\,+4.956]$\\$n=189/68$} & \parbox[t]{\linewidth}{\raggedright $-0.001$\\$[-0.501,\,+0.531]$} & Degraded\\
M3\newline Layers 22--31 & 0.286 / 0.985 & \parbox[t]{\linewidth}{\raggedright $+3.305$\\$[+2.427,\,+4.188]$\\$n=189/68$} & \parbox[t]{\linewidth}{\raggedright $+0.332$\\$[+0.018,\,+0.642]$} & Degraded\\
M4\newline Baseline & 0.369 / 0.985 & \parbox[t]{\linewidth}{\raggedright $+5.033$\\$[+3.860,\,+6.186]$\\$n=189/68$} & \parbox[t]{\linewidth}{\raggedright $+0.546$\\$[+0.054,\,+1.105]$} & Baseline\\
M4\newline Attention L27 & 0.386 / 1.000 & \parbox[t]{\linewidth}{\raggedright $+5.088$\\$[+3.957,\,+6.270]$\\$n=189/68$} & \parbox[t]{\linewidth}{\raggedright $+0.565$\\$[+0.089,\,+1.082]$} & Retained\\
M4\newline All attention & 0.359 / 1.000 & \parbox[t]{\linewidth}{\raggedright $+4.989$\\$[+3.841,\,+6.086]$\\$n=189/68$} & \parbox[t]{\linewidth}{\raggedright $+0.590$\\$[+0.017,\,+1.218]$} & Retained\\
M4\newline Linear attention & 0.369 / 0.985 & \parbox[t]{\linewidth}{\raggedright $+5.033$\\$[+3.947,\,+6.187]$\\$n=189/68$} & \parbox[t]{\linewidth}{\raggedright $+0.546$\\$[+0.039,\,+1.102]$} & No-op\\
M4\newline All MLP & 0.247 / 0.940 & \parbox[t]{\linewidth}{\raggedright $+4.789$\\$[+3.691,\,+6.023]$\\$n=189/68$} & \parbox[t]{\linewidth}{\raggedright $+0.092$\\$[-0.424,\,+0.591]$} & Degraded\\
M4\newline Layers 22--31 & 0.350 / 0.977 & \parbox[t]{\linewidth}{\raggedright $+5.097$\\$[+3.969,\,+6.112]$\\$n=189/68$} & \parbox[t]{\linewidth}{\raggedright $+0.595$\\$[+0.097,\,+1.210]$} & Retained\\
\end{longtable}\endgroup

\subsection{Cross-family localization and teacher-forced contrasts}
\label{app:mech-cross}

Phi-4 and Gemma were evaluated on the same intervention questions with model-specific token positions and validation-selected depths. Their available residual scan is a validation denoising experiment, not a replication of the 9B test noising panel. Table~\ref{tab:mech-cross-patch} pairs the archived input-site curve with the full decision-slot curve reconstructed from raw records, retaining treated pairs with $|e|\geq 0.5$. Duplicate patch keys retain a completed measurement in preference to an uncomputed placeholder. Decision-slot intervals resample document clusters and preserve record weighting.

Input-site recovery is small in magnitude, with some intervals excluding zero; we do not claim every input layer is exactly null. Decision-slot recovery increases later, with Phi-4 reaching 0.94 at layer 39 and Gemma reaching 0.95 at layer 47. The depth and shape differ across families. Knockout also differs: document-source effects at the tested Phi-4 and Gemma layers are generally smaller than the highlighted 9B effects, and negative losses or recoveries are retained rather than discarded. The score and generation tests are in Tables~\ref{tab:mech-score-test} and \ref{tab:mech-gen-raw}--\ref{tab:mech-gen-parse}; their divergent generation responses limit claims of a universal intervention.

The teacher-forced panel at the end measures the scored head's log probability, not the $H-x$ margin, and conditional relation-and-tail completion after supplying the head. It pools validation and test. Phi-4's demotion conditional-completion interval excludes zero, but its archived Holm-adjusted $p=0.0516$ does not cross 0.05. These measurements should not be collapsed into one claim that conditional completion is either universally affected or universally unchanged.

\begingroup\footnotesize
\setlength{\tabcolsep}{3pt}\renewcommand{\arraystretch}{1.08}
\begin{longtable}{>{\raggedright\arraybackslash}p{\dimexpr 0.14\linewidth-2\tabcolsep\relax}>{\raggedright\arraybackslash}p{\dimexpr 0.1\linewidth-2\tabcolsep\relax}>{\raggedright\arraybackslash}p{\dimexpr 0.38\linewidth-2\tabcolsep\relax}>{\raggedright\arraybackslash}p{\dimexpr 0.38\linewidth-2\tabcolsep\relax}}
\caption{Cross-family validation denoising: every sampled input-site and decision-slot residual layer. Input-site and slot intervals use 500 and 2,000 bootstrap draws, respectively.}\label{tab:mech-cross-patch}\\
\toprule
Model & Layer & $S_H/S_x$ recovery & $S_{\rm slot}$ recovery\\ \midrule
\endfirsthead
\multicolumn{4}{l}{\footnotesize Table \thetable\ (continued)}\\
\toprule
Model & Layer & $S_H/S_x$ recovery & $S_{\rm slot}$ recovery\\ \midrule
\endhead
\midrule\multicolumn{4}{r}{\footnotesize Continued on next page}\\\endfoot
\bottomrule\endlastfoot
Phi-4 & 1 & \parbox[t]{\linewidth}{\raggedright $+0.000$\\$[-0.003,\,+0.003]$\\$n=122/59$} & \parbox[t]{\linewidth}{\raggedright $+0.002$\\$[-0.002,\,+0.007]$\\$n=122/59$}\\
Phi-4 & 3 & \parbox[t]{\linewidth}{\raggedright $+0.004$\\$[-0.003,\,+0.013]$\\$n=122/59$} & \parbox[t]{\linewidth}{\raggedright $+0.003$\\$[-0.001,\,+0.009]$\\$n=122/59$}\\
Phi-4 & 5 & \parbox[t]{\linewidth}{\raggedright $+0.004$\\$[-0.002,\,+0.010]$\\$n=122/59$} & \parbox[t]{\linewidth}{\raggedright $+0.002$\\$[-0.003,\,+0.007]$\\$n=122/59$}\\
Phi-4 & 7 & \parbox[t]{\linewidth}{\raggedright $+0.006$\\$[-0.001,\,+0.013]$\\$n=122/59$} & \parbox[t]{\linewidth}{\raggedright $-0.000$\\$[-0.003,\,+0.003]$\\$n=122/59$}\\
Phi-4 & 9 & \parbox[t]{\linewidth}{\raggedright $+0.005$\\$[-0.001,\,+0.011]$\\$n=122/59$} & \parbox[t]{\linewidth}{\raggedright $+0.003$\\$[-0.002,\,+0.008]$\\$n=122/59$}\\
Phi-4 & 11 & \parbox[t]{\linewidth}{\raggedright $+0.007$\\$[+0.000,\,+0.016]$\\$n=122/59$} & \parbox[t]{\linewidth}{\raggedright $+0.003$\\$[-0.003,\,+0.009]$\\$n=122/59$}\\
Phi-4 & 13 & \parbox[t]{\linewidth}{\raggedright $+0.004$\\$[-0.000,\,+0.009]$\\$n=122/59$} & \parbox[t]{\linewidth}{\raggedright $+0.003$\\$[-0.003,\,+0.009]$\\$n=122/59$}\\
Phi-4 & 15 & \parbox[t]{\linewidth}{\raggedright $+0.003$\\$[-0.002,\,+0.008]$\\$n=122/59$} & \parbox[t]{\linewidth}{\raggedright $+0.008$\\$[+0.003,\,+0.013]$\\$n=122/59$}\\
Phi-4 & 17 & \parbox[t]{\linewidth}{\raggedright $+0.004$\\$[-0.001,\,+0.012]$\\$n=122/59$} & \parbox[t]{\linewidth}{\raggedright $+0.013$\\$[-0.001,\,+0.025]$\\$n=122/59$}\\
Phi-4 & 19 & \parbox[t]{\linewidth}{\raggedright $+0.002$\\$[-0.002,\,+0.007]$\\$n=122/59$} & \parbox[t]{\linewidth}{\raggedright $+0.018$\\$[-0.001,\,+0.035]$\\$n=122/59$}\\
Phi-4 & 21 & \parbox[t]{\linewidth}{\raggedright $+0.000$\\$[-0.004,\,+0.005]$\\$n=122/59$} & \parbox[t]{\linewidth}{\raggedright $+0.045$\\$[+0.004,\,+0.080]$\\$n=122/59$}\\
Phi-4 & 23 & \parbox[t]{\linewidth}{\raggedright $-0.001$\\$[-0.005,\,+0.004]$\\$n=122/59$} & \parbox[t]{\linewidth}{\raggedright $+0.084$\\$[+0.035,\,+0.129]$\\$n=122/59$}\\
Phi-4 & 25 & \parbox[t]{\linewidth}{\raggedright $+0.000$\\$[-0.005,\,+0.005]$\\$n=122/59$} & \parbox[t]{\linewidth}{\raggedright $+0.217$\\$[+0.151,\,+0.273]$\\$n=122/59$}\\
Phi-4 & 27 & \parbox[t]{\linewidth}{\raggedright $+0.001$\\$[-0.003,\,+0.005]$\\$n=122/59$} & \parbox[t]{\linewidth}{\raggedright $+0.396$\\$[+0.333,\,+0.457]$\\$n=122/59$}\\
Phi-4 & 29 & \parbox[t]{\linewidth}{\raggedright $-0.000$\\$[-0.002,\,+0.002]$\\$n=122/59$} & \parbox[t]{\linewidth}{\raggedright $+0.473$\\$[+0.410,\,+0.534]$\\$n=122/59$}\\
Phi-4 & 31 & \parbox[t]{\linewidth}{\raggedright $+0.001$\\$[-0.001,\,+0.005]$\\$n=122/59$} & \parbox[t]{\linewidth}{\raggedright $+0.549$\\$[+0.485,\,+0.611]$\\$n=122/59$}\\
Phi-4 & 33 & \parbox[t]{\linewidth}{\raggedright $+0.001$\\$[-0.001,\,+0.002]$\\$n=122/59$} & \parbox[t]{\linewidth}{\raggedright $+0.635$\\$[+0.576,\,+0.690]$\\$n=122/59$}\\
Phi-4 & 35 & \parbox[t]{\linewidth}{\raggedright $-0.001$\\$[-0.002,\,+0.000]$\\$n=122/59$} & \parbox[t]{\linewidth}{\raggedright $+0.746$\\$[+0.694,\,+0.796]$\\$n=122/59$}\\
Phi-4 & 37 & \parbox[t]{\linewidth}{\raggedright $-0.000$\\$[-0.002,\,+0.001]$\\$n=122/59$} & \parbox[t]{\linewidth}{\raggedright $+0.895$\\$[+0.841,\,+0.947]$\\$n=122/59$}\\
Phi-4 & 39 & \parbox[t]{\linewidth}{\raggedright $+0.000$\\$[+0.000,\,+0.000]$\\$n=122/59$} & \parbox[t]{\linewidth}{\raggedright $+0.941$\\$[+0.887,\,+0.989]$\\$n=122/59$}\\
Gemma & 1 & \parbox[t]{\linewidth}{\raggedright $+0.007$\\$[+0.001,\,+0.015]$\\$n=128/60$} & \parbox[t]{\linewidth}{\raggedright $-0.003$\\$[-0.010,\,+0.002]$\\$n=128/60$}\\
Gemma & 3 & \parbox[t]{\linewidth}{\raggedright $+0.001$\\$[-0.006,\,+0.007]$\\$n=128/60$} & \parbox[t]{\linewidth}{\raggedright $-0.002$\\$[-0.006,\,+0.003]$\\$n=128/60$}\\
Gemma & 5 & \parbox[t]{\linewidth}{\raggedright $+0.000$\\$[-0.011,\,+0.010]$\\$n=128/60$} & \parbox[t]{\linewidth}{\raggedright $-0.000$\\$[-0.005,\,+0.004]$\\$n=128/60$}\\
Gemma & 7 & \parbox[t]{\linewidth}{\raggedright $+0.011$\\$[+0.001,\,+0.022]$\\$n=128/60$} & \parbox[t]{\linewidth}{\raggedright $+0.003$\\$[-0.003,\,+0.011]$\\$n=128/60$}\\
Gemma & 9 & \parbox[t]{\linewidth}{\raggedright $+0.015$\\$[+0.004,\,+0.028]$\\$n=128/60$} & \parbox[t]{\linewidth}{\raggedright $+0.001$\\$[-0.005,\,+0.006]$\\$n=128/60$}\\
Gemma & 11 & \parbox[t]{\linewidth}{\raggedright $+0.012$\\$[+0.002,\,+0.023]$\\$n=128/60$} & \parbox[t]{\linewidth}{\raggedright $+0.000$\\$[-0.005,\,+0.005]$\\$n=128/60$}\\
Gemma & 13 & \parbox[t]{\linewidth}{\raggedright $+0.014$\\$[+0.003,\,+0.027]$\\$n=128/60$} & \parbox[t]{\linewidth}{\raggedright $-0.003$\\$[-0.010,\,+0.003]$\\$n=128/60$}\\
Gemma & 15 & \parbox[t]{\linewidth}{\raggedright $+0.011$\\$[+0.000,\,+0.021]$\\$n=128/60$} & \parbox[t]{\linewidth}{\raggedright $+0.001$\\$[-0.007,\,+0.009]$\\$n=128/60$}\\
Gemma & 17 & \parbox[t]{\linewidth}{\raggedright $+0.005$\\$[-0.007,\,+0.015]$\\$n=128/60$} & \parbox[t]{\linewidth}{\raggedright $-0.002$\\$[-0.009,\,+0.004]$\\$n=128/60$}\\
Gemma & 19 & \parbox[t]{\linewidth}{\raggedright $-0.003$\\$[-0.019,\,+0.010]$\\$n=128/60$} & \parbox[t]{\linewidth}{\raggedright $-0.014$\\$[-0.028,\,-0.003]$\\$n=128/60$}\\
Gemma & 21 & \parbox[t]{\linewidth}{\raggedright $-0.002$\\$[-0.021,\,+0.013]$\\$n=128/60$} & \parbox[t]{\linewidth}{\raggedright $-0.011$\\$[-0.026,\,+0.000]$\\$n=128/60$}\\
Gemma & 23 & \parbox[t]{\linewidth}{\raggedright $-0.006$\\$[-0.023,\,+0.005]$\\$n=128/60$} & \parbox[t]{\linewidth}{\raggedright $-0.000$\\$[-0.022,\,+0.019]$\\$n=128/60$}\\
Gemma & 25 & \parbox[t]{\linewidth}{\raggedright $-0.005$\\$[-0.024,\,+0.009]$\\$n=128/60$} & \parbox[t]{\linewidth}{\raggedright $-0.002$\\$[-0.039,\,+0.034]$\\$n=128/60$}\\
Gemma & 27 & \parbox[t]{\linewidth}{\raggedright $-0.005$\\$[-0.023,\,+0.008]$\\$n=128/60$} & \parbox[t]{\linewidth}{\raggedright $+0.043$\\$[-0.030,\,+0.127]$\\$n=128/60$}\\
Gemma & 29 & \parbox[t]{\linewidth}{\raggedright $-0.001$\\$[-0.005,\,+0.002]$\\$n=128/60$} & \parbox[t]{\linewidth}{\raggedright $+0.179$\\$[+0.058,\,+0.305]$\\$n=128/60$}\\
Gemma & 31 & \parbox[t]{\linewidth}{\raggedright $-0.002$\\$[-0.006,\,+0.002]$\\$n=128/60$} & \parbox[t]{\linewidth}{\raggedright $+0.192$\\$[+0.078,\,+0.310]$\\$n=128/60$}\\
Gemma & 33 & \parbox[t]{\linewidth}{\raggedright $-0.001$\\$[-0.009,\,+0.004]$\\$n=128/60$} & \parbox[t]{\linewidth}{\raggedright $+0.188$\\$[+0.072,\,+0.310]$\\$n=128/60$}\\
Gemma & 35 & \parbox[t]{\linewidth}{\raggedright $-0.001$\\$[-0.005,\,+0.004]$\\$n=128/60$} & \parbox[t]{\linewidth}{\raggedright $+0.243$\\$[+0.119,\,+0.361]$\\$n=128/60$}\\
Gemma & 37 & \parbox[t]{\linewidth}{\raggedright $-0.004$\\$[-0.011,\,+0.001]$\\$n=128/60$} & \parbox[t]{\linewidth}{\raggedright $+0.285$\\$[+0.162,\,+0.399]$\\$n=128/60$}\\
Gemma & 39 & \parbox[t]{\linewidth}{\raggedright $-0.003$\\$[-0.010,\,+0.002]$\\$n=128/60$} & \parbox[t]{\linewidth}{\raggedright $+0.293$\\$[+0.170,\,+0.406]$\\$n=128/60$}\\
Gemma & 41 & \parbox[t]{\linewidth}{\raggedright $-0.004$\\$[-0.010,\,+0.000]$\\$n=128/60$} & \parbox[t]{\linewidth}{\raggedright $+0.436$\\$[+0.341,\,+0.530]$\\$n=128/60$}\\
Gemma & 43 & \parbox[t]{\linewidth}{\raggedright $+0.000$\\$[-0.001,\,+0.002]$\\$n=128/60$} & \parbox[t]{\linewidth}{\raggedright $+0.479$\\$[+0.389,\,+0.565]$\\$n=128/60$}\\
Gemma & 45 & \parbox[t]{\linewidth}{\raggedright $-0.003$\\$[-0.010,\,+0.000]$\\$n=128/60$} & \parbox[t]{\linewidth}{\raggedright $+0.618$\\$[+0.547,\,+0.684]$\\$n=128/60$}\\
Gemma & 47 & \parbox[t]{\linewidth}{\raggedright $+0.000$\\$[+0.000,\,+0.000]$\\$n=128/60$} & \parbox[t]{\linewidth}{\raggedright $+0.952$\\$[+0.906,\,+0.986]$\\$n=128/60$}\\
\end{longtable}\endgroup

\begingroup\footnotesize
\setlength{\tabcolsep}{3pt}\renewcommand{\arraystretch}{1.08}
\begin{longtable}{>{\raggedright\arraybackslash}p{\dimexpr 0.16\linewidth-2\tabcolsep\relax}>{\raggedright\arraybackslash}p{\dimexpr 0.15\linewidth-2\tabcolsep\relax}>{\raggedright\arraybackslash}p{\dimexpr 0.23\linewidth-2\tabcolsep\relax}>{\raggedright\arraybackslash}p{\dimexpr 0.23\linewidth-2\tabcolsep\relax}>{\raggedright\arraybackslash}p{\dimexpr 0.23\linewidth-2\tabcolsep\relax}}
\caption{Cross-family validation knockouts: three layers and ten source classes per model, including candidate-list controls.}\label{tab:mech-cross-knock}\\
\toprule
Model / layer & Source & Original loss & CF recovery & Matched $\Delta m$\\ \midrule
\endfirsthead
\multicolumn{5}{l}{\footnotesize Table \thetable\ (continued)}\\
\toprule
Model / layer & Source & Original loss & CF recovery & Matched $\Delta m$\\ \midrule
\endhead
\midrule\multicolumn{5}{r}{\footnotesize Continued on next page}\\\endfoot
\bottomrule\endlastfoot
Gemma / L29 & title & \parbox[t]{\linewidth}{\raggedright $+0.016$\\$[-0.004,\,+0.036]$\\$n=123/58$} & \parbox[t]{\linewidth}{\raggedright $-0.004$\\$[-0.029,\,+0.019]$\\$n=123/58$} & \parbox[t]{\linewidth}{\raggedright $-0.033$\\$[-0.260,\,+0.169]$\\$n=36/27$}\\
Gemma / L29 & H\_out & \parbox[t]{\linewidth}{\raggedright $-0.018$\\$[-0.048,\,+0.002]$\\$n=128/60$} & \parbox[t]{\linewidth}{\raggedright $+0.020$\\$[-0.009,\,+0.071]$\\$n=114/56$} & \parbox[t]{\linewidth}{\raggedright $+0.022$\\$[-0.122,\,+0.153]$\\$n=40/29$}\\
Gemma / L29 & x\_out & \parbox[t]{\linewidth}{\raggedright $+0.015$\\$[-0.001,\,+0.032]$\\$n=114/56$} & \parbox[t]{\linewidth}{\raggedright $-0.018$\\$[-0.033,\,-0.005]$\\$n=128/60$} & \parbox[t]{\linewidth}{\raggedright $-0.013$\\$[-0.157,\,+0.104]$\\$n=38/28$}\\
Gemma / L29 & s & \parbox[t]{\linewidth}{\raggedright $-0.005$\\$[-0.044,\,+0.025]$\\$n=128/60$} & \parbox[t]{\linewidth}{\raggedright $-0.022$\\$[-0.040,\,-0.007]$\\$n=128/60$} & \parbox[t]{\linewidth}{\raggedright $+0.010$\\$[-0.145,\,+0.211]$\\$n=40/29$}\\
Gemma / L29 & other & \parbox[t]{\linewidth}{\raggedright $+0.010$\\$[-0.027,\,+0.056]$\\$n=128/60$} & \parbox[t]{\linewidth}{\raggedright $+0.010$\\$[-0.018,\,+0.048]$\\$n=128/60$} & \parbox[t]{\linewidth}{\raggedright $+0.057$\\$[-0.281,\,+0.467]$\\$n=40/29$}\\
Gemma / L29 & H\_cues & \parbox[t]{\linewidth}{\raggedright $-0.003$\\$[-0.033,\,+0.023]$\\$n=128/60$} & \parbox[t]{\linewidth}{\raggedright $+0.017$\\$[-0.023,\,+0.064]$\\$n=127/60$} & \parbox[t]{\linewidth}{\raggedright $+0.032$\\$[-0.187,\,+0.211]$\\$n=40/29$}\\
Gemma / L29 & all\_cues & \parbox[t]{\linewidth}{\raggedright $+0.009$\\$[-0.027,\,+0.039]$\\$n=128/60$} & \parbox[t]{\linewidth}{\raggedright $+0.003$\\$[-0.035,\,+0.054]$\\$n=128/60$} & \parbox[t]{\linewidth}{\raggedright $-0.064$\\$[-0.310,\,+0.176]$\\$n=40/29$}\\
Gemma / L29 & pre\_ents & \parbox[t]{\linewidth}{\raggedright $-0.067$\\$[-0.132,\,-0.013]$\\$n=128/60$} & \parbox[t]{\linewidth}{\raggedright $-0.050$\\$[-0.136,\,+0.003]$\\$n=128/60$} & \parbox[t]{\linewidth}{\raggedright $+0.762$\\$[+0.096,\,+1.561]$\\$n=40/29$}\\
Gemma / L29 & pre\_H & \parbox[t]{\linewidth}{\raggedright $+0.024$\\$[+0.005,\,+0.046]$\\$n=124/57$} & \parbox[t]{\linewidth}{\raggedright $-0.036$\\$[-0.066,\,-0.012]$\\$n=124/57$} & \parbox[t]{\linewidth}{\raggedright $-0.615$\\$[-0.975,\,-0.243]$\\$n=40/29$}\\
Gemma / L29 & pre\_x & \parbox[t]{\linewidth}{\raggedright $+0.025$\\$[-0.004,\,+0.061]$\\$n=128/60$} & \parbox[t]{\linewidth}{\raggedright $-0.014$\\$[-0.063,\,+0.016]$\\$n=128/60$} & \parbox[t]{\linewidth}{\raggedright $+0.010$\\$[-0.167,\,+0.231]$\\$n=40/29$}\\
Gemma / L35 & title & \parbox[t]{\linewidth}{\raggedright $+0.002$\\$[-0.006,\,+0.009]$\\$n=123/58$} & \parbox[t]{\linewidth}{\raggedright $-0.003$\\$[-0.009,\,+0.004]$\\$n=123/58$} & \parbox[t]{\linewidth}{\raggedright $-0.021$\\$[-0.105,\,+0.073]$\\$n=36/27$}\\
Gemma / L35 & H\_out & \parbox[t]{\linewidth}{\raggedright $-0.010$\\$[-0.029,\,+0.003]$\\$n=128/60$} & \parbox[t]{\linewidth}{\raggedright $-0.002$\\$[-0.007,\,+0.004]$\\$n=114/56$} & \parbox[t]{\linewidth}{\raggedright $-0.041$\\$[-0.144,\,+0.073]$\\$n=40/29$}\\
Gemma / L35 & x\_out & \parbox[t]{\linewidth}{\raggedright $+0.003$\\$[-0.006,\,+0.017]$\\$n=114/56$} & \parbox[t]{\linewidth}{\raggedright $-0.016$\\$[-0.038,\,-0.001]$\\$n=128/60$} & \parbox[t]{\linewidth}{\raggedright $-0.009$\\$[-0.079,\,+0.064]$\\$n=38/28$}\\
Gemma / L35 & s & \parbox[t]{\linewidth}{\raggedright $+0.002$\\$[-0.005,\,+0.008]$\\$n=128/60$} & \parbox[t]{\linewidth}{\raggedright $-0.004$\\$[-0.012,\,+0.004]$\\$n=128/60$} & \parbox[t]{\linewidth}{\raggedright $-0.018$\\$[-0.137,\,+0.089]$\\$n=40/29$}\\
Gemma / L35 & other & \parbox[t]{\linewidth}{\raggedright $-0.003$\\$[-0.028,\,+0.015]$\\$n=128/60$} & \parbox[t]{\linewidth}{\raggedright $-0.001$\\$[-0.023,\,+0.026]$\\$n=128/60$} & \parbox[t]{\linewidth}{\raggedright $+0.107$\\$[-0.063,\,+0.308]$\\$n=40/29$}\\
Gemma / L35 & H\_cues & \parbox[t]{\linewidth}{\raggedright $-0.013$\\$[-0.031,\,+0.003]$\\$n=128/60$} & \parbox[t]{\linewidth}{\raggedright $+0.008$\\$[+0.001,\,+0.016]$\\$n=127/60$} & \parbox[t]{\linewidth}{\raggedright $+0.010$\\$[-0.112,\,+0.131]$\\$n=40/29$}\\
Gemma / L35 & all\_cues & \parbox[t]{\linewidth}{\raggedright $-0.006$\\$[-0.024,\,+0.008]$\\$n=128/60$} & \parbox[t]{\linewidth}{\raggedright $-0.006$\\$[-0.026,\,+0.008]$\\$n=128/60$} & \parbox[t]{\linewidth}{\raggedright $-0.027$\\$[-0.131,\,+0.085]$\\$n=40/29$}\\
Gemma / L35 & pre\_ents & \parbox[t]{\linewidth}{\raggedright $+0.008$\\$[-0.034,\,+0.068]$\\$n=128/60$} & \parbox[t]{\linewidth}{\raggedright $+0.015$\\$[-0.031,\,+0.060]$\\$n=128/60$} & \parbox[t]{\linewidth}{\raggedright $-0.345$\\$[-0.646,\,-0.011]$\\$n=40/29$}\\
Gemma / L35 & pre\_H & \parbox[t]{\linewidth}{\raggedright $-0.010$\\$[-0.022,\,+0.002]$\\$n=124/57$} & \parbox[t]{\linewidth}{\raggedright $+0.005$\\$[-0.002,\,+0.013]$\\$n=124/57$} & \parbox[t]{\linewidth}{\raggedright $+0.057$\\$[-0.047,\,+0.155]$\\$n=40/29$}\\
Gemma / L35 & pre\_x & \parbox[t]{\linewidth}{\raggedright $-0.004$\\$[-0.016,\,+0.012]$\\$n=128/60$} & \parbox[t]{\linewidth}{\raggedright $-0.004$\\$[-0.014,\,+0.007]$\\$n=128/60$} & \parbox[t]{\linewidth}{\raggedright $-0.023$\\$[-0.138,\,+0.101]$\\$n=40/29$}\\
Gemma / L41 & title & \parbox[t]{\linewidth}{\raggedright $+0.010$\\$[-0.002,\,+0.022]$\\$n=123/58$} & \parbox[t]{\linewidth}{\raggedright $-0.013$\\$[-0.022,\,-0.006]$\\$n=123/58$} & \parbox[t]{\linewidth}{\raggedright $-0.098$\\$[-0.290,\,+0.109]$\\$n=36/27$}\\
Gemma / L41 & H\_out & \parbox[t]{\linewidth}{\raggedright $-0.018$\\$[-0.109,\,+0.033]$\\$n=128/60$} & \parbox[t]{\linewidth}{\raggedright $+0.017$\\$[-0.043,\,+0.123]$\\$n=114/56$} & \parbox[t]{\linewidth}{\raggedright $-0.100$\\$[-0.352,\,+0.196]$\\$n=40/29$}\\
Gemma / L41 & x\_out & \parbox[t]{\linewidth}{\raggedright $-0.040$\\$[-0.059,\,-0.023]$\\$n=114/56$} & \parbox[t]{\linewidth}{\raggedright $+0.038$\\$[-0.002,\,+0.081]$\\$n=128/60$} & \parbox[t]{\linewidth}{\raggedright $+0.414$\\$[+0.196,\,+0.620]$\\$n=38/28$}\\
Gemma / L41 & s & \parbox[t]{\linewidth}{\raggedright $-0.005$\\$[-0.038,\,+0.015]$\\$n=128/60$} & \parbox[t]{\linewidth}{\raggedright $+0.019$\\$[-0.022,\,+0.094]$\\$n=128/60$} & \parbox[t]{\linewidth}{\raggedright $-0.114$\\$[-0.283,\,+0.044]$\\$n=40/29$}\\
Gemma / L41 & other & \parbox[t]{\linewidth}{\raggedright $+0.037$\\$[-0.004,\,+0.077]$\\$n=128/60$} & \parbox[t]{\linewidth}{\raggedright $-0.033$\\$[-0.067,\,-0.007]$\\$n=128/60$} & \parbox[t]{\linewidth}{\raggedright $-0.203$\\$[-0.395,\,-0.017]$\\$n=40/29$}\\
Gemma / L41 & H\_cues & \parbox[t]{\linewidth}{\raggedright $-0.001$\\$[-0.084,\,+0.047]$\\$n=128/60$} & \parbox[t]{\linewidth}{\raggedright $+0.001$\\$[-0.052,\,+0.084]$\\$n=127/60$} & \parbox[t]{\linewidth}{\raggedright $-0.203$\\$[-0.503,\,+0.134]$\\$n=40/29$}\\
Gemma / L41 & all\_cues & \parbox[t]{\linewidth}{\raggedright $-0.046$\\$[-0.147,\,+0.011]$\\$n=128/60$} & \parbox[t]{\linewidth}{\raggedright $+0.046$\\$[-0.017,\,+0.132]$\\$n=128/60$} & \parbox[t]{\linewidth}{\raggedright $+0.174$\\$[-0.189,\,+0.502]$\\$n=40/29$}\\
Gemma / L41 & pre\_ents & \parbox[t]{\linewidth}{\raggedright $-0.140$\\$[-0.218,\,-0.084]$\\$n=128/60$} & \parbox[t]{\linewidth}{\raggedright $-0.027$\\$[-0.066,\,+0.016]$\\$n=128/60$} & \parbox[t]{\linewidth}{\raggedright $+1.375$\\$[+0.588,\,+2.265]$\\$n=40/29$}\\
Gemma / L41 & pre\_H & \parbox[t]{\linewidth}{\raggedright $+0.075$\\$[+0.027,\,+0.139]$\\$n=124/57$} & \parbox[t]{\linewidth}{\raggedright $-0.112$\\$[-0.170,\,-0.060]$\\$n=124/57$} & \parbox[t]{\linewidth}{\raggedright $-0.826$\\$[-1.403,\,-0.317]$\\$n=40/29$}\\
Gemma / L41 & pre\_x & \parbox[t]{\linewidth}{\raggedright $-0.225$\\$[-0.317,\,-0.152]$\\$n=128/60$} & \parbox[t]{\linewidth}{\raggedright $+0.078$\\$[+0.026,\,+0.154]$\\$n=128/60$} & \parbox[t]{\linewidth}{\raggedright $+2.224$\\$[+1.655,\,+2.790]$\\$n=40/29$}\\
Phi-4 / L27 & title & \parbox[t]{\linewidth}{\raggedright $+0.005$\\$[-0.002,\,+0.012]$\\$n=116/57$} & \parbox[t]{\linewidth}{\raggedright $-0.001$\\$[-0.006,\,+0.003]$\\$n=116/57$} & \parbox[t]{\linewidth}{\raggedright $-0.017$\\$[-0.070,\,+0.027]$\\$n=36/27$}\\
Phi-4 / L27 & H\_out & \parbox[t]{\linewidth}{\raggedright $+0.013$\\$[+0.006,\,+0.020]$\\$n=121/59$} & \parbox[t]{\linewidth}{\raggedright $-0.012$\\$[-0.020,\,-0.004]$\\$n=108/56$} & \parbox[t]{\linewidth}{\raggedright $-0.079$\\$[-0.111,\,-0.045]$\\$n=40/29$}\\
Phi-4 / L27 & x\_out & \parbox[t]{\linewidth}{\raggedright $-0.015$\\$[-0.026,\,-0.006]$\\$n=108/56$} & \parbox[t]{\linewidth}{\raggedright $+0.025$\\$[+0.019,\,+0.032]$\\$n=121/59$} & \parbox[t]{\linewidth}{\raggedright $+0.075$\\$[+0.045,\,+0.109]$\\$n=38/28$}\\
Phi-4 / L27 & s & \parbox[t]{\linewidth}{\raggedright $+0.009$\\$[+0.003,\,+0.017]$\\$n=121/59$} & \parbox[t]{\linewidth}{\raggedright $-0.012$\\$[-0.017,\,-0.007]$\\$n=121/59$} & \parbox[t]{\linewidth}{\raggedright $-0.003$\\$[-0.046,\,+0.033]$\\$n=40/29$}\\
Phi-4 / L27 & other & \parbox[t]{\linewidth}{\raggedright $-0.010$\\$[-0.023,\,+0.005]$\\$n=121/59$} & \parbox[t]{\linewidth}{\raggedright $+0.001$\\$[-0.011,\,+0.012]$\\$n=121/59$} & \parbox[t]{\linewidth}{\raggedright $+0.055$\\$[-0.036,\,+0.145]$\\$n=40/29$}\\
Phi-4 / L27 & H\_cues & \parbox[t]{\linewidth}{\raggedright $+0.017$\\$[+0.009,\,+0.026]$\\$n=121/59$} & \parbox[t]{\linewidth}{\raggedright $-0.012$\\$[-0.020,\,-0.005]$\\$n=120/59$} & \parbox[t]{\linewidth}{\raggedright $-0.092$\\$[-0.144,\,-0.041]$\\$n=40/29$}\\
Phi-4 / L27 & all\_cues & \parbox[t]{\linewidth}{\raggedright $+0.005$\\$[-0.006,\,+0.017]$\\$n=121/59$} & \parbox[t]{\linewidth}{\raggedright $+0.016$\\$[+0.010,\,+0.022]$\\$n=121/59$} & \parbox[t]{\linewidth}{\raggedright $-0.043$\\$[-0.103,\,+0.006]$\\$n=40/29$}\\
Phi-4 / L27 & pre\_ents & \parbox[t]{\linewidth}{\raggedright $-0.002$\\$[-0.019,\,+0.017]$\\$n=121/59$} & \parbox[t]{\linewidth}{\raggedright $-0.011$\\$[-0.024,\,+0.000]$\\$n=121/59$} & \parbox[t]{\linewidth}{\raggedright $-0.029$\\$[-0.109,\,+0.041]$\\$n=40/29$}\\
Phi-4 / L27 & pre\_H & \parbox[t]{\linewidth}{\raggedright $+0.004$\\$[-0.002,\,+0.013]$\\$n=117/56$} & \parbox[t]{\linewidth}{\raggedright $-0.005$\\$[-0.013,\,+0.002]$\\$n=117/56$} & \parbox[t]{\linewidth}{\raggedright $-0.033$\\$[-0.091,\,+0.030]$\\$n=40/29$}\\
Phi-4 / L27 & pre\_x & \parbox[t]{\linewidth}{\raggedright $-0.013$\\$[-0.026,\,-0.002]$\\$n=121/59$} & \parbox[t]{\linewidth}{\raggedright $+0.006$\\$[-0.001,\,+0.015]$\\$n=121/59$} & \parbox[t]{\linewidth}{\raggedright $+0.052$\\$[+0.001,\,+0.104]$\\$n=40/29$}\\
Phi-4 / L31 & title & \parbox[t]{\linewidth}{\raggedright $-0.000$\\$[-0.005,\,+0.006]$\\$n=116/57$} & \parbox[t]{\linewidth}{\raggedright $-0.003$\\$[-0.009,\,+0.002]$\\$n=116/57$} & \parbox[t]{\linewidth}{\raggedright $+0.018$\\$[-0.016,\,+0.057]$\\$n=36/27$}\\
Phi-4 / L31 & H\_out & \parbox[t]{\linewidth}{\raggedright $+0.001$\\$[-0.004,\,+0.006]$\\$n=121/59$} & \parbox[t]{\linewidth}{\raggedright $-0.003$\\$[-0.008,\,+0.001]$\\$n=108/56$} & \parbox[t]{\linewidth}{\raggedright $+0.009$\\$[-0.035,\,+0.059]$\\$n=40/29$}\\
Phi-4 / L31 & x\_out & \parbox[t]{\linewidth}{\raggedright $-0.011$\\$[-0.019,\,-0.004]$\\$n=108/56$} & \parbox[t]{\linewidth}{\raggedright $+0.001$\\$[-0.005,\,+0.005]$\\$n=121/59$} & \parbox[t]{\linewidth}{\raggedright $+0.066$\\$[+0.039,\,+0.096]$\\$n=38/28$}\\
Phi-4 / L31 & s & \parbox[t]{\linewidth}{\raggedright $+0.001$\\$[-0.004,\,+0.007]$\\$n=121/59$} & \parbox[t]{\linewidth}{\raggedright $-0.003$\\$[-0.009,\,+0.002]$\\$n=121/59$} & \parbox[t]{\linewidth}{\raggedright $+0.047$\\$[+0.018,\,+0.071]$\\$n=40/29$}\\
Phi-4 / L31 & other & \parbox[t]{\linewidth}{\raggedright $+0.012$\\$[-0.000,\,+0.025]$\\$n=121/59$} & \parbox[t]{\linewidth}{\raggedright $+0.001$\\$[-0.007,\,+0.009]$\\$n=121/59$} & \parbox[t]{\linewidth}{\raggedright $-0.044$\\$[-0.145,\,+0.042]$\\$n=40/29$}\\
Phi-4 / L31 & H\_cues & \parbox[t]{\linewidth}{\raggedright $+0.001$\\$[-0.006,\,+0.007]$\\$n=121/59$} & \parbox[t]{\linewidth}{\raggedright $-0.004$\\$[-0.009,\,+0.000]$\\$n=120/59$} & \parbox[t]{\linewidth}{\raggedright $+0.019$\\$[-0.035,\,+0.084]$\\$n=40/29$}\\
Phi-4 / L31 & all\_cues & \parbox[t]{\linewidth}{\raggedright $-0.006$\\$[-0.014,\,+0.001]$\\$n=121/59$} & \parbox[t]{\linewidth}{\raggedright $+0.001$\\$[-0.003,\,+0.006]$\\$n=121/59$} & \parbox[t]{\linewidth}{\raggedright $+0.038$\\$[-0.010,\,+0.100]$\\$n=40/29$}\\
Phi-4 / L31 & pre\_ents & \parbox[t]{\linewidth}{\raggedright $-0.041$\\$[-0.066,\,-0.019]$\\$n=121/59$} & \parbox[t]{\linewidth}{\raggedright $-0.010$\\$[-0.024,\,+0.003]$\\$n=121/59$} & \parbox[t]{\linewidth}{\raggedright $+0.300$\\$[+0.110,\,+0.514]$\\$n=40/29$}\\
Phi-4 / L31 & pre\_H & \parbox[t]{\linewidth}{\raggedright $+0.004$\\$[-0.005,\,+0.015]$\\$n=117/56$} & \parbox[t]{\linewidth}{\raggedright $-0.019$\\$[-0.037,\,-0.004]$\\$n=117/56$} & \parbox[t]{\linewidth}{\raggedright $+0.040$\\$[-0.038,\,+0.122]$\\$n=40/29$}\\
Phi-4 / L31 & pre\_x & \parbox[t]{\linewidth}{\raggedright $-0.034$\\$[-0.065,\,-0.012]$\\$n=121/59$} & \parbox[t]{\linewidth}{\raggedright $+0.003$\\$[-0.015,\,+0.020]$\\$n=121/59$} & \parbox[t]{\linewidth}{\raggedright $+0.308$\\$[+0.125,\,+0.570]$\\$n=40/29$}\\
Phi-4 / L35 & title & \parbox[t]{\linewidth}{\raggedright $+0.005$\\$[+0.000,\,+0.011]$\\$n=116/57$} & \parbox[t]{\linewidth}{\raggedright $+0.000$\\$[-0.004,\,+0.004]$\\$n=116/57$} & \parbox[t]{\linewidth}{\raggedright $-0.020$\\$[-0.072,\,+0.028]$\\$n=36/27$}\\
Phi-4 / L35 & H\_out & \parbox[t]{\linewidth}{\raggedright $+0.004$\\$[+0.000,\,+0.008]$\\$n=121/59$} & \parbox[t]{\linewidth}{\raggedright $-0.004$\\$[-0.009,\,-0.000]$\\$n=108/56$} & \parbox[t]{\linewidth}{\raggedright $-0.017$\\$[-0.043,\,+0.009]$\\$n=40/29$}\\
Phi-4 / L35 & x\_out & \parbox[t]{\linewidth}{\raggedright $-0.008$\\$[-0.014,\,-0.003]$\\$n=108/56$} & \parbox[t]{\linewidth}{\raggedright $+0.009$\\$[+0.003,\,+0.016]$\\$n=121/59$} & \parbox[t]{\linewidth}{\raggedright $+0.068$\\$[+0.028,\,+0.112]$\\$n=38/28$}\\
Phi-4 / L35 & s & \parbox[t]{\linewidth}{\raggedright $+0.005$\\$[+0.001,\,+0.010]$\\$n=121/59$} & \parbox[t]{\linewidth}{\raggedright $-0.004$\\$[-0.011,\,+0.000]$\\$n=121/59$} & \parbox[t]{\linewidth}{\raggedright $-0.018$\\$[-0.057,\,+0.014]$\\$n=40/29$}\\
Phi-4 / L35 & other & \parbox[t]{\linewidth}{\raggedright $+0.014$\\$[+0.000,\,+0.032]$\\$n=121/59$} & \parbox[t]{\linewidth}{\raggedright $-0.003$\\$[-0.012,\,+0.006]$\\$n=121/59$} & \parbox[t]{\linewidth}{\raggedright $-0.071$\\$[-0.202,\,+0.031]$\\$n=40/29$}\\
Phi-4 / L35 & H\_cues & \parbox[t]{\linewidth}{\raggedright $+0.008$\\$[+0.003,\,+0.014]$\\$n=121/59$} & \parbox[t]{\linewidth}{\raggedright $-0.000$\\$[-0.004,\,+0.003]$\\$n=120/59$} & \parbox[t]{\linewidth}{\raggedright $-0.038$\\$[-0.106,\,+0.005]$\\$n=40/29$}\\
Phi-4 / L35 & all\_cues & \parbox[t]{\linewidth}{\raggedright $+0.003$\\$[-0.002,\,+0.010]$\\$n=121/59$} & \parbox[t]{\linewidth}{\raggedright $+0.007$\\$[+0.000,\,+0.014]$\\$n=121/59$} & \parbox[t]{\linewidth}{\raggedright $+0.004$\\$[-0.046,\,+0.046]$\\$n=40/29$}\\
Phi-4 / L35 & pre\_ents & \parbox[t]{\linewidth}{\raggedright $-0.048$\\$[-0.090,\,-0.018]$\\$n=121/59$} & \parbox[t]{\linewidth}{\raggedright $-0.005$\\$[-0.014,\,+0.004]$\\$n=121/59$} & \parbox[t]{\linewidth}{\raggedright $+0.278$\\$[+0.081,\,+0.514]$\\$n=40/29$}\\
Phi-4 / L35 & pre\_H & \parbox[t]{\linewidth}{\raggedright $+0.027$\\$[+0.008,\,+0.051]$\\$n=117/56$} & \parbox[t]{\linewidth}{\raggedright $-0.037$\\$[-0.073,\,-0.010]$\\$n=117/56$} & \parbox[t]{\linewidth}{\raggedright $-0.097$\\$[-0.179,\,-0.037]$\\$n=40/29$}\\
Phi-4 / L35 & pre\_x & \parbox[t]{\linewidth}{\raggedright $-0.076$\\$[-0.144,\,-0.031]$\\$n=121/59$} & \parbox[t]{\linewidth}{\raggedright $+0.040$\\$[+0.008,\,+0.090]$\\$n=121/59$} & \parbox[t]{\linewidth}{\raggedright $+0.356$\\$[+0.160,\,+0.593]$\\$n=40/29$}\\
\end{longtable}\endgroup

\begingroup\footnotesize
\setlength{\tabcolsep}{3pt}\renewcommand{\arraystretch}{1.08}
\begin{longtable}{>{\raggedright\arraybackslash}p{\dimexpr 0.14\linewidth-2\tabcolsep\relax}>{\raggedright\arraybackslash}p{\dimexpr 0.24\linewidth-2\tabcolsep\relax}>{\raggedright\arraybackslash}p{\dimexpr 0.31\linewidth-2\tabcolsep\relax}>{\raggedright\arraybackslash}p{\dimexpr 0.31\linewidth-2\tabcolsep\relax}}
\caption{Cross-family teacher-forced paired-control contrasts, validation and test pooled. These head scores are distinct from the fixed-prefix head margin.}\label{tab:mech-cross-tf}\\
\toprule
Model & Metric & Demotion & Promotion\\ \midrule
\endfirsthead
\multicolumn{4}{l}{\footnotesize Table \thetable\ (continued)}\\
\toprule
Model & Metric & Demotion & Promotion\\ \midrule
\endhead
\midrule\multicolumn{4}{r}{\footnotesize Continued on next page}\\\endfoot
\bottomrule\endlastfoot
Phi-4 & $\log p(\mathrm{head})$ & \parbox[t]{\linewidth}{\raggedright $-2.482$\\$[-2.991,\,-1.896]$\\$n=433/103$\\$p_H=1.32\times 10^{-21}$} & \parbox[t]{\linewidth}{\raggedright $+2.090$\\$[+0.889,\,+3.186]$\\$n=59/22$\\$p_H=0.000422$}\\*
Phi-4 & $D_{\rm cond}$ & \parbox[t]{\linewidth}{\raggedright $+0.071$\\$[+0.012,\,+0.124]$\\$n=578/126$\\$p_H=0.0516$} & \parbox[t]{\linewidth}{\raggedright $+0.055$\\$[-0.058,\,+0.168]$\\$n=114/36$\\$p_H=0.377$}\\*
Gemma & $\log p(\mathrm{head})$ & \parbox[t]{\linewidth}{\raggedright $-4.793$\\$[-6.036,\,-3.653]$\\$n=433/103$\\$p_H=3.82\times 10^{-14}$} & \parbox[t]{\linewidth}{\raggedright $+5.452$\\$[+1.938,\,+8.657]$\\$n=59/22$\\$p_H=0.00337$}\\*
Gemma & $D_{\rm cond}$ & \parbox[t]{\linewidth}{\raggedright $+0.010$\\$[-0.091,\,+0.121]$\\$n=578/126$\\$p_H=1$} & \parbox[t]{\linewidth}{\raggedright $+0.044$\\$[-0.246,\,+0.256]$\\$n=114/36$\\$p_H=1$}\\
\end{longtable}\endgroup

\noindent \textbf{Scope of the mechanistic conclusion} 
Together, these experiments locate recoverable output-side states and show that attention interventions can move initiation scores and, in the standard-target 9B extractor, entity participation in generated relations. They do not establish that one attention head or document source is solely responsible, that task fine-tuning created the effect, that all model families respond identically in generation, or that steering alone improves evidence-supported extraction.

\begin{revblock}
\subsection{Swap construction and controls}
\label{app:mech-swap}

\noindent \textbf{Construction} For a document with protagonist $H$, we pick a supporting entity $x$ of the same type that has at least one mention and none in the stating sentence $s$. Among such entities we prefer those with one to three mentions and a number of gold relations within two of $H$'s. Everywhere except $s$, including the title, every mention of $H$ is replaced by the name of $x$ and every mention of $x$ by the name of $H$. Sentence $s$ stays byte-identical, so the scored relation keeps its entities, words and syntax. For example, one abstract (PMID 27959387) becomes a study of acetaldehyde instead of ethanol, while ``Long-term (4-week) exposure to 25~mM ethanol upregulated the Oct4 and Nanog proteins'' stays unchanged. The fine-tuned Qwen3.5-27B writes the ethanol--Oct4 relation for the original but not after the swap, and it still writes it after a matched-null swap.

\noindent \textbf{Controls} A matched-null swap keeps the same scored relation and the same sentence $s$, but exchanges two other entities of the same type. Neither of them is the protagonist, an endpoint of the scored relation, or mentioned in $s$, and the number of replaced mentions is matched to the real swap. Bystander records score a gold relation stated in another sentence that contains neither swapped entity. Matched-null swaps change write-out by at most 2 points, and bystander relations are written at least as often as before. Under the untuned Qwen3.5-9B, the full swap raises the negative log-likelihood per token by about 0.10 nats, and the matched-null swap raises it by the same amount (difference $+0.003$, 95\% CI $-0.016$ to $+0.022$). We also read 30 randomly drawn swapped documents. Apart from the intended name change, 23 read coherently, 7 had minor local oddities, and none contradicted the stating sentence.

\noindent \textbf{Robustness of the full swap} In the clean subset of Section~\ref{sec:mechanism}, 19 of the 67 demotion records come from one document. Over all swapped records, demotion lowers write-out by 22.7 points for the fine-tuned 27B (95\% CI 9.5 to 37.7) and by 19.3 points for the fine-tuned 9B (11.0 to 27.4). Both effects remain significant without that document and when documents are weighted equally.

\section{Repeated runs and seeds}\label{app:runs}
\rev{The fine-tuned rows of Table~\ref{tab:ladder} come from one training seed and one decoding run, and two greedy runs of one checkpoint can differ by up to 0.03 F1. We therefore trained three seeds of each Qwen extractor, for both the standard and the evidence-anchored target, and decoded each seed four times. Table~\ref{tab:runs} compares the full pipeline with the standard fine-tune, with intervals from a two-level bootstrap over test documents and runs or seeds (2,000 draws). Every run and every seed ranks the three systems in the same order. The full pipeline also beats the anchored pass in every run and every seed, by 0.011 to 0.049 F1, but 100 test abstracts cannot resolve gains of this size. The 500 test documents of BC5CDR and Re-DocRED resolve them (Table~\ref{tab:transfer}). In Table~\ref{tab:ladder}, the Qwen3.5-27B run is the highest of the four for the anchored pass and the pipeline, by 0.013 to 0.017 F1, and the Qwen3.5-9B run is the lowest. Seeds 1 and 2 of Qwen3.5-9B were trained on different hardware, where the standard extractor scores about 0.05 lower, so part of the seed-level gain may come from the environment.}

\begin{table}[h]
\centering
\small
\revcolor
\caption{BioRED test F1 of the standard fine-tune and the full pipeline, averaged over repeats. A run decodes the same checkpoint again, and a seed retrains the extractor. The run in Table~\ref{tab:ladder} is one of these runs. $\Delta$F1 is the full pipeline minus the standard fine-tune, with 95\% intervals from a two-level bootstrap over test documents and repeats.}
\label{tab:runs}
\begin{tabular}{llccc}
\toprule
Model & Repeats & Standard fine-tune & Full pipeline & $\Delta$F1 [95\% CI] \\
\midrule
Qwen3.5-9B & 3 seeds $\times$ 4 runs & 0.37 & 0.47 & $+0.10$ [$+0.03$, $+0.16$] \\
Qwen3.5-27B & 3 seeds $\times$ 4 runs & 0.47 & 0.53 & $+0.06$ [$+0.02$, $+0.12$] \\
\bottomrule
\end{tabular}
\end{table}

\begin{table}[h]
\centering
\footnotesize
\setlength{\tabcolsep}{4pt}
\revcolor
\caption{F1 of a single pass and of the full pipeline of the same model on BC5CDR and Re-DocRED (500 test documents each). $\Delta$F1 is the full pipeline minus the single pass, with 95\% paired document bootstrap intervals. Each comparison uses one extraction run. Each of the four selector seeds also beats the single pass in every setting.}
\label{tab:transfer}
\begin{tabular}{llccc}
\toprule
Dataset & Extractor & Single pass & Full pipeline & $\Delta$F1 [95\% CI] \\
\midrule
BC5CDR & Qwen3.5-27B, fine-tuned on BC5CDR & 0.62 & 0.65 & $+0.03$ [$+0.01$, $+0.04$] \\
BC5CDR & DeepSeek-v4-pro, few-shot & 0.63 & 0.66 & $+0.03$ [$+0.01$, $+0.06$] \\
BC5CDR & DeepSeek-v4-pro, 0-shot & 0.59 & 0.64 & $+0.05$ [$+0.03$, $+0.07$] \\
Re-DocRED & Qwen3.5-27B, fine-tuned on Re-DocRED & 0.61 & 0.62 & $+0.01$ [$+0.01$, $+0.02$] \\
Re-DocRED & DeepSeek-v4-pro, few-shot & 0.26 & 0.30 & $+0.04$ [$+0.04$, $+0.05$] \\
Re-DocRED & DeepSeek-v4-pro, 0-shot & 0.19 & 0.21 & $+0.02$ [$+0.02$, $+0.03$] \\
\bottomrule
\end{tabular}
\end{table}
\end{revblock}


\begin{thebibliography}{32}
\providecommand{\natexlab}[1]{#1}
\providecommand{\url}[1]{\texttt{#1}}
\expandafter\ifx\csname urlstyle\endcsname\relax
  \providecommand{\doi}[1]{doi: #1}\else
  \providecommand{\doi}{doi: \begingroup \urlstyle{rm}\Url}\fi

\bibitem[Chen et~al.(2026)Chen, Quan, Lin, and Tang]{chen2026fake}
Yuefei Chen, Yihao Quan, Xiaodong Lin, and Ruixiang Tang.
\newblock Where fake citations are made: Tracing field-level hallucination to
  specific neurons in llms.
\newblock \emph{arXiv preprint arXiv:2604.18880}, 2026.

\bibitem[Dong et~al.(2014)Dong, Gabrilovich, Heitz, Horn, Lao, Murphy,
  Strohmann, Sun, and Zhang]{dong2014vault}
Xin Dong, Evgeniy Gabrilovich, Geremy Heitz, Wilko Horn, Ni~Lao, Kevin Murphy,
  Thomas Strohmann, Shaohua Sun, and Wei Zhang.
\newblock Knowledge vault: A web-scale approach to probabilistic knowledge
  fusion.
\newblock In \emph{Proceedings of the 20th ACM SIGKDD international conference
  on Knowledge discovery and data mining}, pp.\  601--610, 2014.

\bibitem[Edge et~al.(2024)Edge, Trinh, Cheng, Bradley, Chao, Mody, Truitt,
  Metropolitansky, Ness, and Larson]{edge2024local}
Darren Edge, Ha~Trinh, Newman Cheng, Joshua Bradley, Alex Chao, Apurva Mody,
  Steven Truitt, Dasha Metropolitansky, Robert~Osazuwa Ness, and Jonathan
  Larson.
\newblock From local to global: A graph rag approach to query-focused
  summarization.
\newblock \emph{arXiv preprint arXiv:2404.16130}, 2024.

\bibitem[Edwards et~al.(2011)Edwards, Isserlin, Bader, Frye, Willson, and
  Yu]{edwards2011roads}
Aled~M Edwards, Ruth Isserlin, Gary~D Bader, Stephen~V Frye, Timothy~M Willson,
  and Frank~H Yu.
\newblock Too many roads not taken.
\newblock \emph{Nature}, 470\penalty0 (7333):\penalty0 163--165, 2011.

\bibitem[Fang et~al.(2025)Fang, Zhang, Feng, Wang, Wang, He, Zhang, Zhang, and
  Gao]{fang2025glim}
Hao Fang, Yuejie Zhang, Rui Feng, Yingwen Wang, Qing Wang, Wen He, Xiaobo
  Zhang, Tao Zhang, and Shang Gao.
\newblock Glim: integrating graph transformer and llm for document-level
  biomedical relation extraction with incomplete labeling.
\newblock In \emph{Findings of the Association for Computational Linguistics:
  ACL 2025}, pp.\  14131--14146, 2025.

\bibitem[Gu et~al.(2021)Gu, Tinn, Cheng, Lucas, Usuyama, Liu, Naumann, Gao, and
  Poon]{gu2021pubmedbert}
Yu~Gu, Robert Tinn, Hao Cheng, Michael Lucas, Naoto Usuyama, Xiaodong Liu,
  Tristan Naumann, Jianfeng Gao, and Hoifung Poon.
\newblock Domain-specific language model pretraining for biomedical natural
  language processing.
\newblock \emph{ACM Transactions on Computing for Healthcare (HEALTH)},
  3\penalty0 (1):\penalty0 1--23, 2021.

\bibitem[Guti{\'e}rrez et~al.(2024)Guti{\'e}rrez, Shu, Gu, Yasunaga, and
  Su]{gutierrez2024hipporag}
Bernal~J Guti{\'e}rrez, Yiheng Shu, Yu~Gu, Michihiro Yasunaga, and Yu~Su.
\newblock Hipporag: Neurobiologically inspired long-term memory for large
  language models.
\newblock \emph{Advances in neural information processing systems},
  37:\penalty0 59532--59569, 2024.

\bibitem[Hu et~al.(2021)Hu, Shen, Wallis, Allen-Zhu, Li, Wang, Wang, and
  Chen]{hu2021lora}
Edward~J Hu, Yelong Shen, Phillip Wallis, Zeyuan Allen-Zhu, Yuanzhi Li, Shean
  Wang, Lu~Wang, and Weizhu Chen.
\newblock Lora: Low-rank adaptation of large language models.
\newblock \emph{arXiv preprint arXiv:2106.09685}, 2021.

\bibitem[Islamaj et~al.(2024)Islamaj, Lai, Wei, Luo, Almeida, Jonker,
  Concei{\c{c}}{\~a}o, Sousa, Phan, Chiang, et~al.]{islamaj2024overview}
Rezarta Islamaj, Po-Ting Lai, Chih-Hsuan Wei, Ling Luo, Tiago Almeida, Richard
  A~A Jonker, Sofia I~R Concei{\c{c}}{\~a}o, Diana~F Sousa, Cong-Phuoc Phan,
  Jung-Hsien Chiang, et~al.
\newblock The overview of the biored (biomedical relation extraction dataset)
  track at biocreative viii.
\newblock \emph{Database}, 2024:\penalty0 baae069, 2024.

\bibitem[Josifoski et~al.(2022)Josifoski, De~Cao, Peyrard, Petroni, and
  West]{josifoski2022genie}
Martin Josifoski, Nicola De~Cao, Maxime Peyrard, Fabio Petroni, and Robert
  West.
\newblock Genie: Generative information extraction.
\newblock In \emph{Proceedings of the 2022 Conference of the North American
  Chapter of the Association for Computational Linguistics: Human Language
  Technologies}, pp.\  4626--4643, 2022.

\bibitem[Khalighinejad et~al.(2024)Khalighinejad, Circi, Brinson, and
  Dhingra]{khalighinejad2024extracting}
Ghazal Khalighinejad, Defne Circi, L~Brinson, and Bhuwan Dhingra.
\newblock Extracting polymer nanocomposite samples from full-length documents.
\newblock In \emph{Findings of the Association for Computational Linguistics:
  ACL 2024}, pp.\  13163--13175, 2024.

\bibitem[Lai et~al.(2023)Lai, Wei, Luo, Chen, and Lu]{lai2023biorex}
Po-Ting Lai, Chih-Hsuan Wei, Ling Luo, Qingyu Chen, and Zhiyong Lu.
\newblock Biorex: improving biomedical relation extraction by leveraging
  heterogeneous datasets.
\newblock \emph{Journal of Biomedical Informatics}, 146:\penalty0 104487, 2023.

\bibitem[Li et~al.(2016)Li, Sun, Johnson, Sciaky, Wei, Leaman, Davis,
  Mattingly, Wiegers, and Lu]{li2016bc5cdr}
Jiao Li, Yueping Sun, Robin~J Johnson, Daniela Sciaky, Chih-Hsuan Wei, Robert
  Leaman, Allan~Peter Davis, Carolyn~J Mattingly, Thomas~C Wiegers, and Zhiyong
  Lu.
\newblock Biocreative v cdr task corpus: a resource for chemical disease
  relation extraction.
\newblock \emph{Database}, 2016, 2016.

\bibitem[Li et~al.(2026)Li, Chen, Long, and Zhang]{li2024lmrc}
Xingzuo Li, Kehai Chen, Yunfei Long, and Min Zhang.
\newblock Llm with relation classifier for document-level relation extraction.
\newblock \emph{IEEE Transactions on Big Data}, 2026.

\bibitem[Lu et~al.(2026)Lu, Wu, Zhao, Peng, and Wang]{lu2026karma}
Yuxing Lu, Wei Wu, Xukai Zhao, Rui Peng, and Jinzhuo Wang.
\newblock Karma: Leveraging multi-agent llms for automated knowledge graph
  enrichment.
\newblock \emph{Advances in Neural Information Processing Systems},
  38:\penalty0 56421--56453, 2026.

\bibitem[Luo et~al.(2022)Luo, Lai, Wei, Arighi, and Lu]{luo2022biored}
Ling Luo, Po-Ting Lai, Chih-Hsuan Wei, Cecilia~N Arighi, and Zhiyong Lu.
\newblock Biored: a rich biomedical relation extraction dataset.
\newblock \emph{Briefings in Bioinformatics}, 23\penalty0 (5):\penalty0
  bbac282, 2022.

\bibitem[Meng et~al.(2022)Meng, Bau, Andonian, and Belinkov]{meng2022locating}
Kevin Meng, David Bau, Alex Andonian, and Yonatan Belinkov.
\newblock Locating and editing factual associations in gpt.
\newblock \emph{Advances in neural information processing systems},
  35:\penalty0 17359--17372, 2022.

\bibitem[Singhania et~al.(2024)Singhania, Razniewski, and
  Weikum]{singhania2024recall}
Sneha Singhania, Simon Razniewski, and Gerhard Weikum.
\newblock Recall them all: Retrieval-augmented language models for long object
  list extraction from long documents.
\newblock \emph{arXiv preprint arXiv:2405.02732}, 2024.

\bibitem[Stoeger et~al.(2018)Stoeger, Gerlach, Morimoto, and
  Nunes~Amaral]{stoeger2018ignored}
Thomas Stoeger, Martin Gerlach, Richard~I Morimoto, and Lu{\'\i}s~A
  Nunes~Amaral.
\newblock Large-scale investigation of the reasons why potentially important
  genes are ignored.
\newblock \emph{PLoS biology}, 16\penalty0 (9):\penalty0 e2006643, 2018.

\bibitem[Tan et~al.(2022)Tan, Xu, Bing, Ng, and Aljunied]{tan2022redocred}
Qingyu Tan, Lu~Xu, Lidong Bing, Hwee~Tou Ng, and Sharifah~Mahani Aljunied.
\newblock Revisiting docred-addressing the false negative problem in relation
  extraction.
\newblock In \emph{Proceedings of the 2022 conference on empirical methods in
  natural language processing}, pp.\  8472--8487, 2022.

\bibitem[Vig et~al.(2020)Vig, Gehrmann, Belinkov, Qian, Nevo, Singer, and
  Shieber]{vig2020causal}
Jesse Vig, Sebastian Gehrmann, Yonatan Belinkov, Sharon Qian, Daniel Nevo,
  Yaron Singer, and Stuart Shieber.
\newblock Investigating gender bias in language models using causal mediation
  analysis.
\newblock \emph{Advances in neural information processing systems},
  33:\penalty0 12388--12401, 2020.

\bibitem[Wang et~al.(2022)Wang, Wei, Schuurmans, Le, Chi, Narang, Chowdhery,
  and Zhou]{wang2023selfconsistency}
Xuezhi Wang, Jason Wei, Dale Schuurmans, Quoc Le, Ed~Chi, Sharan Narang,
  Aakanksha Chowdhery, and Denny Zhou.
\newblock Self-consistency improves chain of thought reasoning in language
  models.
\newblock \emph{arXiv preprint arXiv:2203.11171}, 2022.

\bibitem[Wei et~al.(2024)Wei, Allot, Lai, Leaman, Tian, Luo, Jin, Wang, Chen,
  and Lu]{wei2024pubtator}
Chih-Hsuan Wei, Alexis Allot, Po-Ting Lai, Robert Leaman, Shubo Tian, Ling Luo,
  Qiao Jin, Zhizheng Wang, Qingyu Chen, and Zhiyong Lu.
\newblock Pubtator 3.0: an ai-powered literature resource for unlocking
  biomedical knowledge.
\newblock \emph{Nucleic Acids Research}, 52\penalty0 (W1):\penalty0 W540--W546,
  2024.

\bibitem[Xie et~al.(2022)Xie, Shen, Li, Mao, and Han]{xie2022eider}
Yiqing Xie, Jiaming Shen, Sha Li, Yuning Mao, and Jiawei Han.
\newblock Eider: Empowering document-level relation extraction with efficient
  evidence extraction and inference-stage fusion.
\newblock In \emph{Findings of the Association for Computational Linguistics:
  ACL 2022}, pp.\  257--268, 2022.

\bibitem[Xue et~al.(2024)Xue, Zhang, Dong, and Tang]{xue2024autore}
Lilong Xue, Dan Zhang, Yuxiao Dong, and Jie Tang.
\newblock Autore: Document-level relation extraction with large language
  models.
\newblock In \emph{Proceedings of the 62nd annual meeting of the association
  for computational linguistics (volume 3: System demonstrations)}, pp.\
  211--220, 2024.

\bibitem[Yao et~al.(2019)Yao, Ye, Li, Han, Lin, Liu, Liu, Huang, Zhou, and
  Sun]{yao2019docred}
Yuan Yao, Deming Ye, Peng Li, Xu~Han, Yankai Lin, Zhenghao Liu, Zhiyuan Liu,
  Lixin Huang, Jie Zhou, and Maosong Sun.
\newblock Docred: A large-scale document-level relation extraction dataset.
\newblock In \emph{Proceedings of the 57th annual meeting of the association
  for computational linguistics}, pp.\  764--777, 2019.

\bibitem[Yasunaga et~al.(2022)Yasunaga, Leskovec, and
  Liang]{yasunaga2022linkbert}
Michihiro Yasunaga, Jure Leskovec, and Percy Liang.
\newblock Linkbert: Pretraining language models with document links.
\newblock In \emph{Proceedings of the 60th Annual Meeting of the Association
  for Computational Linguistics (Volume 1: Long Papers)}, pp.\  8003--8016,
  2022.

\bibitem[Zhang et~al.(2025{\natexlab{a}})Zhang, Jin, Cheng, Yu, and
  Xu]{zhang2025refiner}
Fu~Zhang, Xinlong Jin, Jingwei Cheng, Hongsen Yu, and Huangming Xu.
\newblock Rethinking the role of llms for document-level relation extraction: a
  refiner with task distribution and probability fusion.
\newblock In \emph{Proceedings of the 2025 Conference of the Nations of the
  Americas Chapter of the Association for Computational Linguistics: Human
  Language Technologies (Volume 1: Long Papers)}, pp.\  6293--6312,
  2025{\natexlab{a}}.

\bibitem[Zhang et~al.(2025{\natexlab{b}})Zhang, Yu, Cheng, and
  Xu]{zhang2025entitypair}
Fu~Zhang, Hongsen Yu, Jingwei Cheng, and Huangming Xu.
\newblock Entity pair-guided relation summarization and retrieval in llms for
  document-level relation extraction.
\newblock In \emph{Findings of the Association for Computational Linguistics:
  NAACL 2025}, pp.\  4022--4037, 2025{\natexlab{b}}.

\bibitem[Zheng et~al.(2024)Zheng, Zeng, Feng, Zhou, and Li]{zheng2024plrte}
Yi-Kai Zheng, Bi~Zeng, Yi-Chun Feng, Lu~Zhou, and Yi-Xue Li.
\newblock Plrte: Progressive learning for biomedical relation triplet
  extraction using large language models.
\newblock \emph{Journal of Biomedical Informatics}, 159:\penalty0 104738, 2024.

\bibitem[Zhou et~al.(2021)Zhou, Huang, Ma, and Huang]{zhou2021atlop}
Wenxuan Zhou, Kevin Huang, Tengyu Ma, and Jing Huang.
\newblock Document-level relation extraction with adaptive thresholding and
  localized context pooling.
\newblock In \emph{Proceedings of the AAAI conference on artificial
  intelligence}, volume~35, pp.\  14612--14620, 2021.

\bibitem[Zubillaga et~al.(2026)Zubillaga, Sainz, de~Lacalle, and
  Agirre]{zubillaga2026thinktwice}
Mikel Zubillaga, Oscar Sainz, Oier~Lopez de~Lacalle, and Eneko Agirre.
\newblock Do not be greedy, think twice: Sampling and selection for
  document-level information extraction.
\newblock \emph{arXiv preprint arXiv:2601.18395}, 2026.

\end{thebibliography}
\end{document}